\documentclass{article}

\usepackage{microtype}
\usepackage{graphicx}
\usepackage{subcaption}
\usepackage{booktabs}

\usepackage{hyperref}
\usepackage{enumitem}

\usepackage{lipsum}

\usepackage[preprint]{icml2027}

\usepackage{amsmath}
\usepackage{amssymb}
\usepackage{mathtools}
\usepackage{amsthm}

\usepackage{aliascnt}
\usepackage[capitalize,noabbrev]{cleveref}

\usepackage{pgfplots}
\pgfplotsset{compat=1.18}
\usepgfplotslibrary{groupplots}
\usepgfplotslibrary{fillbetween}
\makeatletter\def\input@path{{figures/}}\makeatother
\pgfplotsset{table/search path={figures/}}

\usetikzlibrary{positioning,calc,arrows.meta,backgrounds,decorations.pathreplacing}

\theoremstyle{plain}
\newtheorem{theorem}{Theorem}[section]
\newaliascnt{proposition}{theorem}
\newtheorem{proposition}[proposition]{Proposition}
\aliascntresetthe{proposition}
\newaliascnt{lemma}{theorem}
\newtheorem{lemma}[lemma]{Lemma}
\aliascntresetthe{lemma}
\newaliascnt{corollary}{theorem}

\aliascntresetthe{corollary}
\theoremstyle{definition}
\newaliascnt{definition}{theorem}
\newtheorem{definition}[definition]{Definition}
\aliascntresetthe{definition}
\newaliascnt{assumption}{theorem}
\newtheorem{assumption}[assumption]{Assumption}
\aliascntresetthe{assumption}
\theoremstyle{remark}
\newaliascnt{remark}{theorem}
\newtheorem{remark}[remark]{Remark}
\aliascntresetthe{remark}
\crefname{theorem}{Theorem}{Theorems}
\Crefname{theorem}{Theorem}{Theorems}
\crefname{proposition}{Proposition}{Propositions}
\Crefname{proposition}{Proposition}{Propositions}
\crefname{lemma}{Lemma}{Lemmas}
\Crefname{lemma}{Lemma}{Lemmas}
\crefname{corollary}{Corollary}{Corollaries}
\Crefname{corollary}{Corollary}{Corollaries}
\crefname{definition}{Definition}{Definitions}
\Crefname{definition}{Definition}{Definitions}
\crefname{assumption}{Assumption}{Assumptions}
\Crefname{assumption}{Assumption}{Assumptions}
\crefname{remark}{Remark}{Remarks}
\Crefname{remark}{Remark}{Remarks}

\usepackage[textsize=tiny]{todonotes}

\icmltitlerunning{Algebraic Decomposition of the Fisher Matrix}

\usepackage{bm}

\newcommand{\vt}[1]{\bm{#1}}
\newcommand{\mt}[1]{\bm{#1}}

\newcommand{\R}{\mathbb{R}}
\DeclareMathOperator{\vect}{vec}
\DeclareMathOperator{\tr}{tr}
\DeclareMathOperator{\diag}{diag}
\DeclareMathOperator{\blockdiag}{blockdiag}
\newcommand{\sym}[1]{#1^{+}}
\newcommand{\skewop}[1]{#1^{-}}

\newcommand{\Rr}{\mathcal{R}}
\newcommand{\ipF}[2]{\langle #1,\, #2\rangle_{F}}
\newcommand{\Eemp}[1]{\widehat{\mathbb{E}}_{#1}}
\newcommand{\norm}[1]{\lVert #1\rVert}
\newcommand{\normF}[1]{\lVert #1\rVert_{F}}
\newcommand{\nFl}[1]{\lVert #1\rVert_{\ell,\lambda}}
\newcommand{\ipFl}[2]{\langle #1,\, #2\rangle_{\ell,\lambda}}

\newcommand{\Fish}{\mt{F}}
\newcommand{\Fishemp}{\widetilde{\mt{F}}}

\usepackage{colors}

\usepackage{tikz}
\usetikzlibrary{positioning,calc,arrows.meta}

\makeatletter
\def\thm@space@setup{%
  \thm@preskip=3pt plus 1pt minus 1pt
  \thm@postskip=\thm@preskip
}
\makeatother
\allowdisplaybreaks[1]

\begin{document}

\twocolumn[
  \icmltitle{Algebraic Decomposition of the Fisher Matrix: Where Kronecker Approximations Lose Information}


  \icmlsetsymbol{equal}{*}

  \begin{icmlauthorlist}
    \icmlauthor{Bao Lugherini}{centralesupelec,concordia,mila}
    \icmlauthor{Mahdi S. Hosseini}{concordia,mila}
  \end{icmlauthorlist}

  \icmlaffiliation{centralesupelec}{CentraleSupélec, Université Paris-Saclay, Gif-sur-Yvette, France}
  \icmlaffiliation{concordia}{Department of Computer Science and Software Engineering, Concordia University, Montreal, Canada}
  \icmlaffiliation{mila}{Mila - Quebec AI Institute, Montreal, Canada}
  
  \icmlcorrespondingauthor{Mahdi S. Hosseini (primary)}{mahdi.hosseini@concordia.ca}
  \icmlcorrespondingauthor{Bao Lugherini}{bao.lugherini@student-cs.fr}

  \icmlkeywords{Machine Learning, ICML}

  \vskip 0.12in
]



\printAffiliationsAndNotice{}  

\begin{abstract}
The Fisher information matrix measures how sensitive a model's predictive distribution is to parameter changes and provides curvature information for second-order methods. Kronecker approximations make its use tractable but often miss much of its structure in modern architectures, where the role of interactions between positions sharing weights remains poorly understood. Using the rearrangement operator, which transforms a Kronecker product into a rank-one matrix, we derive an exact four-term decomposition of layer-wise Fisher blocks that separates products of averaged activation and gradient second moments from their covariance, within and across positions such as tokens or spatial locations. We analyze 180 training runs across six vision architectures, five optimizers, and two datasets, alongside checkpoints of two language models. In vision networks trained on CIFAR-10 with AdamW, cross-position terms have median signed Frobenius shares of 62\%–94\% across architectures with shared weights. Cross-position mean products dominate in convolutions, while cross-position covariance dominates in attention input projections. These patterns are largely consistent across optimizers and datasets but evolve differently during training. Yet, the dominant Fisher terms need not dominate curvature along the damped natural gradient step. These findings suggest that Fisher approximations should reflect each layer's structure and be evaluated for their intended use.
\end{abstract}

\section{Introduction}
The Fisher information matrix (FIM) is the expected outer product of the score $\nabla_\theta\log p_\theta(y|x)$, with inputs from the data and outputs from the model's predictive distribution. It measures how sensitive that distribution is to parameter changes and provides curvature for second-order methods. However, its computation and storage costs are prohibitive at modern scale. Kronecker-factored approximate curvature (K-FAC) solves this cost by retaining the FIM's layer-wise diagonal blocks and replacing each with a Kronecker product of second-moment matrices of input activations and preactivation gradients \cite{martens2015kfac, dangel2025kfacscratch}. It extends to convolutions \cite{grosse2016kfc}, recurrent layers \cite{martens2018rnn}, normalization layers \cite{gomes2025adafisher}, and modern weight-sharing layers \cite{eschenhagen2023kfac}. Refinements add Kronecker terms \cite{koroko2022kpsvd}, correct eigenvalues \cite{george2018ekfac}, or fit a single Kronecker product to the block \cite{schnaus2021kfoc, yudin2025dykaf}.

Kronecker-factored FIM approximations are cheap, but their errors can affect downstream tasks. For influence functions, \citet{grosse2023influence} use EK-FAC \cite{george2018ekfac} for the inverse-Hessian-vector products that study generalization in models of up to 52B parameters, whose reliability partly depends on curvature fidelity. In continual learning, diagonal Fisher approximations constrain updates to limit catastrophic forgetting \cite{kirkpatrick2017}, and their efficacy depends heavily on the Fisher estimate \cite{vandeven2025fisher}. In pruning, more accurate inverse-curvature approximations outperform K-FAC \citep{singh2020woodfisher}. In optimization, by contrast, K-FAC can beat exact natural gradient descent, so optimization performance and FIM fidelity need not coincide \citep{benzing2022foof}. These
contrasting behaviors motivate identifying which FIM components Kronecker approximations retain or discard and assessing their importance for downstream applications.

Yet direct comparisons with the exact FIM mostly use small MLPs or single layers \cite{martens2015kfac, koroko2022kpsvd}, or the Hessian rather than the FIM \cite{dong2025hessian, hong2025betterhessians}. Two structural effects stand out. First, K-FAC factorizes joint second-order moments of activations and gradients, dropping the covariance of their outer products. Second, for weights shared across $T$ positions, as in convolutions and Transformers, the per-example gradient sums $T$ outer products, giving $T(T-1)$ cross-position terms in the block. Although these structures motivate K-FAC variants \cite{grosse2016kfc, eschenhagen2023kfac}, their contributions to Fisher blocks in modern networks are poorly characterized.

To study these effects, we decompose each layer's Fisher block exactly into four terms $\Fish=\Fkfac+\Fcov+\Fcm+\Fxcov$\footnote{pronounced ``$F_\ell$ K-FAC, $F_\ell$ covariance, $F_\ell$ cross-position mean, $F_\ell$ cross-position covariance''}, along two axes: \emph{same-position} ($\Fkfac$, $\Fcov$) versus \emph{cross-position} ($\Fcm$, $\Fxcov$) (e.g., across tokens or convolutional patches), and \emph{factorized second-order moments} ($\Fkfac$, $\Fcm$) versus \emph{covariance} ($\Fcov$, $\Fxcov$). 

This gives a unified framework for isolating and quantifying what Kronecker approximations neglect: K-FAC expand retains only $\Fkfac$; K-FAC reduce \cite{eschenhagen2023kfac} combines $\Fkfac$ with a rescaled $\Fcm$ and adds mixed products of same- and cross-position factors. Neither models the covariance terms, while our experiments show that these neglected components dominate, motivating approximations that capture covariance. Beyond fidelity, the decomposition reveals how Fisher geometry varies across architectures and during training. Our contributions are:

\begin{itemize}[leftmargin=1.5em,itemsep=1pt,topsep=1pt,parsep=0pt]
    \item Using the rearrangement operator introduced by \cite{vanloan2000ubiquitous} and a mean/covariance identity, we theoretically derive an exact four-term decomposition of layer-wise Fisher blocks, distinguishing factorized moments from activation--gradient covariance contributions within and across positions.
    \item To understand the importance of these terms in the FIM, we quantify each component across six architectures, two datasets, and five optimizers by its Frobenius projection onto the exact Fisher block, its relative norm, and its effect on natural gradient updates. The K-FAC term's projection share is only $4\%$--$14\%$, versus $62\%$--$94\%$ for the two cross-position terms combined.
    \item We use the decomposition to identify what drives cross-position structure in the Fisher, with mean products dominating in convolutions and covariance at attention inputs across the optimizers and datasets we study. We also show that both cross-position terms can vanish even with shared weights, as in ViT projections where only CLS receives a preactivation gradient.
\end{itemize}
\section{Shortcomings of Fisher Approximations}
 \label{sec:shortcomings}
We recall the true and empirical FIMs, derive an exact Kronecker form of layer-wise blocks, and review K-FAC and its variants. We identify its approximations, whose errors we characterize in \cref{sec:dec}. Our presentation follows \citet{grosse2016kfc} and \citet{eschenhagen2023kfac}.

\textbf{Notation.} Let $\otimes$ be the Kronecker product, $\ipF{\mt{X}}{\mt{Y}} = \tr(\mt{X}^\top \mt{Y})$ the Frobenius inner product, $\normF{\mt{X}} = \sqrt{\ipF{\mt{X}}{\mt{X}}}$ the Frobenius norm, $\cos(\mt{X},\mt{Y}):= \ipF{\mt{X}}{\mt{Y}}/(\normF{\mt{X}}\normF{\mt{Y}})$ the Frobenius cosine for nonzero matrices, $\norm{\cdot}$ the Euclidean norm and $\mt{I}$ the identity matrix. For $\mt{M} \in \R^{p \times q}$, $\vect(\mt{M}) \in \R^{pq}$ stacks its columns, with $\vect(\mt{M})_{(j-1)p+i} = M_{ij}$ for $1 \le i \le p, 1 \le j \le q$ (see \cref{sec:vec} for standard properties of $\otimes$ and $\vect$).

\subsection{The Fisher Information Matrix (FIM)}
\label{sec:fim}

Consider a model $p(y \mid \vt{x}, \vt{\theta})$ with parameters $\vt{\theta} \in \R^P$ and $N$ i.i.d. training samples $\mathcal{D} = \{(\vt{x}_n, y_n)\}_{n=1}^N$. Let $\vt{s}(\vt{x}_n, y; \vt{\theta}) = \nabla_{\vt{\theta}} \log p(y \mid \vt{x}_n, \vt{\theta})$ be the \emph{score function}, and $p_n := p(\cdot \mid \vt{x}_n, \vt{\theta})$ the predictive distribution for $\vt{x}_n$.
\begin{definition}The (true) Fisher information matrix (FIM), evaluated on the empirical input distribution, is the second moment of the score function:
\label{def:fim}
\begin{equation*}
\Fish_N^{\mathrm{true}}(\vt{\theta}) := \frac{1}{N} \sum_{n=1}^N \mathbb{E}_{y \sim p_n} \big[ \vt{s}(\vt{x}_n, y; \vt{\theta})\, \vt{s}(\vt{x}_n, y; \vt{\theta})^\top \big].
\end{equation*}
\end{definition}

The FIM measures the sensitivity of the predictive distribution to small parameter changes. It defines the local Kullback–Leibler geometry underlying natural gradient descent (NGD) \cite{amari1998natural}. Furthermore, the FIM characterizes curvature through the expected Hessian of the negative log-likelihood under the model's predictive distribution (see \cref{prop:typeII} for more details). Unlike the training loss Hessian, which can be indefinite away from minima, the FIM is positive semidefinite (PSD) by construction and equals the generalized Gauss--Newton (GGN) matrix when the network outputs are the natural parameters of an exponential-family predictive distribution \cite{martens2020newinsights}. In classification, exact Fisher computation typically requires one backward pass per class, while Monte Carlo label sampling gives a cheaper stochastic estimate.
\begin{definition}To reduce cost, one often evaluates the score at the observed label $y_n$, instead of averaging over the predictive distribution. This defines the \emph{empirical FIM}:
    \label{def:empfim}
    \begin{equation*}
    \Fishemp_N(\vt{\theta}):=\frac1N\sum_{n=1}^N \vt{s}(\vt{x}_n,y_n;\vt{\theta})\,\vt{s}(\vt{x}_n,y_n;\vt{\theta})^\top.
\end{equation*}
\end{definition}
In general, $\Fish_N^{\mathrm{true}}(\vt{\theta}) \neq \Fishemp_N(\vt{\theta})$. In particular, the empirical FIM $\Fishemp_N$ differs from the expected Hessian (see \citet{kunstner2019limitations} for further discussion).

\textbf{Notation.} Let $q_n=p_n$ for the true FIM and $q_n=\delta_{y_n}$ for the empirical FIM, where $\delta_{y_n}$ is the point mass at the observed label $y_n$. Both matrices take the form:
\begin{equation}
\label{eq:unifim}
\Fish_N(\vt{\theta}) := \frac{1}{N} \sum_{n=1}^N \mathbb{E}_{y \sim q_n} \big[ \vt{s}(\vt{x}_n, y; \vt{\theta}) \, \vt{s}(\vt{x}_n, y; \vt{\theta})^\top \big]
\end{equation}
Thus, unless stated otherwise, all results below apply to both matrices, denoted by $\Fish_N$. So far, we have treated the parameters as a single vector. In neural networks, grouping parameters by layer gives the FIM a block structure, with one block per pair of layers. We then derive an exact Kronecker structure of the diagonal blocks.

\begin{figure}[t]
  \centering
  \begin{tikzpicture}[
  x=1cm, y=1cm, font=\scriptsize,
  cell/.style={draw=cRule, line width=.4pt, fill=cWash},
  shared/.style={draw=cInk, line width=.8pt, fill=cFill},
  ghost/.style={draw=cInk, line width=.75pt,
                dash pattern=on 1.8pt off 1.3pt, fill=none},
  tag/.style={inner sep=1pt, font=\scriptsize},
  lead/.style={draw=cInkC, line width=.35pt},
  fan/.style={draw=cInkC, line width=.45pt, -{Stealth[length=3pt,width=2.4pt]}},
  ttl/.style={anchor=west, inner sep=0pt, font=\scriptsize},
  sep/.style={draw=cRule, line width=.4pt},
]
\def\s{0.40}                        
\def\ox{0.17}                       
\def\wy{-1.95}                      
\newcommand{\gcell}[2]{($(\ox,0)+({(#2-1)*\s},{-(#1-1)*\s})$) rectangle ($(\ox,0)+({#2*\s},{-#1*\s})$)}
\newcommand{\gwin}[4]{($(\ox,0)+({(#2-1)*\s},{-(#1-1)*\s})$) rectangle ($(\ox,0)+({(#2+#4-1)*\s},{-(#1+#3-1)*\s})$)}

%
\node[ttl] at (-0.02,0.57) {\textbf{(a)} convolution};

\foreach \i in {1,2,3}{\foreach \j in {1,...,7}{\draw[cell] \gcell{\i}{\j};}}

\draw[shared] \gwin{1}{1}{2}{2};                      
\draw[ghost]  \gwin{1}{2}{2}{2};                      
\draw[shared] \gwin{2}{6}{2}{2};                      

\node[tag, anchor=south] at ($(\ox,0)+({0.5*\s},{0.11})$) (tgone) {$t{=}1$};
\node[tag, anchor=south] at ($(\ox,0)+({2.5*\s},{0.11})$) (tgtwo) {$t{=}2$};
\draw[lead] (tgone.south) -- ($(\ox,0)+({0.5*\s},{0.015})$);
\draw[lead, dash pattern=on 1.4pt off 1.1pt] (tgtwo.south)
  -- ($(\ox,0)+({2.5*\s},{0.015})$);
\node[tag, anchor=north] at ($(\ox,0)+({6.6*\s},{-3*\s-0.06})$) {$t{=}T_\ell$};

\def\wx{1.57}
\node[shared, rectangle, minimum width=6.8mm, minimum height=3.6mm, inner sep=1pt]
  (Wa) at (\wx,\wy) {$\mt{W}_\ell$};
\foreach \k/\d in {1/2, 2/2, 5.5/3}{%
  \draw[fan] (Wa.north) to[out=90,in=-90] ($(\ox,0)+({\k*\s},{-\d*\s-0.02})$);
}

\draw[sep] (3.37,0.66) -- (3.37,-2.24);

\def\bx{3.66}                       
\def\th{0.44}                       
\def\ty{-0.38}
\node[ttl] at (3.62,0.57) {\textbf{(b)} transformer};

\foreach \dx/\bw/\word/\lbl in {%
    0/0.78/The/{1},
    0.90/0.78/cat/{2},
    1.80/0.50/{$\cdots$}/{},
    2.42/0.78/sofa/{},
    3.32/0.78/./{T_\ell}}{%
  \draw[cell]   ({\bx+\dx},\ty) rectangle ({\bx+\dx+\bw},{\ty-\th});
  \draw[shared] ({\bx+\dx},\ty) rectangle ({\bx+\dx+\bw},{\ty-\th});
  \node[text height=1.3ex, text depth=.25ex, inner sep=0pt, font=\scriptsize]
    at ({\bx+\dx+\bw/2},{\ty-\th/2}) {\texttt{\word}};
  \ifx\lbl\empty\else
    \node[tag, anchor=base] at ({\bx+\dx+\bw/2},{\ty+0.10}) {$t{=}\lbl$};
  \fi
}
\def\vx{5.71}
\node[shared, rectangle, minimum width=6.8mm, minimum height=3.6mm, inner sep=1pt]
  (W) at (\vx,\wy) {$\mt{W}_\ell$};
\foreach \dx/\bw in {0/0.78, 0.90/0.78, 1.80/0.50, 2.42/0.78, 3.32/0.78}{%
  \draw[fan] (W.north) to[out=90,in=-90] ({\bx+\dx+\bw/2},{\ty-\th-0.02});
}
\end{tikzpicture}
  \vspace{-3.6pt}
  \caption{\textbf{One weight matrix applied at many positions on modern architectures.} (a) A convolution applies the same weight matrix to successive input patches. (b) A transformer projection applies the same matrix to every token.}
  \label{fig:positions}
\end{figure}
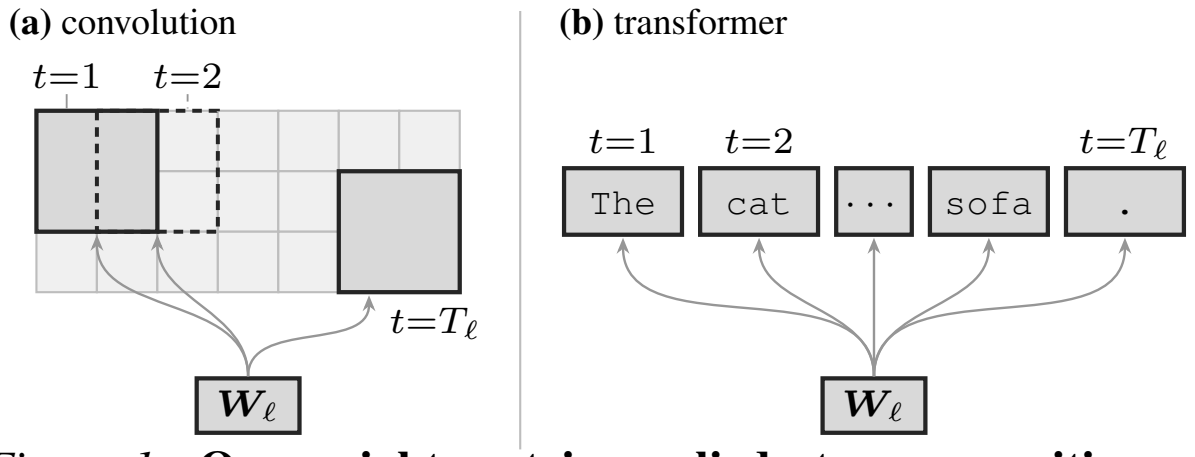

\textbf{Layer-wise FIM.} Consider a neural network with $L$ weight matrices as parameters, each defining a linear transformation. Layer $\ell$ applies $\mt{W}_\ell \in \R^{d_{\ell,\mathrm{out}} \times d_{\ell,\mathrm{in}}}$ at $T_\ell$ positions (spatial locations in an unfolded convolution or tokens), with $T_\ell$ fixed across samples, as illustrated in \cref{fig:positions}:
$\vt{z}_{\ell,t} = \mt{W}_\ell \vt{a}_{\ell,t}, t = 1, \dots, T_\ell$,
with biases, if any, absorbed into $\vt{a}_{\ell,t}$ and $\mt{W}_\ell$. The parameters are $\vt{\theta} = (\vect(\mt{W}_1)^\top, \dots, \vect(\mt{W}_L)^\top)^\top$. For sample $\vt{x}_n$, let $\vt{a}_{\ell,n,t}$ be the input of layer $\ell$ at position $t$, independent of the label $y$, and $\vt{g}_{\ell,n,t}(y) := \nabla_{\vt{z}_{\ell,t}} \log p(y \mid \vt{x}_n, \vt{\theta})$ the backpropagated gradient. We derive the score: since all positions share $\mt{W}_\ell$, the chain rule sums the gradient contributions over positions $\sum_{t=1}^{T_\ell} \vt{g}_{\ell,n,t}(y)\vt{a}_{\ell,n,t}^\top$. Using $\vect(\vt{u}\vt{v}^\top) = \vt{v} \otimes \vt{u}$, the layer-wise score is $\sum_{t=1}^{T_\ell} \vt{a}_{\ell,n,t} \otimes \vt{g}_{\ell,n,t}(y).$

We partition $\Fish_N = [\Fish_{\ell\ell'}]_{\ell,\ell' \le L}$ by layer and let $\Fish_\ell := \Fish_{\ell\ell}$ be the diagonal block for layer $\ell$. Define the input and gradient second-moment matrices: $\mt{A}_{\ell,n,t,t'} := \vt{a}_{\ell,n,t} \vt{a}_{\ell,n,t'}^\top \in \R^{d_{\ell,\mathrm{in}} \times d_{\ell,\mathrm{in}}}$, and $\mt{G}_{\ell,n,t,t'} := \mathbb{E}_{y \sim q_n}\big[\vt{g}_{\ell,n,t}(y)\, \vt{g}_{\ell,n,t'}(y)^\top\big] \in \R^{d_{\ell,\mathrm{out}} \times d_{\ell,\mathrm{out}}}$. Since the inputs are independent of $y$, substituting the layer-wise score into \cref{eq:unifim}
gives the exact block:
\begin{equation}
\label{eq:layer_block}
    \Fish_\ell = \frac{1}{N} \sum_{n=1}^N \sum_{t,t'=1}^{T_\ell} \mt{A}_{\ell,n,t,t'} \otimes \mt{G}_{\ell,n,t,t'}.
\end{equation}
For layers without weight sharing (\(T_\ell=1\)), this reduces to an average of \(N\) Kronecker products, while weight sharing couples distinct positions within each sample.

\subsection{Approximations of the FIM}
\textbf{Notation.} Let $\mathbb E_{\mathcal I_\ell}[h_{n,t}] :=\frac{1}{NT_\ell} \sum_{n=1}^N\sum_{t=1}^{T_\ell}h_{n,t}$ average over samples and positions, giving the mean single-position factors $\bar{\mt{G}}_\ell := \Eemp{\mathcal{I}_\ell}\big[\mt{G}_{\ell,n,t,t}\big]$ and $\bar{\mt{A}}_\ell :=\Eemp{\mathcal{I}_\ell}\big[\mt{A}_{\ell,n,t,t}\big]$.

Explicitly storing the full FIM requires $\mathcal{O}(P^2)$ memory, making approximations necessary at scale. A common practice keeps only its layer-wise diagonal blocks $\Fish_N(\vt{\theta})\approx\blockdiag(\Fish_1,\dots,\Fish_L)$, dropping cross-layer second moments. Each block is then estimated via Kronecker-factored approximate curvature (K-FAC): for layers without weight sharing (\(T_\ell=1\)), $\Fish_\ell$ (\cref{eq:layer_block}) \emph{is an average of Kronecker products; K-FAC replaces it by the Kronecker product of the averages} \cite{martens2015kfac}:
\begin{definition}
    \label{def:kfac} K-FAC approximates the FIM as $\Fish_\ell \approx \bar{\mt{A}}_\ell \otimes \bar{\mt{G}}_\ell$, reducing the memory to $\mathcal O \big(\sum_\ell (d_{\ell,\mathrm{in}}^2 + d_{\ell,\mathrm{out}}^2)\big)$.
\end{definition}
\citet{martens2015kfac} characterize the error made by K-FAC as a sum of third- and fourth-order activation--gradient terms, vanishing when the two are independent.

However, many modern architectures use weight-sharing layers (\cref{fig:positions}). Their score is a sum of $T_\ell$ Kronecker products, and \cref{eq:layer_block} contains $T_\ell^2$ terms per example, including cross-position terms $t\neq t'$. Two K-FAC variants handle weight sharing \cite{eschenhagen2023kfac}:

\begin{definition}
    \label{def:sharingkfac}
    \textbf{K-FAC \emph{expand}} drops cross-position terms ($t \neq t'$) of \cref{eq:layer_block} and applies K-FAC to the rest:
        $\Fish_\ell \approx T_\ell\, \bar{\mt{A}}_\ell \otimes \bar{\mt{G}}_\ell$.
    On convolutions this is KFC \cite{grosse2016kfc}, which drops them assuming uncorrelated derivatives and activation--derivative independence.

    \textbf{K-FAC \emph{reduce}} averages inputs and sums gradients over positions $\hat{\vt{a}}_{\ell,n} := \frac{1}{T_\ell}\sum_t \vt{a}_{\ell,n,t}$ and $\hat{\vt{g}}_{\ell,n}(y) := \sum_t \vt{g}_{\ell,n,t}(y)$, approximates the score by $\vt{s}_{\ell,n}(y) \approx \hat{\vt{a}}_{\ell,n} \otimes \hat{\vt{g}}_{\ell,n}(y)$ (exact if $\vt{a}_{\ell,n,t}$ is independent of $t$). Applying K-FAC gives $\Fish_\ell\approx\left(\frac1N\sum_n\hat a_{\ell,n}\hat a_{\ell,n}^{\top}\right)\otimes\left(\frac1N\sum_n\mathbb E_{y\sim q_n}[\hat g_{\ell,n}(y)\hat g_{\ell,n}(y)^\top]\right).$
\end{definition}

    Each variant belongs to a specific weight-sharing \emph{setting}, identified by the form of the loss, and is exact for deep linear networks in its own setting \cite{eschenhagen2023kfac}: our vision losses have one term per image (\emph{reduce} setting) and the Pythia loss one term per token (\emph{expand} setting).

Although K-FAC is convenient for computation and memory, \emph{it relies on three approximations}:
\begin{enumerate}[label=(\roman*),ref=(\roman*),leftmargin=1.9em,itemsep=0pt,topsep=2pt,parsep=0pt]
    \item\label{err:layer} dropping cross-layer blocks $\Fish_{\ell\ell'}$, $\ell \neq \ell'$;
    \item\label{err:kron} replacing the average of Kronecker products by the Kronecker product of the averages;
    \item\label{err:pos} for weight-sharing layers, approximating shared-weight contributions by dropping cross-position terms (expand) or aggregating inputs and gradients before forming the score (reduce).
\end{enumerate}
\citet{george2018ekfac} introduce a spectral refinement:
\begin{definition}
    \label{def:ekfac}
    Let $U_\ell$ and $V_\ell$ be the eigenvector matrices of $\bar A_\ell$ and $\bar G_\ell$. Eigenvalue-corrected K-FAC (EK-FAC) keeps the Kronecker eigenbasis $Q_\ell=U_\ell\otimes V_\ell$ but replaces the eigenvalue products with the diagonal entries of $\Fish_\ell$ in $Q_\ell$. It is the Frobenius-optimal approximation of $\Fish_\ell$ among matrices diagonal in that basis \citep[Thm.~2]{george2018ekfac}.
\end{definition}

\begin{figure}[t]
  \centering
  \input{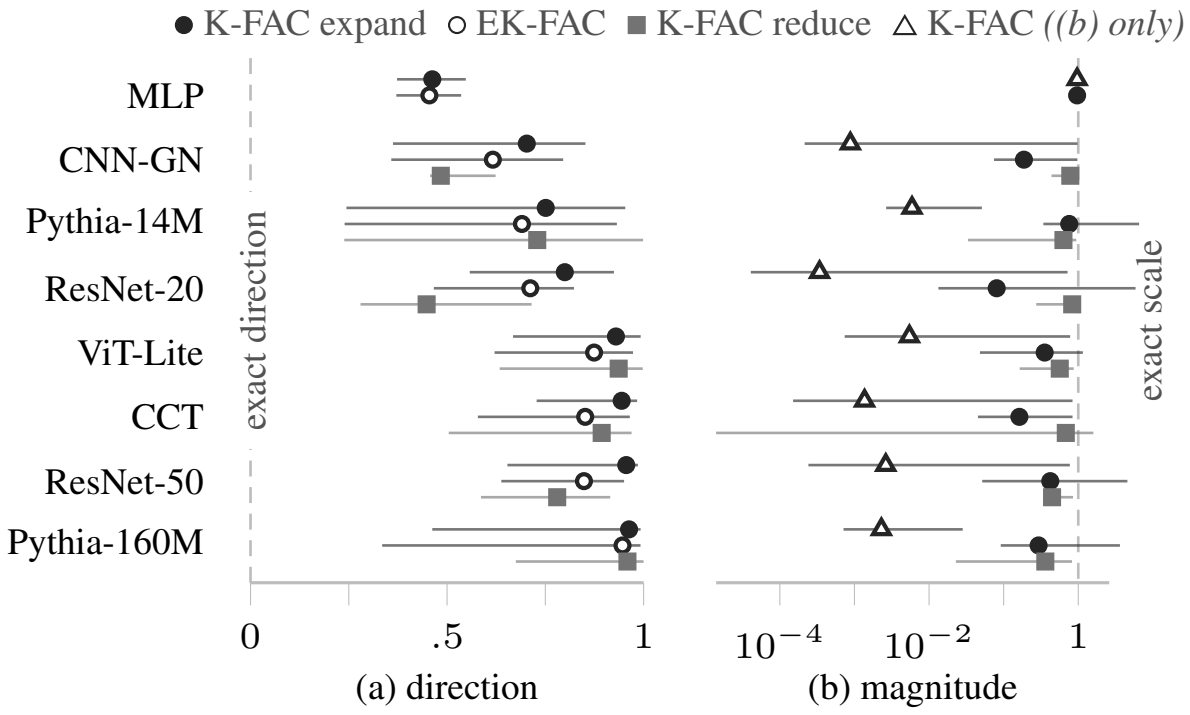}
  \vspace{-2.4pt}
  \caption{\textbf{K-FAC variants can better match the Fisher norm, but large directional errors remain.} (a) Relative Frobenius error after optimal rescaling. (b) Ratio of approximate to true Fisher block norms. Markers show medians across layers; bars show ranges. Final checkpoints: CIFAR-10 with AdamW (seed 0, true Fisher) and Pythia (Monte Carlo Fisher, three probe seeds).}
  \label{fig:kfacgap}
\end{figure}

K-FAC's structural approximations are well known but their relative contributions to the error are less clear. \Cref{fig:kfacgap} compares the direction and magnitude of approximate and exact Fisher blocks. K-FAC \emph{reduce} better matches the Frobenius norm on smaller networks. Yet both miss the direction of the true FIM (large scale-free errors). After optimal rescaling, EK-FAC's error closely matches K-FAC \emph{expand}'s across networks and individual layers \citep{george2018ekfac}, so even eigenvalue correction in this basis cannot remove most of the directional error. Thus, K-FAC variants fall short across the tested architectures, even without the error from omitted cross-layer blocks \ref{err:layer}. However, the respective contributions of the within-block approximations \ref{err:kron} and \ref{err:pos}, and how they interact are unclear.
\section{Decomposition of the FIM}
 \label{sec:dec}
\ifdefined\asymNVision\else
\def\asymNConv{30}
\def\asymNToken{17}
\def\asymNLm{24}
\def\asymNVision{47}
\def\asymSMedConv{0.052}
\def\asymSMedToken{0.082}
\def\asymSMedLm{0.129}
\def\asymHistYmaxVision{22}
\def\asymSMedVision{0.056}
\def\asymHistBin{0.05}
\def\asymHistXmax{0.45}
\def\asymHistYmax{15}
\def\asymSMax{0.41}
\def\asymEvoNconv{30}
\def\asymEvoNtoken{14}
\def\asymEvoConvInit{0.12}
\def\asymEvoConvLast{0.23}
\def\asymEvoTokenInit{0.03}
\def\asymEvoTokenLast{0.38}
\def\asymFloorConv{0.23}
\def\asymEkConv{0.73}
\def\asymFloorToken{0.29}
\def\asymEkToken{0.89}
\def\asymFloorLm{0.36}
\def\asymEkLm{0.79}
\def\asymFloorMax{0.64}
\def\bandNConv{9}
\def\bandDmaxConv{7}
\def\bandOneConv{0.86}
\def\bandFarConv{0.14}
\def\bandEzeroConv{0.95}
\def\bandEfullConv{0.02}
\def\bandBmaxConv{6}
\def\bandNToken{14}
\def\bandDmaxToken{7}
\def\bandOneToken{0.51}
\def\bandFarToken{0.16}
\def\bandEzeroToken{0.95}
\def\bandEfullToken{0.05}
\def\bandBmaxToken{6}
\def\bandNLm{24}
\def\bandDmaxLm{127}
\def\bandOneLm{0.35}
\def\bandFarLm{0.23}
\def\bandEzeroLm{0.82}
\def\bandEfullLm{0.12}
\def\bandBmaxLm{96}
\def\bandEmidLm{0.62}
\fi
We identify where Kronecker approximations lose information. We first show that, in weight-sharing layers, approximations using Kronecker products of symmetric factors are orthogonal to the component of $\Fish_\ell$ arising from antisymmetric cross-position factors. We then decompose $\Fish_\ell$ exactly to isolate the terms omitted by approximations \ref{err:kron} and \ref{err:pos}, and quantify their signed contributions to $\normF{\Fish_\ell}^2$.

\subsection{Symmetric and Antisymmetric Parts}
Let $\mt{A}:=\mt{A}_{\ell,n,t,t'}$ and $\mt{G}:=\mt{G}_{\ell,n,t,t'}$, and define $\sym{\mt{X}}:=\tfrac12(\mt{X}+\mt{X}^\top)$ and $\skewop{\mt{X}}:=\tfrac12(\mt{X}-\mt{X}^\top)$. 
\begin{proposition}[proved in \cref{app:proof_symasym}]
\label{prop:symasym}
Since $\mt{A}_{\ell,n,t',t}=\mt{A}^\top$ and $\mt{G}_{\ell,n,t',t}=\mt{G}^\top$, grouping $(t,t')$ and $(t',t)$ in \cref{eq:layer_block} gives, for each pair $t\neq t'$, $2\big(\sym{\mt{A}}\otimes\sym{\mt{G}}+\skewop{\mt{A}}\otimes\skewop{\mt{G}}\big).$ Every Kronecker product of two symmetric factors is Frobenius-orthogonal to $\skewop{\mt{A}}\otimes\skewop{\mt{G}}$.
\end{proposition}

\begin{figure}[t]
  \centering
  \ifdefined\asymNVision\else\input{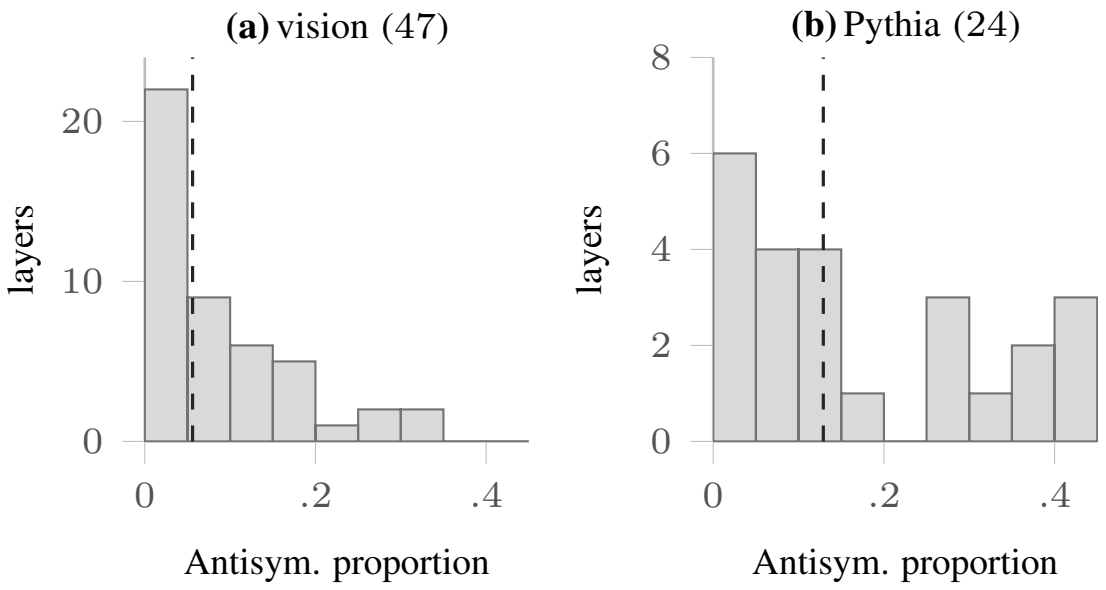}\fi

\def\ahW{2.54}    
\def\ahH{2.54}    
\def\ahTick{0.48} 
\def\ahName{0.44} 
\def\ahGap{0.30}  
\pgfmathsetmacro{\xHa}{\ahName+\ahTick}
\pgfmathsetmacro{\xHb}{\xHa+\ahW+\ahGap+\ahName+\ahTick}

\begin{tikzpicture}
\pgfplotsset{
  ahax/.style={
    font=\scriptsize, width=\ahW cm, height=\ahH cm, scale only axis,
    anchor=north west,
    axis line style={draw=cRule, line width=.5pt},
    tick align=outside, xtick style={draw=cRule}, ytick style={draw=cRule},
    every tick label/.append style={font=\scriptsize, color=cNote},
    axis x line*=bottom, axis y line*=left,
    enlarge x limits=false, enlarge y limits=false, clip=true,
    minor tick num=0,
    xmin=0, xmax=\asymHistXmax, xtick={0,0.2,0.4},
    xticklabels={$0$,$.2$,$.4$},
    xlabel={Antisym. proportion},
    xlabel style={font=\scriptsize, yshift=1pt,
                  text height=1.5ex, text depth=0.7ex},
  },
  ahbar/.style={ybar interval, fill=cFill, draw=cInkB, line width=.4pt},
}
\def\ahhead#1#2{%
  \node[anchor=south, inner sep=0pt, font=\scriptsize, align=center,
        text width=\ahW cm]
    at ($(#1.north west)!0.5!(#1.north east)+(0,0.08cm)$) {#2};}
\def\ahside#1#2{%
  \node[rotate=90, anchor=south, inner sep=0pt, font=\scriptsize,
        align=center, text width=\ahH cm]
    at ($(#1.south west)!0.5!(#1.north west)+(-\ahTick cm-0.20cm,0)$) {#2};}
\newcommand{\ahpanel}[7]{%
  \begin{axis}[ahax, name=#1, at={(#2 cm,0)}, ymin=0, ymax=#6, ytick={#7}]
  \addplot[ahbar] table[col sep=comma, x=lo, y=n] {data/asym_hist_#3.csv};
  \addplot[draw=cInk, line width=.6pt, dashed, forget plot]
    coordinates {(#4,0) (#4,#6)};
  \end{axis}
  \ahhead{#1}{#5}%
  \ahside{#1}{layers}}

\ahpanel{hA}{\xHa}{vision}{\asymSMedVision}%
  {\textbf{(a)}\,vision ($\asymNVision$)}{24}{0,10,20}
\ahpanel{hB}{\xHb}{lm}{\asymSMedLm}%
  {\textbf{(b)}\,Pythia ($\asymNLm$)}{8}{0,2,4,6,8}

\path ([shift={(-3pt,-3pt)}]current bounding box.south west)
      ([shift={(3pt,3pt)}]current bounding box.north east);
\end{tikzpicture}
  \caption{\textbf{Antisymmetric-factor terms are present in every family, so
  every Kronecker approximation with symmetric factors is at least partly
  wrong.} Fraction of the block's squared Frobenius norm carried by the antisymmetric-factor terms in \textbf{(a)} vision layers and \textbf{(b)} Pythia projections. It gives a relative Frobenius error floor for symmetric Kronecker factors, with a median of $\asymFloorLm$ in Pythia.}
  \label{fig:asym}
\end{figure}

These antisymmetric-factor terms arise only when $T_\ell>1$. Their sum is orthogonal to any Kronecker approximation with symmetric factors, so any nonzero sum sets a lower bound on the approximation error (\cref{rem:asym_floor}). \Cref{fig:asym} shows that such terms are missing from these approximations on every family of layers; to see more precisely what approximations lose, we now decompose $\Fish_\ell$ exactly.

\subsection{Three-Term Decomposition of the FIM}
The rearrangement operator of \citet{vanloan2000ubiquitous} maps a nonzero Kronecker product to a rank-one matrix:

\begin{lemma}[Rearrangement operator \cite{vanloan2000ubiquitous}]
    \label{lem:rearr}
    There exists a linear bijection $\Rr : \R^{d_{\ell,\mathrm{in}} d_{\ell,\mathrm{out}} \times d_{\ell,\mathrm{in}} d_{\ell,\mathrm{out}}} \to \R^{d_{\ell,\mathrm{in}}^2 \times d_{\ell,\mathrm{out}}^2}$ that preserves the Frobenius inner product and satisfies $\Rr(\mt{A} \otimes \mt{G}) = \vect(\mt{A}) \vect(\mt{G})^\top$, for $\mt{A}\in\R^{d_{\ell,\mathrm{in}}\times d_{\ell,\mathrm{in}}}$ and $\mt{G}\in\R^{d_{\ell,\mathrm{out}}\times d_{\ell,\mathrm{out}}}$.
\end{lemma}

We define the empirical covariance between the vectorized activation and gradient factors over the $NT_\ell$ same-position pairs $(n,t)$: $\mt{\Sigma}_\ell := \Eemp{\mathcal{I}_\ell}\big[ \big(\vect(\mt{A}_{\ell,n,t,t}) - \vect(\bar{\mt{A}}_\ell)\big) \big(\vect(\mt{G}_{\ell,n,t,t}) - \vect(\bar{\mt{G}}_\ell)\big)^\top \big]$, where $\bar{\mt{A}}_\ell$ and $\bar{\mt{G}}_\ell$ are the mean same-position factors. This gives the following decomposition of \cref{eq:layer_block} (proved in \cref{app:proof_3terms}).
\begin{theorem}Under the assumptions of \cref{sec:fim}, the FIM block decomposes exactly as
\label{thm:kfac3terms}
\begin{equation}
\label{eq:3terms}
  \Fish_\ell = \underbrace{\uFkfac{T_\ell\,\bar{\mt{A}}_\ell\otimes\bar{\mt{G}}_\ell}}_{\uFkfac{\Fish_\ell^{\mathrm{kfac}}:\ \text{K-FAC expand}}}
     +\underbrace{\uFcov{T_\ell\,\Rr^{-1}(\mt{\Sigma}_\ell)}}_{\substack{\uFcov{\Fish_\ell^{\mathrm{cov}}:\ \text{same-position}}\\\uFcov{\text{covariance}}}}
+\underbrace{\uFcross{\Fish_\ell^{\times}}}_{\substack{\uFcross{\text{cross-position}}\\\uFcross{\text{terms}}}}
\end{equation}
\begin{equation*}
  \Fkfac    =\Big(\frac1{NT_\ell}\sum_{n,t}\vt{a}_{\ell,n,t}\vt{a}_{\ell,n,t}^{\top}\Big)
   \otimes
   \Big(\frac1N\sum_{n,t}\mt{G}_{\ell,n,t,t}\Big),
\end{equation*}
\begin{equation*}
  \Fcov
  =T_\ell\,\Eemp{\mathcal{I}_\ell}\big[ (\mt{A}_{\ell,n,t,t}-\bar{\mt{A}}_\ell)\otimes(\mt{G}_{\ell,n,t,t}-\bar{\mt{G}}_\ell)\big],
\end{equation*}
\begin{equation*}
  \Fcross = \frac1N\sum_{n=1}^N\sum_{t\neq t'}\mt{A}_{\ell,n,t,t'}\otimes\mt{G}_{\ell,n,t,t'}. 
\end{equation*}
\end{theorem}

Each term carries one kind of information: $\Fkfac$ sees only the mean activation and the mean gradient factor, as if the two were uncorrelated and every position identical; $\Fcov$ puts back everything that the product of averages drops at a position, the information discarded by \ref{err:kron}; and $\Fcross$ puts back the interaction between distinct positions sharing the weights, the information discarded by \ref{err:pos}. $\Fkfac$ is exactly K-FAC \emph{expand} (\cref{def:sharingkfac}) and reduces to standard K-FAC when $T_\ell=1$ \cite{martens2015kfac}. K-FAC \emph{expand} is exact if and only if $\Fcov+\Fcross=\mt{0}$. When $T_\ell=1$, this is equivalent to zero empirical covariance across the $N$ examples between $\vect(\mt{A}_{\ell,n,1,1})$ and $\vect(\mt{G}_{\ell,n,1,1})$, and $\Fcov$ is then the matrix form of the error already characterized by \citet{martens2015kfac}. Splitting the block by position is the starting point of \citet{grosse2016kfc} and \citet{eschenhagen2023kfac}, while the exact four-term form, its signed Frobenius shares and the systematic measurement of each term are new here.

\subsection{Shares of the Decomposition}
\label{sec:shares}

Since the terms in \cref{eq:3terms} are not mutually orthogonal, their squared norms do not partition $\normF{\Fish_\ell}^2$. To account for these interactions, we define their $3\times3$ Gram matrix:

\begin{definition}
\label{def:gram}
For the terms $(\uFkfac{\Fish_\ell^{(1)}},\uFcov{\Fish_\ell^{(2)}},\uFcross{\Fish_\ell^{(3)}}):=(\Fkfac,\Fcov,\Fcross)$ of \cref{eq:3terms}, define the Gram matrix
$\mt{\Gamma}_\ell\in\R^{3\times3}$, $(\Gamma_\ell)_{ij}=\ipF{\Fish_\ell^{(i)}}{\Fish_\ell^{(j)}}$.
\end{definition}

The diagonal entries of $\mt{\Gamma}_\ell$ are the squared norms of the terms, and the off-diagonal entries are their Frobenius inner products. Expanding the squared norm of the block gives $\normF{\Fish_\ell}^2=\ipF{\sum_i\Fish_\ell^{(i)}}{\sum_j\Fish_\ell^{(j)}}=\mathbf 1^\top\mt{\Gamma}_\ell\mathbf 1$.
Thus, projecting each term onto $\Fish_\ell$ yields additive signed contributions to $\normF{\Fish_\ell}^2$, from which we define the shares.

\begin{table}[t]
  \centering
{\scriptsize
\setlength{\tabcolsep}{0pt}
\renewcommand{\arraystretch}{1.12}
\begin{tabular*}{\columnwidth}{@{\extracolsep{\fill}}l *{8}{c}@{}}
\toprule
& {\tiny MLP} & {\tiny CNN-GN} & {\tiny CCT} & {\tiny ResNet-20} & {\tiny ResNet-50} & {\tiny ViT-Lite} & {\tiny Pythia-14M} & {\tiny Pythia-160M} \\
\midrule
$\Fkfac$ & \textbf{0.90} & 0.13 & 0.04 & 0.05 & 0.08 & 0.14 & \textbf{0.51} & 0.08 \\
$\Fcov$ & 0.10 & 0.02 & 0.02 & 0.01 & 0.02 & 0.05 & 0.19 & 0.06 \\
$\Fcross$ & --- & \textbf{0.87} & \textbf{0.94} & \textbf{0.93} & \textbf{0.88} & \textbf{0.62} & 0.30 & \textbf{0.79} \\
\bottomrule
\end{tabular*}
}

  \caption{\textbf{K-FAC misses the true FIM in most models with shared weights, while cross-position terms keep the largest median share.} Each cell gives the median signed Fisher
  share across layers at the final checkpoint. Pythia uses Monte Carlo
  estimates.}
  \label{tab:sharesgrid}
\end{table}

\begin{definition}[Share and relative size]
\label{def:shares}
For $\Fish_\ell\neq\mt{0}$, each term splits into a projection onto $\Fish_\ell$ and a residual:
\begin{equation}
\label{eq:proj}
\Fish_\ell^{(i)}=s_\ell^{(i)}\,\Fish_\ell+\Fish_\ell^{(i)\perp},
  \qquad
  \ipF{\Fish_\ell^{(i)\perp}}{\Fish_\ell}=0 ,
\end{equation}
where the \emph{share} $s_\ell^{(i)}$ and the \emph{relative size} $\rho_\ell^{(i)}$ are
\begin{equation}
\label{eq:shares}
  s_\ell^{(i)}:= \frac{\ipF{\Fish_\ell^{(i)}}{\Fish_\ell}}
{\normF{\Fish_\ell}^2}=
  \frac{\big(\mt{\Gamma}_\ell\mathbf 1\big)_i}{\normF{\Fish_\ell}^2},
  \qquad
  \rho_\ell^{(i)}:=\frac{\normF{\Fish_\ell^{(i)}}}{\normF{\Fish_\ell}} .
\end{equation}
\end{definition}
For $\Fish_\ell^{(i)}\neq\mt 0$, $s_\ell^{(i)}/\rho_\ell^{(i)}$ is the Frobenius cosine between $\Fish_\ell^{(i)}$ and $\Fish_\ell$ (\cref{prop:shares:pyth}). The scale-free directional error (\cref{fig:kfacgap}a) is therefore 
\begin{equation}
\label{eq:eFstar_share}
  e_F^\star\big(\Fish_\ell^{(i)}\big)^2=1-\big(s_\ell^{(i)}/\rho_\ell^{(i)}\big)^2.
\end{equation}
Thus, $1-e_F^\star(\Fish_\ell^{(i)})^2$ is the fraction of $\normF{\Fish_\ell}^2$ explained by $\Fish_\ell^{(i)}$ alone under optimal real scaling (\cref{prop:shares:resc}).

\textbf{Reading the shares.}
A share reflects both the term's relative size and its alignment with the block. $\sum_i s_\ell^{(i)}=1$ (\cref{prop:shares:proj}) but shares are signed: they may be negative or exceed one. Since $\Fkfac$ and $\Fish_\ell$ are PSD, $\sFkfac\geq0$, while the covariance and cross-position shares may be negative.

\Cref{tab:sharesgrid} reports the shares at the end of training. In the measured weight-sharing vision networks, cross-position terms have large median shares, whereas the K-FAC term has a small median share. Pythia-14M is an exception. This motivates a closer examination of the cross-position term $\Fcross$.

\subsection{Cross-Position Terms: Mean and Covariance}
\label{sec:cross}
\Cref{thm:kfac3terms} separates $\Fkfac$ and $\Fcov$ by applying \cref{lem:meancov} to the $NT_\ell$ same-position pairs (see \cref{app:proof_3terms}). For weight-sharing layers with $T_\ell>1$, applying the same identity to the $NT_\ell(T_\ell-1)$ cross-position pairs $\mathcal I^\times_\ell:=\{(n,t,t'):t\neq t'\}$ gives
\begin{equation}
    \label{eq:cross_split}
    \Fcross=\Fcm+\Fxcov.
\end{equation}
Let $\bar{\mt A}^\times_\ell:=\Eemp{\mathcal I^\times_\ell}\big[\mt A_{\ell,n,t,t'}\big]$ and $\bar{\mt G}^\times_\ell:=\Eemp{\mathcal I^\times_\ell}\big[\mt G_{\ell,n,t,t'}\big]$ be the mean cross-position factors. With $T^\times_\ell:=T_\ell(T_\ell-1)$, the number of cross-position pairs of one example, we define
\begin{align*}
    &\Fcm := T^\times_\ell\,\bar{\mt A}^\times_\ell\otimes\bar{\mt G}^\times_\ell \\
    &\Fxcov := T^\times_\ell\,\Eemp{\mathcal I^\times_\ell}\big[(\mt A_{\ell,n,t,t'}-\bar{\mt A}^\times_\ell)\otimes(\mt G_{\ell,n,t,t'}-\bar{\mt G}^\times_\ell)\big]
\end{align*}

Like $\Fkfac$, the \emph{cross-position mean} $\Fcm$ is a Kronecker product of mean factors. The \emph{cross-position covariance} $\Fxcov$ is the counterpart of $\Fcov$ for distinct positions.

Applying the law of total covariance splits $\Fcov$ into the averaged activation--gradient covariance across examples at a fixed position and the covariance of the per-position mean factors across the $T_\ell$ positions; the same split applies to $\Fxcov$ over the $T^\times_\ell$ position pairs. Only the first part is activation--gradient coupling: a nonzero covariance term can also come from mean factors that vary from one position to another. The two parts are not separated in the experiments.

With $\Fcm=\Fxcov=\mt{0}$ for $T_\ell=1$, substituting \cref{eq:cross_split} into \cref{eq:3terms} gives the four-term decomposition:
\begin{equation}
\label{eq:4terms}
  \Fish_\ell=\Fkfac+\Fcov+\Fcm+\Fxcov=\sum_i\Fish_\ell^{(i)},
\end{equation}
where $i$ runs over $\{\mathrm{kfac},\mathrm{cov},\times\mathrm m,\times\mathrm{cov}\}$. The four terms distinguish same-position from
cross-position contributions, and products of mean factors from covariance terms. Applying \cref{def:shares} with the $4\times4$ Gram matrix (\cref{prop:shares}) gives the cross-position shares $\sFcm:=\ipF{\Fcm}{\Fish_\ell}/\normF{\Fish_\ell}^2$ and $\sFxcov:=\ipF{\Fxcov}{\Fish_\ell}/\normF{\Fish_\ell}^2$. By linearity, $\sFcm+\sFxcov=\sFcross$.

\textbf{Implications for K-FAC variants.}
\Cref{eq:4terms} relates both K-FAC variants (\cref{def:sharingkfac}) to the four terms:
\begin{itemize}[leftmargin=1.5em,itemsep=2pt,topsep=2pt,parsep=0pt]
    \item K-FAC \emph{expand} retains $\Fkfac$ alone, omitting all cross-position terms.
    \item K-FAC \emph{reduce} forms a single Kronecker product that combines $\Fkfac$, a rescaled $\Fcm$, and two mixed products of same- and cross-position mean factors absent from \cref{eq:4terms} (\cref{prop:refine}).
\end{itemize}
Neither variant explicitly models the covariance terms $\Fcov$ and $\Fxcov$, even though the share of $\Fxcov$ increases during training in several of the measured layers (\cref{fig:crossterms}a).

Moreover, the mean cross-position factors are symmetric because both $(t,t')$ and $(t',t)$ are in the average. Since $\Fkfac$, $\Fcov$, and $\Fcm$ use only symmetric factors, the entire antisymmetric-factor component identified in \cref{prop:symasym} lies in $\Fxcov$.
\section{Measuring Step Quality}
\label{sec:step}

How well does a Fisher approximation need to match the
matrix to produce a good natural gradient step?
In \cref{fig:shareskinds}, the two need not agree: inverting the Fisher gives more weight to low-curvature directions, which may contribute little to its Frobenius norm.

To study this distinction, we measure how well approximations recover the natural gradient descent (NGD) step (\cref{fig:inverse}) and how much curvature each of the four terms contributes along it.

\subsection{Local Quadratic Model and Step Quality}

Even a good update direction can yield a poor step if
its length is wrong.

We therefore measure how much of the optimal quadratic decrease an approximate step achieves, both at its original length and after optimal rescaling.

Let $\vt\gamma\neq\vt 0$ be the vector to precondition (the loss gradient with respect to $\vect(\mt W_\ell)$ in our experiments). We set the damping to $\alpha_\lambda$ times the block's mean eigenvalue, $\lambda:=\alpha_\lambda\,\tr(\Fish_\ell)/d_\ell>0$, where $d_\ell:=d_{\ell,\mathrm{in}}d_{\ell,\mathrm{out}}$. The damped Fisher block is $\Fish_{\ell,\lambda}:=\Fish_\ell+\lambda\mt I$. For any curvature approximation $\mt S\succeq\mt 0$, we use the same damping, giving the step $\vt\delta_S:=(\mt S+\lambda\mt I)^{-1}\vt\gamma$.

The exact layer-wise damped NGD step $\vt\delta_F:=\Fish_{\ell,\lambda}^{-1}\vt\gamma$ minimizes the local quadratic model $m(\vt\delta):=-\vt\gamma^\top\vt\delta +\tfrac12\vt\delta^\top\Fish_{\ell,\lambda}\vt\delta$. With $\nFl{\vt v}:= \sqrt{\vt v^\top \Fish_{\ell,\lambda}\vt v}$, the optimal decrease is $m(\vt 0)-m(\vt\delta_F)= \tfrac12\nFl{\vt\delta_F}^2$ (\cref{lem:qexp}).

\begin{definition}[Step quality]
\label{def:stepquality}
The quality $\eta(\vt\delta)$ of a step is the fraction of the optimal decrease achieved. The loss in quality is the squared relative error from the exact step in the $\Fish_{\ell,\lambda}$-norm. For nonzero steps, $\eta^\star$ measures the quality after optimal rescaling (\cref{rem:score}):
\begin{align}
\label{eq:step_loss}
  1-\eta(\vt\delta)
  &:=1-\frac{m(\vt\delta)}{m(\vt\delta_F)}
  =\frac{\nFl{\vt\delta-\vt\delta_F}^2}
        {\nFl{\vt\delta_F}^2},
  \\
\label{eq:eta_star}
  \eta^\star(\vt\delta)
  &:=\max_{c\in\R}
    \frac{m(c\,\vt\delta)}{m(\vt\delta_F)}
  =\frac{(\vt\delta^\top
         \Fish_{\ell,\lambda}\vt\delta_F)^2}
        {\nFl{\vt\delta}^2\nFl{\vt\delta_F}^2} .
\end{align}
\end{definition}

A step with $1-\eta(\vt\delta)>1$ is worse than no step: $m(\vt\delta)>m(\vt 0)$. For a descent direction, this happens exactly when the step is more than twice the optimal length in that direction. Like $e_F^\star$, $\eta^\star$ measures alignment independently of scale: it is the squared cosine in the $\Fish_{\ell,\lambda}$ inner product (\cref{fig:kfacgap}a). For any descent direction, the optimal multiplier is positive, so rescaling preserves the direction.

\subsection{The Four Terms Along the Exact Step}
A term that contributes little to the Fisher block in Frobenius norm may still contribute substantial curvature along the natural gradient step. Using \cref{eq:4terms}, we measure the fraction of curvature each term contributes along the exact step, $\pi^{(i)}:= \vt\delta_F^\top\Fish_\ell^{(i)}\vt\delta_F /\nFl{\vt\delta_F}^2$ (\cref{prop:stepterm}):
\begin{equation}
\label{eq:terms_body}
  \piFkfac+\piFcov+\piFcm+\piFxcov+\piFlam=1,
\end{equation}
where $\piFlam:=\lambda\norm{\vt\delta_F}^2/ \nFl{\vt\delta_F}^2>0$. Like the Frobenius shares (\cref{def:shares}), these shares can be negative for $i\neq\mathrm{kfac}$.


\begin{figure*}[t]
  \centering
  \input{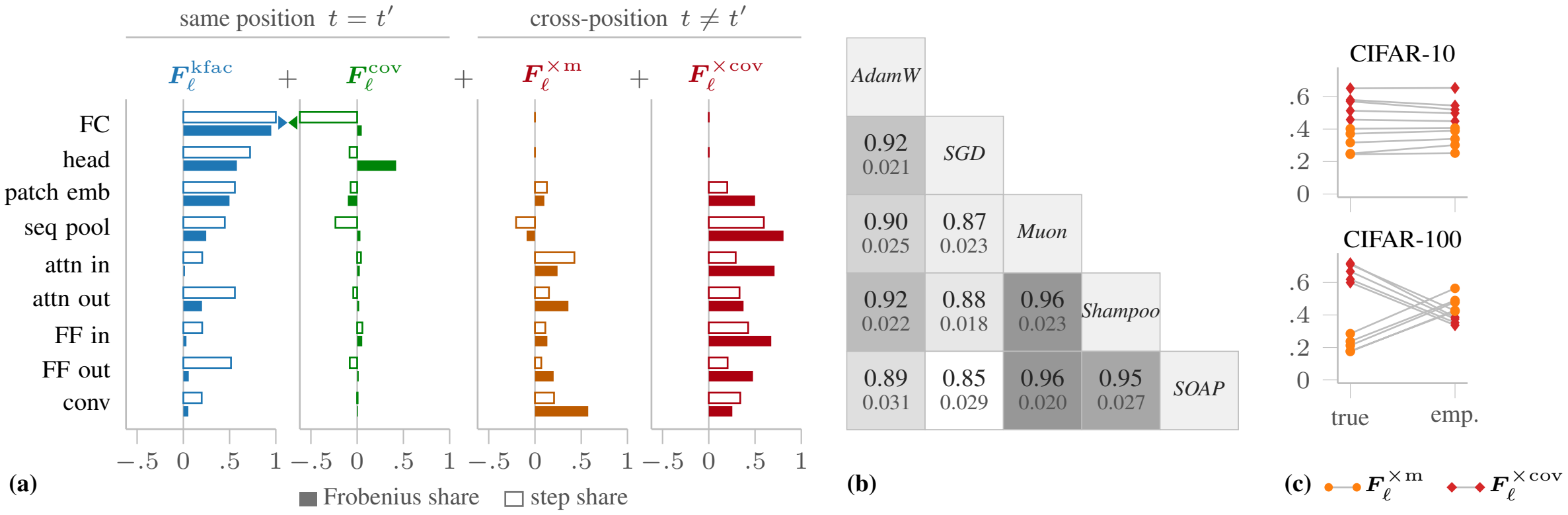}
  \vspace{0.9pt}
  \caption{\textbf{Fisher composition varies more across layers than across optimizers. In CCT, switching from the true to the empirical Fisher reverses the ordering of the cross-position terms on CIFAR-100.}
  \textbf{(a)} Most of the FIM norm is retained in the cross-position terms for weight-sharing layers. Median shares in the Fisher block (filled) and along the
  exact damped step (open). Arrows mark off-scale values. \textbf{(b)}
  The shares remain similar when changing the optimizer, especially between modern optimizers (Muon, Shampoo, SOAP). Spearman correlation between optimizer pairs is very high, and median absolute differences concur. \textbf{(c)} Comparison between the true and empirical FIM of the $\Fcm$ and $\Fxcov$ shares. The shares remain the same on CIFAR-10 but reverse on CIFAR-100. Each line connects the true and empirical
  Fisher estimates for one optimizer and one cross-position term in CCT.}
  \label{fig:shareskinds}
\end{figure*}

\begin{figure}[t]
  \centering
  \input{figures/fig_where}
  \vspace{-1.4pt}
  \caption{\textbf{(a) K-FAC \emph{reduce} error is predicted by the covariance part of the FIM}. Scale-free Frobenius error of K-FAC reduce versus the covariance share $\lvert \sFcov + \sFxcov \rvert$. \textbf{(b) Small K-FAC shares reflect a small relative norm in convolutions and poor alignment in transformer input projections.} K-FAC share $\sFkfac$ versus relative size $\rho_\ell^{(i)}$. Diagonals mark constant Frobenius cosine. CIFAR-10, true Fisher, AdamW, end of training, 3 seeds.}
  \label{fig:where}
\end{figure}

\section{Experiments}
\label{sec:exp}

\textbf{Protocol.}
We measure Fisher blocks in 55 layers in six vision architectures trained on CIFAR-10 and CIFAR-100 with five optimizers. We average over model labels exactly on sampled inputs and check sampling variability across probe halves. We score approximations and steps on held-out probes unless stated otherwise. For Pythia-14M and Pythia-160M we estimate the blocks by Monte Carlo. Vision results use CIFAR-10 and AdamW unless noted (\cref{app:protocol}).

\subsection{How Fisher Composition Varies}
\label{sec:exp31}

The Fisher blocks of weight-sharing vision networks are dominated by interactions between positions, but their nature depends on the layer. In \cref{fig:shareskinds}a, in convolutions, the cross-position mean-product term dominates, with a median share of 0.58. In attention input projections, cross-position covariance dominates, with a median share of 0.71. Across networks, the median combined cross-position share ranges from 0.62 to 0.94. This distribution remains similar across the five training optimizers, as shown in \cref{fig:shareskinds}b, where the shares have similar rankings and differ little for a typical layer and term. Rank correlations are highest among Muon, Shampoo, and SOAP, suggesting a closer resemblance in the Fisher structure of the networks they train. The leading term also persists across datasets in ResNet-20 and CCT. Its share can still shift, as in CCT's larger cross-position covariance share on CIFAR-100 (\cref{app:supp}), where the true and empirical Fisher disagree on which cross-position term is larger (\cref{fig:shareskinds}c). Yet, both put at least 0.80 in the total cross-position share across optimizers. The Pythia estimates suggest that cross-position terms can contribute very different shares across models: the median combined share is 0.30 in Pythia-14M and 0.79 in Pythia-160M. The models differ in probe coverage relative to block dimension, which limits the comparison (\cref{tab:sharesgrid,app:protocol}).

\begin{figure*}[t]
  \centering
  \input{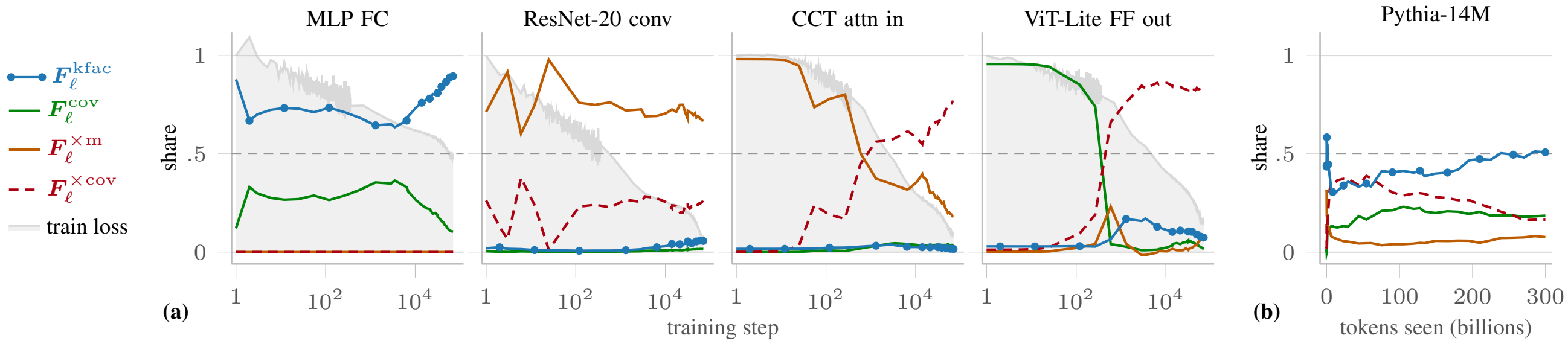}
  \vspace{-11.1pt}
  \caption{\textbf{Fisher composition follows different trajectories across layers.} The relative contributions of the four FIM decomposition terms remain stable throughout training in MLPs and convolutional networks, while cross-position covariance
becomes dominant in both transformer projections.
  \textbf{(a)} Shares of the FIM decomposition terms in four vision layers. \textbf{(b)} Median shares
  across 12 Pythia-14M projections. In both panels, $0.5$ marks equal
  shares.}
  \label{fig:fisherstructure}
\end{figure*}

\subsection{What the Layer Structures Reveal}

A small K-FAC share has different origins by layer. \cref{fig:where}b reveals that in convolutions the term is simply small relative to the block. In transformer input projections it aligns less with the block, so a larger term can still have a small share. The two cross-position terms also interact differently across layer types. Their median Frobenius cosine is positive in convolutions and negative in token layers, so the terms can partially cancel in token layers (\cref{fig:suppgram}).

The decomposition suggests which terms to test in richer approximations. Adding the cross-position mean term to K-FAC \emph{expand} reduces scale-free block error more where that term has a larger share (\cref{fig:crossterms}b). For \emph{reduce}, which already includes cross-position mean factors, \cref{fig:where}a reveals that its error is deeply related to the neglected covariance share. This motivates testing a covariance correction in transformer input projections.

\begin{figure}[t]
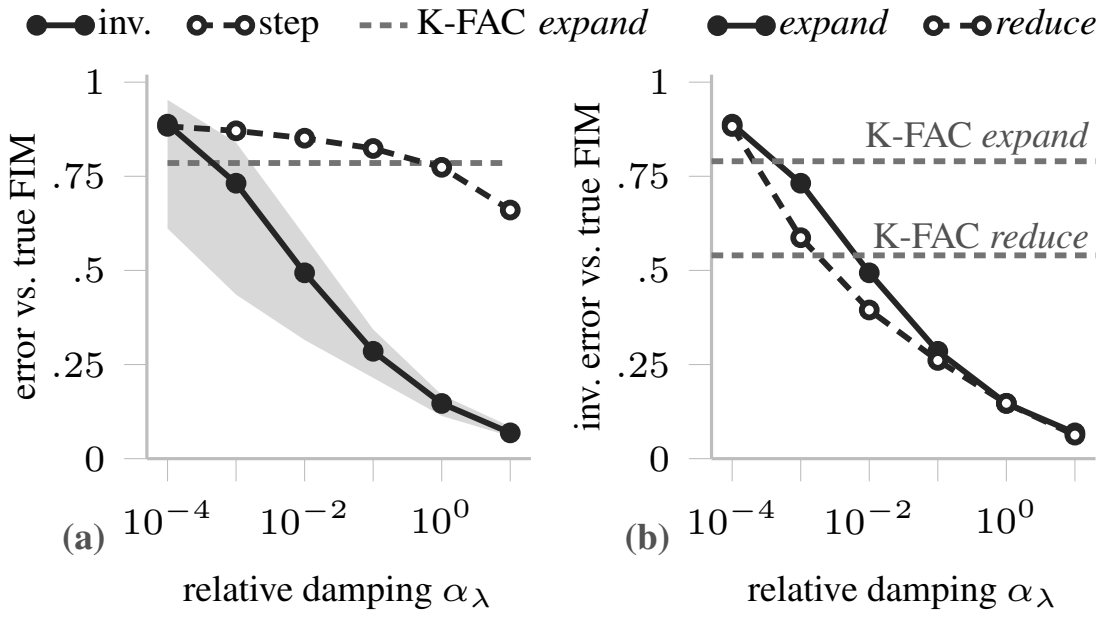

  \centering
  \ifdefined\dinvLo\else\input{data/suppd_inverse_meta}\fi
\def\siSide{2.54}  
\input{figures/suppd_style}

\tikzset{blockrule/.style={tStrucC, mark=none,
                           dash pattern=on 2.2pt off 1.6pt}}

\begin{tikzpicture}

\begin{axis}[
  name=lens, xmode=log, suppd, suppdalpha,
  width=\siSide cm, height=\siSide cm,
  ymin=0, ymax=1.02, ytick={0,0.25,0.5,0.75,1},
  yticklabels={$0$,$.25$,$.5$,$.75$,$1$},
  ylabel={error vs.\ true FIM},
  clip=true,
]
\addplot[draw=none, forget plot, name path=ivlo]
  table[col sep=comma, x=x, y=inv_lo] {data/suppd_inv.csv};
\addplot[draw=none, forget plot, name path=ivhi]
  table[col sep=comma, x=x, y=inv_hi] {data/suppd_inv.csv};
\addplot[suppdband, fill=cInk, forget plot] fill between[of=ivlo and ivhi];
\addplot[blockrule]
  table[col sep=comma, x=x, y=matrix] {data/suppd_inv.csv};
\addplot[tStrucB] table[col sep=comma, x=x, y=step] {data/suppd_inv.csv};
\addplot[tStruc]  table[col sep=comma, x=x, y=inv]  {data/suppd_inv.csv};
\end{axis}

\begin{axis}[
  name=struc, xmode=log, suppd, suppdalpha,
  at={($(lens.south east)+(34pt,0pt)$)}, anchor=south west,
  width=\siSide cm, height=\siSide cm,
  ymin=0, ymax=1.02, ytick={0,0.25,0.5,0.75,1},
  yticklabels={$0$,$.25$,$.5$,$.75$,$1$},
  ylabel={inv.\ error vs.\ true FIM},
  clip=true,
]
\addplot[tStruc]  table[col sep=comma, x=x, y=kfac]
  {data/suppd_inv_struct.csv};
\addplot[tStrucB] table[col sep=comma, x=x, y=kfac_reduce]
  {data/suppd_inv_struct.csv};
\addplot[blockrule, forget plot]
  coordinates {(5e-5,\dinvMatrix) (2e1,\dinvMatrix)};
\addplot[blockrule, forget plot]
  coordinates {(5e-5,\dinvMatrixRed) (2e1,\dinvMatrixRed)};
\node[anchor=south east, font=\scriptsize, cNote, inner sep=1pt]
  at (axis cs:2e1,\dinvMatrix) {K-FAC \emph{expand}};
\node[anchor=south east, font=\scriptsize, cNote, inner sep=1pt]
  at (axis cs:2e1,\dinvMatrixRed) {K-FAC \emph{reduce}};
\end{axis}

\node[anchor=south, font=\scriptsize, inner sep=0pt, align=center,
      text width=4.90cm] at
  ($(lens.north west)!0.5!(lens.north east)+(0pt,6pt)$) {%
  \suppdkey{tStruc}{inv.}\quad
  \suppdkey{tStrucB}{step}\quad
  \suppdkey{blockrule}{K-FAC \emph{expand}}%
};
\node[anchor=south, font=\scriptsize, inner sep=0pt, align=center,
      text width=3.00cm] at
  ($(struc.north west)!0.5!(struc.north east)+(0pt,6pt)$) {%
  \suppdkey{tStruc}{\emph{expand}}\quad
  \suppdkey{tStrucB}{\emph{reduce}}%
};

\node[font=\scriptsize, cNote, anchor=base east] at
  ($(lens.south west)+(-4.26pt,-0.60cm)$) {\textbf{(a)}};
\node[font=\scriptsize, cNote, anchor=base east] at
  ($(struc.south west)+(-4.26pt,-0.60cm)$) {\textbf{(b)}};

\end{tikzpicture}
  \vspace{-1.9pt}
  \caption{\textbf{Damping reduces inverse error without improving the Fisher approximation.}
\textbf{(a)} For K-FAC expand, inverse error falls faster than step error as damping increases. The curves use the corresponding exact damped quantities as references. Shading is the interquartile range of inverse errors. \textbf{(b)} Relative inverse errors of K-FAC expand and reduce. Their difference narrows as damping increases. Horizontal lines in both panels mark the undamped Fisher block errors. The $33$ blocks with at least as many probes as dimensions across CIFAR-10 and CIFAR-100, end of training (\cref{app:protocol}).}
  \label{fig:inverse}
\end{figure}

\begin{figure}[t]
  \centering
  \input{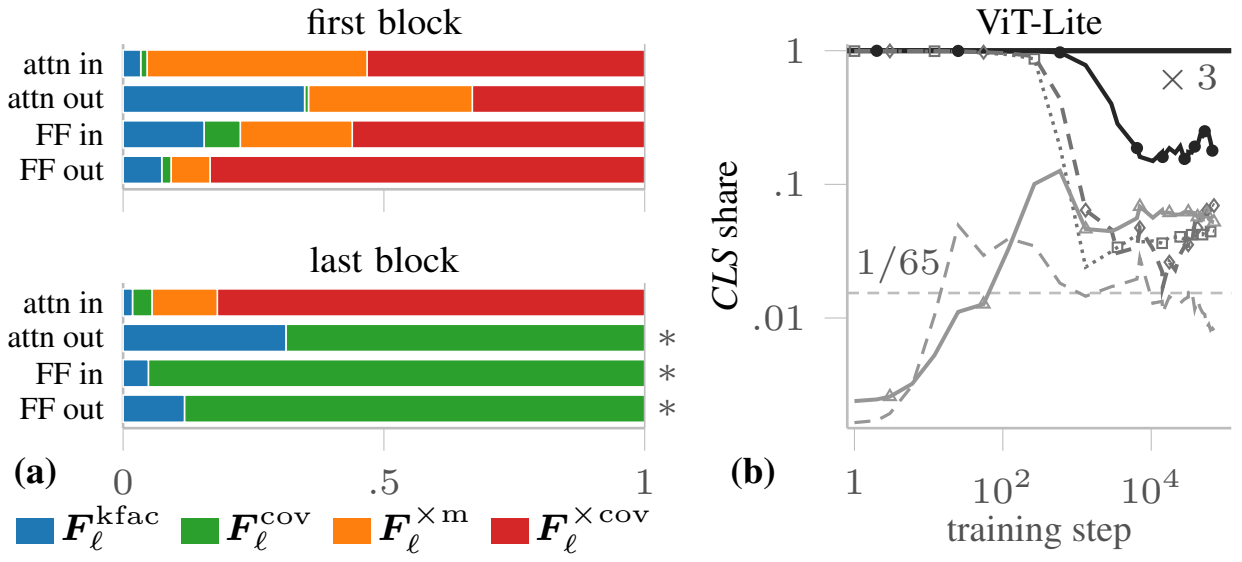}
  \vspace{-14.0pt}
  \caption{\textbf{CLS-only classification removes cross-position terms in three ViT-Lite projections.} \textbf{(a)} Fisher shares in the first and final blocks at the end of training. Asterisks mark projections where only the CLS token has a nonzero output gradient. \textbf{(b)} CLS token share across training in eight projections, with cross-position contributions split equally between the two positions. If every token had an equal share, the CLS token share would be at $1/65$ (dashed line). CIFAR-10, true Fisher, AdamW.}
  \label{fig:vitfinal}
\end{figure}

\subsection{Fidelity of Steps and Inverses}
\label{sec:expstep}
\ifdefined\dscN\else
\def\dscNTany{97}
\def\dscEtaTany{0.39}
\def\dscOverTany{41}
\def\dscWorseTany{98}
\def\dscNTqtr{63}
\def\dscEtaTqtr{0.38}
\def\dscOverTqtr{27}
\def\dscWorseTqtr{97}
\def\dscNThalf{56}
\def\dscEtaThalf{0.37}
\def\dscOverThalf{21}
\def\dscWorseThalf{96}
\def\dscNTone{30}
\def\dscEtaTone{0.39}
\def\dscOverTone{10}
\def\dscWorseTone{93}
\def\dscEtaSweepLo{0.24}
\def\dscEtaSweepHi{0.52}
\def\dscWorseSweepLo{63}
\def\dscWorseSweepHi{96}
\def\dscN{33}
\def\dscNboth{30}
\def\dscNTen{17}
\def\dscEtaTen{0.44}
\def\dscOverTen{7.0}
\def\dscWorseTen{88}
\def\dscNHundred{13}
\def\dscEtaHundred{0.35}
\def\dscOverHundred{11}
\def\dscWorseHundred{100}
\def\dscGapMed{0.021}
\def\dscGapHi{0.041}
\def\dscTenAll{55}
\def\dscTenCut{38}
\def\dscSpearFull{0.21}
\def\dscSpearNFull{97}
\def\dscRedNFull{82}
\def\dscRedBetterFull{38}
\def\dscRedExpFull{0.39}
\def\dscRedRedFull{0.40}
\def\dscSpearRestr{0.87}
\def\dscSpearNRestr{30}
\def\dscRedNRestr{23}
\def\dscRedBetterRestr{17}
\def\dscRedExpRestr{0.35}
\def\dscRedRedRestr{0.43}
\fi

A term's Frobenius share can be uncorrelated with its rescaled step fidelity as shown in \cref{fig:shareskinds}a. In feed-forward output projections, the K-FAC term contributes little to the block but accounts for about half of the damped curvature along the exact step at the reference damping. However, most of the gain does not rely on better fidelity to the Fisher. On CIFAR-10, K-FAC \emph{reduce} fits Fisher blocks with large cross-position mean shares better than K-FAC \emph{expand}, yet \cref{fig:inverse}b shows that both recover similar median fractions of the optimal quadratic decrease after step rescaling, and the gain mainly comes from increasing the damping.

A step applies the damped inverse to a particular gradient. To compare the inverse matrices themselves, \cref{fig:inverse} varies only $\lambda$, holding the Fisher block and its approximation fixed. As the shared $\lambda I$ term dominates, both inverses approach $\lambda^{-1}I$, so the relative error between them falls while block fidelity stays fixed.

In practice, better FIM approximations should be evaluated through the lens of their downstream application. When using the inverse FIM, better approximation can come from increasing the damping only.

\subsection{Fisher Structure Across Tokens and Time}

Gradient flow can suppress cross-position terms even with shared weights. In the ViT-Lite transformer, there exist two types of positions (tokens): patch tokens and the classification token (CLS), a learnable token appended to the input sequence whose final representation aggregates information from the sequence for prediction. In \cref{fig:vitfinal}a, only the CLS token has a nonzero preactivation gradient at the attention output and in both feed-forward projections. Every pair of distinct positions includes a zero gradient, so both cross-position terms vanish. CLS can contribute disproportionately even when patch gradients are present. \cref{fig:vitfinal}b displays the evolution of the CLS share across training. After training, its share is roughly 3--11 times the uniform reference $1/65$ (i.e.\ if all $65$ tokens had the same contribution to the Fisher) in four of the five projections with cross-position interactions. During training, the CLS contribution changes across layers, but remains far from a uniform reference behavior.

The balance between Fisher terms also follows different trajectories across layers. In \cref{fig:fisherstructure}, mean products remain dominant in the MLP and ResNet-20 convolution, whereas covariance overtakes them in the CCT attention input projection. Across the measured Pythia-14M projections, the median mean-product share falls below half and then rises above it again. When assessing a Fisher approximation in a model, it may help to check whether the dominant cross-position terms change across layers and training stages or if there exist any special positions (e.g., CLS token).

\section{Conclusion}
We introduced an exact four-term decomposition of layer-wise FIM blocks that separates mean products from covariance, within and across positions. It reveals distinct patterns across layer types, persisting across the optimizers and datasets studied. In ViT-Lite, the decomposition shows how gradient flow shapes the Fisher, with both cross-position terms vanishing where only the CLS token receives a preactivation gradient. The decomposition reveals where Kronecker approximations lose information and identifies a component that no sum of Kronecker products with symmetric factors can capture. Yet the terms that contribute most to the FIM norm need not be those that matter most for the natural gradient step: a smaller Frobenius error does not guarantee a better step. Our findings suggest designing Fisher approximations around each layer's structure and scoring them on their intended use.

\textbf{Limitations.}
Our analysis excludes cross-layer interactions. All Fisher estimates rely on finite probe sets, with additional Monte Carlo noise on Pythia. Agreement across probe halves does not guarantee accuracy, and quantities involving the Fisher inverse are sensitive to estimation error. We assess step quality only on vision models, using a local quadratic model rather than measuring training performance.
\section*{AI Use Statement}
Large language models (LLMs) were used in a limited, assistive capacity in preparing this work: to assist with coding and implementing experimental scripts, defining the experimental design, to aid in literature discovery (with all cited works independently read and verified by the authors), and to polish the manuscript through grammar, vocabulary, and phrasing refinements. All theoretical derivations and proofs, the methodology, and the scientific analysis were carried out solely by the authors. All AI-assisted code and text edits were thoroughly verified by the authors, who take full responsibility for the entire content of the paper.
\section*{Impact Statement}
This paper presents work whose goal is to advance the field of Machine
Learning. There are many potential societal consequences of our work, none which we feel must be specifically highlighted here.
\bibliography{references}
\bibliographystyle{icml2027}
\newpage
\appendix
\onecolumn
\raggedbottom

\section{Detailed Preliminaries}
\label{app:linear_algebra}

This appendix gathers what the main text uses. \Cref{sec:vec} fixes the $\vect$ and $\otimes$
conventions and proves the identities we need. \Cref{sec:statprelim} states the
regularity conditions behind the FIM's two readings, score covariance and expected Hessian.

\subsection{Linear Algebra Toolkit}
\label{sec:vec}

\begin{definition}[Vectorization]
\label{def:vec}
For $\mt{M}\in\R^{p\times q}$, $\vect(\mt{M})\in\R^{pq}$ denotes the stacking of the \emph{columns} of $\mt{M}$:
$\vect(\mt{M})_{(j-1)p+i}=M_{ij},\quad 1\le i\le p,\ 1\le j\le q.$\footnote{The row-stacking convention is also common. It amounts to $\vect(\mt{M}^\top)$ and swaps the order of the two factors in every Kronecker product below. Unless stated otherwise, only the column convention is used throughout this document.}
\end{definition}

Vectorization only relabels the entries of a matrix, so it keeps both the linear structure and the
Frobenius geometry:

\begin{proposition}[Properties of $\vect$]
\label{prop:vec}
For $\mt{M},\mt{M}'\in\R^{p\times q}$ and $c\in\R$:
\begin{enumerate}[label=(\roman*), ref=\theproposition(\roman*)]
    \item\label[proposition]{prop:vec:lin}
    $\vect(\mt{M}+c \mt{M}')=\vect(\mt{M})+c\vect(\mt{M}')$;
    \item\label[proposition]{prop:vec:ip}
    $\vect(\mt{M})^\top\vect(\mt{M}')=\ipF{\mt{M}}{\mt{M}'}$, hence $\norm{\vect(\mt{M})}=\normF{\mt{M}}$.
\end{enumerate}
\end{proposition}
\begin{proof}
Both identities are sums over the same $pq$ entries, since $\vect$ is a bijection from $\{(i,j)\}$ to
$\{1,\dots,pq\}$ and $\ipF{\mt{M}}{\mt{M}'}=\tr(\mt{M}^\top \mt{M}')=\sum_{i,j}M_{ij}M'_{ij}$.
\end{proof}

\Cref{prop:vec:lin} lets us center matrices and vectors interchangeably, $\vect(\mt{M})-\vect(\mt{M}')=\vect(\mt{M}-\mt{M}')$.
\Cref{prop:vec:ip} lets us measure a matrix after vectorizing it.

\paragraph{Kronecker Product.}
\label{sec:kron}

\begin{definition}[Kronecker product]
\label{def:kron}
For $\mt{A}\in\R^{m\times n}$ and $\mt{B}\in\R^{p\times q}$, $\mt{A}\otimes \mt{B}\in\R^{mp\times nq}$ is the block matrix $(A_{ij}\mt{B})_{1\le i\le m,\,1\le j\le n}$ --- the first factor indexes the blocks, the second sits inside --- so
$(\mt{A}\otimes \mt{B})_{(i-1)p+k,\;(j-1)q+k'}=A_{ij}\,B_{kk'}.$
\end{definition}

The Kronecker product has many practical properties; here are the ones used in this paper:

\begin{proposition}[Properties of the Kronecker product]
\label{prop:kron}
For matrices of compatible sizes:
\begin{enumerate}[label=(\roman*), ref=(\roman*)]
    \item\label{prop:kron:bilin} $\otimes$ is bilinear;
    \item\label{prop:kron:transp} $(\mt{A}\otimes \mt{B})^{\top}=\mt{A}^{\top}\otimes \mt{B}^{\top}$; in particular $\mt{A}\otimes \mt{B}$ is symmetric as soon as $\mt{A}$ and $\mt{B}$ are;
    \item\label{prop:kron:mix} (mixed product) $(\mt{A}\otimes \mt{B})(\mt{A}'\otimes \mt{B}')=(\mt{A}\mt{A}')\otimes(\mt{B}\mt{B}')$;
    \item\label{prop:kron:outer} for vectors $\vt{u},\vt{v}$ of any sizes: $\vect(\vt{u}\vt{v}^{\top})=\vt{v}\otimes \vt{u}$, the first factor again being the outer one;
    \item\label{prop:kron:tr} (trace and inner product) $\tr(\mt{A}\otimes \mt{B})=\tr(\mt{A})\tr(\mt{B})$ for square factors, and
    \begin{equation*}
        \ipF{\mt{A}\otimes \mt{B}}{\mt{A}'\otimes \mt{B}'}=\ipF{\mt{A}}{\mt{A}'}\,\ipF{\mt{B}}{\mt{B}'},
        \qquad\text{hence}\qquad
        \normF{\mt{A}\otimes \mt{B}}=\normF{\mt{A}}\,\normF{\mt{B}};
    \end{equation*}
    \item\label{prop:kron:spec} if $\mt{A}=\mt{U}\mt{\Delta}\mt{U}^\top$ and $\mt{B}=\mt{V}\mt{\Theta}\mt{V}^\top$ are symmetric (orthonormal spectral decompositions, $\mt{\Delta}=\diag(\delta_i)$, $\mt{\Theta}=\diag(\vartheta_k)$), then $\mt{A}\otimes \mt{B}=(\mt{U}\otimes \mt{V})(\mt{\Delta}\otimes\mt{\Theta})(\mt{U}\otimes \mt{V})^\top$ is an orthonormal spectral decomposition of $\mt{A}\otimes \mt{B}$, with eigenvalues the products $\delta_i\vartheta_k$;
    \item\label{prop:kron:inv} if $\mt{A}$ and $\mt{B}$ are invertible, so is $\mt{A}\otimes \mt{B}$, with $(\mt{A}\otimes \mt{B})^{-1}=\mt{A}^{-1}\otimes \mt{B}^{-1}$;
    \item\label{prop:kron:vec} for $\mt{A}\in\R^{n'\times q'}$, $\mt{M}\in\R^{p'\times q'}$, $\mt{B}\in\R^{m'\times p'}$: $\vect(\mt{B}\mt{M}\mt{A}^{\top})=(\mt{A}\otimes \mt{B})\,\vect(\mt{M})$.
\end{enumerate}
\end{proposition}
\begin{proof}
\ref{prop:kron:bilin}, \dots, \ref{prop:kron:outer} are read off the entrywise formula of \cref{def:kron}, and so is the trace identity of
\ref{prop:kron:tr} (the diagonal entries of $\mt{A}\otimes \mt{B}$ are the products $A_{ii}B_{kk}$); \ref{prop:kron:transp} and \ref{prop:kron:mix} then give
$\ipF{\mt{A}\otimes \mt{B}}{\mt{A}'\otimes \mt{B}'}=\tr\big((\mt{A}^\top \mt{A}')\otimes(\mt{B}^\top \mt{B}')\big)=\tr(\mt{A}^\top \mt{A}')\tr(\mt{B}^\top \mt{B}')$.
In \ref{prop:kron:spec}, $\mt{U}\otimes \mt{V}$ is orthogonal by \ref{prop:kron:transp} and \ref{prop:kron:mix}, since $(\mt{U}\otimes \mt{V})^\top(\mt{U}\otimes \mt{V})=(\mt{U}^\top \mt{U})\otimes(\mt{V}^\top \mt{V})=\mt{I}$,
and $\mt{\Delta}\otimes\mt{\Theta}$ is diagonal with entries $\delta_i\vartheta_k$. \ref{prop:kron:inv} is \ref{prop:kron:mix} again:
$(\mt{A}\otimes \mt{B})(\mt{A}^{-1}\otimes \mt{B}^{-1})=\mt{I}\otimes \mt{I}=\mt{I}$. In \ref{prop:kron:vec}, both sides have
$(j-1)m'+i$-th entry $\sum_{k,k'}B_{ik}M_{kk'}A_{jk'}$, by \cref{def:vec} and \cref{def:kron}.
\end{proof}

\subsection{Statistical Preliminaries}
\label{sec:statprelim}

Let $p(y\mid \vt{x},\vt\theta)$ be a probabilistic model with parameters $\vt\theta\in\R^P$, the inputs
$\vt{x}$ drawn from $p_{\mathrm{data}}(\vt{x})$ and the labels $y$ in $\mathcal{Y}$.

\begin{definition}[Score and Hessian]
\label{def:score}
Let $\vt{s}(\vt{x},y;\vt\theta)=\nabla_{\vt\theta}\log p(y\mid \vt{x},\vt\theta)\in\R^P$ be the score and
$\nabla^2_{\vt\theta}\log p(y\mid \vt{x},\vt\theta)\in\R^{P\times P}$ the Hessian of the log-likelihood at $\vt\theta$.
\end{definition}

\begin{assumption}[Regularity]
\label{ass:reg}
Let $\mu$ be a dominating measure on $\mathcal{Y}$ (Lebesgue if $\mathcal{Y}$ is continuous, counting if $\mathcal{Y}$ is finite). For every $\vt{x}$:
\begin{enumerate}[label=(\roman*), ref=(\roman*)]
  \item\label{ass:reg:diff} for $\mu$-almost every $y$ in the set of \ref{ass:reg:supp}, $\vt{\theta}\mapsto\log p(y\mid \vt{x},\vt{\theta})$ is twice differentiable;
  \item\label{ass:reg:supp} the set $\{y:p(y\mid \vt{x},\vt{\theta})>0\}$ does not depend on $\vt{\theta}$;
  \item\label{ass:reg:dom} $\norm{\nabla_{\vt{\theta}}p}$ and $\normF{\nabla^2_{\vt{\theta}}p}$ are, locally in $\vt{\theta}$, dominated by a $\mu$-integrable function;
  \item\label{ass:reg:mom} $\mathbb{E}_{y\sim p(\cdot\mid \vt{x},\vt{\theta})}\big[\norm{\vt{s}}^2\big]<\infty$ and $\mathbb{E}_{y\sim p(\cdot\mid \vt{x},\vt{\theta})}\big[\normF{\nabla^2_{\vt{\theta}}\log p}\big]<\infty$. Moreover, $\mathbb{E}_{\vt{x}\sim p_{\mathrm{data}}}\mathbb{E}_{y\sim p(\cdot\mid \vt{x},\vt{\theta})}\big[\norm{\vt{s}}^2\big]<\infty$.
\end{enumerate}
\end{assumption}

\ref{ass:reg:diff}, \ref{ass:reg:supp}, \ref{ass:reg:dom} let us differentiate $\int p(y\mid \vt{x},\vt{\theta})\,d\mu(y)=1$ twice under the
integral sign, and \ref{ass:reg:mom} keeps the resulting matrices finite. Two consequences follow, both proved
in \cref{app:proofs_short}. First, the score is centered under the model,
$\mathbb E_{y\sim p(\cdot\mid \vt{x},\vt\theta)}[\vt{s}]=\vt{0}$, so $\Fish_N^{\mathrm{true}}$ is a covariance and not
only a second moment. Second, that covariance equals the expected negative Hessian
(\cref{prop:typeII}). Both require the expectation to be taken under the model, which is exactly what
the empirical FIM (\cref{def:empfim}) gives up by using $\delta_{y_n}$.

\paragraph{Where the average over examples comes from.}
\Cref{def:fim} averages over the $N$ training inputs. It comes from the FIM of the joint model
$p(\vt{x},y\mid\vt\theta)=p_{\mathrm{data}}(\vt{x})\,p(y\mid \vt{x},\vt{\theta})$,
\begin{equation}
\label{eq:basefim}
\Fish^{\mathrm{pop}}(\vt{\theta})
= \mathbb{E}_{\vt{x}\sim p_{\mathrm{data}}}\ \mathbb{E}_{y\sim p(\cdot\mid \vt{x},\vt{\theta})}
  \big[\vt{s}(\vt{x},y;\vt{\theta})\,\vt{s}(\vt{x},y;\vt{\theta})^{\top}\big],
\end{equation}
where the unknown $p_{\mathrm{data}}$ is replaced by the empirical measure
$\widehat p_{\mathcal{D}}=\frac1N\sum_n\delta_{\vt{x}_n}$\footnote{$\delta_{\vt{x}_n}$ is the Dirac mass at $\vt{x}_n$,
which puts all its mass on $\vt{x}=\vt{x}_n$.}. Only the conditional $p(y\mid \vt{x},\vt\theta)$ depends on $\vt\theta$,
so the input distribution contributes no score term to \cref{eq:basefim}.

\begin{proposition}[proved in \cref{app:proofs_short}]
\label{prop:fimconv}
Fix $\vt\theta$ and assume that $\vt x\mapsto\mathbb E_{y\sim p(\cdot\mid\vt x,\vt\theta)}[\vt s\vt s^\top]$ is measurable, as
\cref{eq:basefim} already requires. If $(\vt{x}_n)_{n\ge1}$ is an i.i.d.\ sequence with law $p_{\mathrm{data}}$ and
$\Fish_N^{\mathrm{true}}$ is built on its first $N$ terms, then, under
\cref{ass:reg}, $\Fish_N^{\mathrm{true}}(\vt{\theta}) \xrightarrow[N \to \infty]{} \Fish^{\mathrm{pop}}(\vt{\theta})$
almost surely.
\end{proposition}

In practice we therefore compute the FIM through $\Fish_N^{\mathrm{true}}$. The label expectation inside it is a property of the model alone, so a Monte Carlo estimate makes it as accurate as we are willing to pay for.

\section{Proofs}

\subsection{Proofs for \cref{sec:shortcomings}}
\label{app:proofs_short}

Throughout this section $\vt\theta$ is fixed, $\mu$ is the dominating measure of \cref{ass:reg}, and
every integral in $y$ is taken with respect to $\mu$. We write $p=p(y\mid \vt{x},\vt\theta)$ and
$\vt{s}=\vt{s}(\vt{x},y;\vt\theta)$ for short.

\paragraph{Differentiating under the integral sign.}
Items \ref{ass:reg:diff}--\ref{ass:reg:dom} of \cref{ass:reg} let us differentiate the normalization identity $\int p\,d\mu(y)=1$ twice:
\begin{equation}
  \int \nabla_{\vt\theta}p\,d\mu(y)=\nabla_{\vt\theta}\!\int p\,d\mu(y)=\vt{0},
  \qquad
  \int \nabla^2_{\vt\theta}p\,d\mu(y)=\nabla^2_{\vt\theta}\!\int p\,d\mu(y)=\mt{0}.
  \label{eq:diff_under}
\end{equation}
Item \ref{ass:reg:supp} keeps $\log p$, and the ratios below, well defined on a set that does not move with $\vt\theta$,
and item \ref{ass:reg:dom} is the domination that lets us swap $\nabla_{\vt\theta}$ and $\int$.

Write $\mathcal Y_{\vt x}:=\{y:p(y\mid\vt x,\vt\theta)>0\}$, which does not depend on $\vt\theta$ by \cref{ass:reg}\ref{ass:reg:supp}. For $y\notin\mathcal Y_{\vt x}$, $p(y\mid\vt x,\cdot)$ vanishes near $\vt\theta$, so $\nabla_{\vt\theta}p=\vt 0$ and $\nabla^2_{\vt\theta}p=\mt 0$ there. For $\mu$-almost every $y\in\mathcal Y_{\vt x}$, $p=\exp(\log p)$ is twice differentiable by \cref{ass:reg}\ref{ass:reg:diff}, with
\begin{equation}
  \vt s=\frac{\nabla_{\vt\theta}p}{p},
  \qquad
  \nabla^2_{\vt\theta}\log p=\frac{\nabla^2_{\vt\theta}p}{p}-\vt s\vt s^\top .
  \label{eq:logderiv}
\end{equation}

\paragraph{The score is centered.}
By \cref{eq:logderiv} and \cref{eq:diff_under},
$\mathbb E_{y\sim p}[\vt s]=\int_{\mathcal Y_{\vt x}}\nabla_{\vt\theta}p\,d\mu(y)=\int\nabla_{\vt\theta}p\,d\mu(y)=\vt 0$,
the expectation being finite by \cref{ass:reg}\ref{ass:reg:mom} and Cauchy--Schwarz. Hence
$\mathbb E_{y\sim p}[\vt s\vt s^\top]$ is the covariance of $\vt s$ under $p$, and $\Fish_N^{\mathrm{true}}$ is an average of covariances.

The FIM also reads as curvature:

\begin{proposition}Under standard regularity conditions (\cref{ass:reg}), the FIM equals the expected Hessian of the negative log-likelihood under the model's predictive distribution:
\label{prop:typeII}
\begin{equation*}
    \Fish_N^{\mathrm{true}}(\vt{\theta}) = \frac1N\sum_{n=1}^N\mathbb{E}_{y \sim p_n}\big[-\nabla^2_{\vt{\theta}}\log p(y\mid \vt{x}_n,\vt{\theta})\big].
\end{equation*}
\end{proposition}

\begin{proof}[Proof of \cref{prop:typeII}]
Fix $\vt x=\vt x_n$, so $p=p_n$. By \cref{ass:reg}\ref{ass:reg:mom}, $\mathbb E_{y\sim p}\norm{\vt s}^2<\infty$ and $\mathbb E_{y\sim p}\normF{\nabla^2_{\vt\theta}\log p}<\infty$, so by \cref{eq:logderiv} $\nabla^2_{\vt\theta}p/p$ is $p$-integrable and
\begin{equation*}
  \mathbb E_{y\sim p}\Big[\frac{\nabla^2_{\vt\theta}p}{p}\Big]=\int_{\mathcal Y_{\vt x}}\nabla^2_{\vt\theta}p\,d\mu(y)=\int\nabla^2_{\vt\theta}p\,d\mu(y)=\mt 0
\end{equation*}
by \cref{eq:diff_under}. Taking $\mathbb E_{y\sim p}$ in \cref{eq:logderiv} and averaging over $n$ gives the claim,
$\mathbb E_{y\sim p_n}[-\nabla^2_{\vt\theta}\log p(y\mid\vt x_n,\vt\theta)]=\mathbb E_{y\sim p_n}[\vt s\vt s^\top]$.
\end{proof}

\begin{proof}[Proof of \cref{prop:fimconv}]
Let $\mt h(\vt x):=\mathbb E_{y\sim p(\cdot\mid\vt x,\vt\theta)}[\vt s\vt s^\top]$, measurable by hypothesis, so that $\Fish_N^{\mathrm{true}}=\frac1N\sum_n\mt h(\vt x_n)$ and $\Fish^{\mathrm{pop}}=\mathbb E_{\vt x\sim p_{\mathrm{data}}}[\mt h(\vt x)]$. The $\mt h(\vt x_n)$ are i.i.d., and by the triangle inequality and the last condition of \cref{ass:reg}\ref{ass:reg:mom}, $\mathbb E_{\vt x}\normF{\mt h(\vt x)}\le\mathbb E_{\vt x}\mathbb E_{y}\norm{\vt s}^2<\infty$. The strong law of large numbers applied to each of the $P^2$ entries gives almost-sure convergence entrywise; the intersection of these $P^2$ events still has probability one, hence $\Fish_N^{\mathrm{true}}\to\Fish^{\mathrm{pop}}$ almost surely.
\end{proof}

\subsection{Proofs for \cref{sec:dec}}
\label{app:proofs_dec}

The layer $\ell$ is fixed throughout this section.
For clarity, we write $d_{\mathrm{in}}:=d_{\ell,\mathrm{in}}$ and $d_{\mathrm{out}}:=d_{\ell,\mathrm{out}}$, and index the rows and columns of a matrix $\mt{M}\in\R^{d_{\mathrm{in}}d_{\mathrm{out}}\times d_{\mathrm{in}}d_{\mathrm{out}}}$ by pairs: $\mt{M}[(i,j),(i',j')]:=M_{(i-1)d_{\mathrm{out}}+j,\,(i'-1)d_{\mathrm{out}}+j'}$ for $i,i'\le d_{\mathrm{in}}$, $j,j'\le d_{\mathrm{out}}$. With this indexing, the Kronecker product (\cref{def:kron}) is $(\mt{A}\otimes \mt{G})[(i,j),(i',j')]=A_{ii'}G_{jj'}$ for $\mt{A}\in\R^{d_{\mathrm{in}}\times d_{\mathrm{in}}}$, $\mt{G}\in\R^{d_{\mathrm{out}}\times d_{\mathrm{out}}}$.

Every result below follows by elementary manipulation of the exact finite sum \cref{eq:layer_block}, which we recall:
 \begin{equation*}
    \Fish_\ell = \frac{1}{N} \sum_{n=1}^N \sum_{t,t'=1}^{T_\ell} \mt{A}_{\ell,n,t,t'} \otimes \mt{G}_{\ell,n,t,t'}.
\end{equation*}

So \textbf{no differentiability, independence or model assumption} enters beyond those needed for \cref{eq:layer_block}. In particular, all results hold for both choices of $q_n$ in \cref{eq:unifim} (i.e.\ the true FIM and the empirical FIM).

\subsubsection{Two elementary tools}
\paragraph{Rearrangement.}
We use the following definition, first introduced by \citet{vanloan1993kronecker}, who originally used a different block ordering; only the properties of \cref{lem:rearr} matter here.

\begin{definition}[Rearrangement]
\label{def:rearr_app}
For $\mt{M}\in\R^{d_{\mathrm{in}}d_{\mathrm{out}}\times d_{\mathrm{in}}d_{\mathrm{out}}}$, $\Rr(\mt{M})\in\R^{d_{\mathrm{in}}^2\times d_{\mathrm{out}}^2}$ is defined by
\begin{equation*}
  \Rr(\mt{M})_{(i'-1)d_{\mathrm{in}}+i,\,(j'-1)d_{\mathrm{out}}+j}:=\mt{M}[(i,j),(i',j')],
  \qquad 1\le i,i'\le d_{\mathrm{in}},\ 1\le j,j'\le d_{\mathrm{out}}.
\end{equation*}
\end{definition}

\begin{proof}[Proof of \cref{lem:rearr}]
\emph{Linearity, bijectivity, isometry.} The map $(i,j,i',j')\mapsto(i',i,j',j)$ is a bijection
between the index sets of $\R^{d_{\mathrm{in}}d_{\mathrm{out}}\times d_{\mathrm{in}}d_{\mathrm{out}}}$ and $\R^{d_{\mathrm{in}}^2\times d_{\mathrm{out}}^2}$, both of cardinality
$d_{\mathrm{in}}^2d_{\mathrm{out}}^2$. Hence $\Rr$ only permutes entries: it is linear, bijective (its inverse is the inverse
permutation), and it preserves the Frobenius inner product since 
$\ipF{\Rr(\mt{M})}{\Rr(\mt{M}')}=\sum_{i,i',j,j'}\mt{M}[(i,j),(i',j')]\,\mt{M}'[(i,j),(i',j')]=\ipF{\mt{M}}{\mt{M}'}$.

\emph{Image of a Kronecker product.} Let $\mt{A}\in\R^{d_{\mathrm{in}}\times d_{\mathrm{in}}}$ and $\mt{G}\in\R^{d_{\mathrm{out}}\times d_{\mathrm{out}}}$.
\cref{def:vec} gives $\vect(\mt{A})_{(i'-1)d_{\mathrm{in}}+i}=A_{ii'}$ and $\vect(\mt{G})_{(j'-1)d_{\mathrm{out}}+j}=G_{jj'}$. Therefore
\begin{equation*}
  \Rr(\mt{A}\otimes \mt{G})_{(i'-1)d_{\mathrm{in}}+i,\,(j'-1)d_{\mathrm{out}}+j}=(\mt{A}\otimes \mt{G})[(i,j),(i',j')]=A_{ii'}G_{jj'}
  =\big(\vect(\mt{A})\vect(\mt{G})^\top\big)_{(i'-1)d_{\mathrm{in}}+i,\,(j'-1)d_{\mathrm{out}}+j}
\end{equation*}
\end{proof}

By linearity of $\Rr^{-1}$, the identity of \cref{lem:rearr} extends to any finite
family $(\mt{A}_k,\mt{G}_k)$ and weights $c_k$:
\begin{equation*}
  \Rr^{-1}\Big(\sum_k c_k\,\vect(\mt{A}_k)\vect(\mt{G}_k)^\top\Big)=\sum_k c_k\,\mt{A}_k\otimes \mt{G}_k .
\end{equation*}
To summarize: \emph{any identity between sums of outer products of vectorized matrices transfers,
through $\Rr^{-1}$, to an identity between sums of Kronecker products}.

\paragraph{Statistical identity.}
\begin{lemma}[Mean/covariance identity]
\label{lem:meancov}
Let $\mathcal I$ be a finite non-empty index set, $\Eemp{\mathcal I}[\cdot]:=\frac1{|\mathcal I|}\sum_{k\in\mathcal I}(\cdot)$
the uniform average over $\mathcal I$, and $(\vt{u}_k)_{k\in\mathcal I}\subset\R^{m}$,
$(\vt{w}_k)_{k\in\mathcal I}\subset\R^{m'}$. 

With $\bar{\vt{u}}:=\Eemp{\mathcal I}[\vt{u}_k]$ and
$\bar{\vt{w}}:=\Eemp{\mathcal I}[\vt{w}_k]$,
\begin{equation*}
  \Eemp{\mathcal I}\big[\vt{u}_k\vt{w}_k^\top\big]=\bar{\vt{u}}\,\bar{\vt{w}}^\top+\Eemp{\mathcal I}\big[(\vt{u}_k-\bar{\vt{u}})(\vt{w}_k-\bar{\vt{w}})^\top\big].
\end{equation*}
\end{lemma}
\begin{proof}
Expanding,
$\Eemp{\mathcal I}\big[(\vt{u}_k-\bar{\vt{u}})(\vt{w}_k-\bar{\vt{w}})^\top\big]
=\Eemp{\mathcal I}\big[\vt{u}_k\vt{w}_k^\top\big]-\Eemp{\mathcal I}[\vt{u}_k]\bar{\vt{w}}^\top-\bar{\vt{u}}\,\Eemp{\mathcal I}[\vt{w}_k]^\top+\bar{\vt{u}}\bar{\vt{w}}^\top
=\Eemp{\mathcal I}\big[\vt{u}_k\vt{w}_k^\top\big]-\bar{\vt{u}}\bar{\vt{w}}^\top$.
\end{proof}

\subsubsection{Proof of \cref{prop:symasym}}
\label{app:proof_symasym}

\emph{Step 1: the factors swap under transposition.}
$\mt{A}_{\ell,n,t',t}=\vt{a}_{\ell,n,t'}\vt{a}_{\ell,n,t}^\top=\mt{A}_{\ell,n,t,t'}^\top$, and transposition is linear, hence commutes with $\mathbb E_{y\sim q_n}$, so $\mt{G}_{\ell,n,t',t}=\mt{G}_{\ell,n,t,t'}^\top$. For $t=t'$ both matrices are symmetric.

\emph{Step 2: pairing $(t,t')$ with $(t',t)$.} Write $\mt{A}:=\mt{A}_{\ell,n,t,t'}$ and $\mt{G}:=\mt{G}_{\ell,n,t,t'}$, so that $\mt{A}=\sym{\mt{A}}+\skewop{\mt{A}}$ and $\mt{A}^\top=\sym{\mt{A}}-\skewop{\mt{A}}$, and likewise for $\mt{G}$. By Step 1 and bilinearity (\cref{prop:kron}\ref{prop:kron:bilin}), the two terms of \cref{eq:layer_block} indexed by $(t,t')$ and $(t',t)$ sum to
\begin{equation*}
  \mt{A}\otimes\mt{G}+\mt{A}^\top\otimes\mt{G}^\top
=2\big(\sym{\mt{A}}\otimes\sym{\mt{G}}+\skewop{\mt{A}}\otimes\skewop{\mt{G}}\big),
\end{equation*}
the two mixed terms cancelling. Splitting the double sum of \cref{eq:layer_block} into $t=t'$ and the unordered pairs $t<t'$, and applying this to each pair, gives \cref{prop:symasym} and the full rewriting
\begin{align}
    \Fish_\ell &= \frac{1}{N} \sum_{n=1}^N \Big[ \sum_{t=1}^{T_\ell} \mt{A}_{\ell,n,t,t} \otimes \mt{G}_{\ell,n,t,t} \nonumber\\
        &+ 2 \sum_{t < t'} \big( \sym{\mt{A}_{\ell,n,t,t'}} \otimes \sym{\mt{G}_{\ell,n,t,t'}} + \skewop{\mt{A}_{\ell,n,t,t'}} \otimes \skewop{\mt{G}_{\ell,n,t,t'}} \big) \Big].
  \label{eq:symasym_full}
\end{align}
There is no such pair if $T_\ell=1$, hence no term with antisymmetric factors.

\emph{Step 3: symmetric factors cannot produce a term with antisymmetric factors.} Let
\begin{equation*}
  \mathcal S:=\mathrm{span}\big\{\mt{A}\otimes\mt{G}:\mt{A}^\top=\mt{A},\ \mt{G}^\top=\mt{G}\big\},
  \ \
  \mathcal K:=\mathrm{span}\big\{\mt{A}\otimes\mt{G}:\mt{A}^\top=-\mt{A},\ \mt{G}^\top=-\mt{G}\big\}.
\end{equation*}
A symmetric $\mt{Z}$ and an antisymmetric $\mt{Z}'$ are orthogonal, since
$\ipF{\mt{Z}}{\mt{Z}'}=\tr(\mt{Z}\mt{Z}')=\tr\big((\mt{Z}\mt{Z}')^\top\big)=\tr(-\mt{Z}'\mt{Z})=-\ipF{\mt{Z}}{\mt{Z}'}$.
By \cref{prop:kron}\ref{prop:kron:tr}, $\ipF{\mt{A}\otimes\mt{G}}{\mt{A}'\otimes\mt{G}'}=\ipF{\mt{A}}{\mt{A}'}\ipF{\mt{G}}{\mt{G}'}$, so the generators of $\mathcal S$ and $\mathcal K$ are pairwise orthogonal and, by bilinearity, $\mathcal S\perp\mathcal K$. Hence, for every $\mt{X}\in\mathcal K$ and $\mt{Y}\in\mathcal S$,
\begin{equation}
  \normF{\mt{X}-\mt{Y}}^2=\normF{\mt{X}}^2+\normF{\mt{Y}}^2\ \ge\ \normF{\mt{X}}^2 :
  \label{eq:sym_asym_orth}
\end{equation}
a nonzero term with antisymmetric factors, and any sum of such terms, is unreachable from $\mathcal S$. \hfill$\square$

\begin{remark}[The antisymmetric-factor part is a floor on the error]
\label{rem:asym_floor}
\Cref{eq:symasym_full} splits the block as $\Fish_\ell=\Fish_\ell^{\mathrm{sym}}+\Fish_\ell^{\mathrm{asym}}$, where $\Fish_\ell^{\mathrm{sym}}\in\mathcal S$ gathers the same-position terms and the $\sym{\mt{A}}\otimes\sym{\mt{G}}$ ones and $\Fish_\ell^{\mathrm{asym}}:=\frac{2}{N}\sum_n\sum_{t<t'}\skewop{\mt{A}_{\ell,n,t,t'}}\otimes\skewop{\mt{G}_{\ell,n,t,t'}}\in\mathcal K$. Both are symmetric matrices, since $(\skewop{\mt A}\otimes\skewop{\mt G})^\top=\skewop{\mt A}\otimes\skewop{\mt G}$. Since $\mathcal S$ is a subspace, \cref{eq:sym_asym_orth} applied to $\Fish_\ell^{\mathrm{asym}}$ and $\mt{Y}-\Fish_\ell^{\mathrm{sym}}$ gives, for every $\mt{Y}\in\mathcal S$,
\begin{equation*}
  \normF{\Fish_\ell-\mt{Y}}^2=\normF{\Fish_\ell^{\mathrm{asym}}}^2+\normF{\Fish_\ell^{\mathrm{sym}}-\mt{Y}}^2\ \ge\ \normF{\Fish_\ell^{\mathrm{asym}}}^2 .
\end{equation*}
All the approximations of \cref{def:kfac,def:sharingkfac,def:ekfac} lie in $\mathcal S$: the first three are Kronecker products of symmetric (indeed PSD) factors, and EK-FAC is $(\mt{U}\otimes\mt{V})\mt{D}(\mt{U}\otimes\mt{V})^\top=\sum_{i,k}\omega_{ik}\,\vt{u}_i\vt{u}_i^\top\otimes\vt{v}_k\vt{v}_k^\top$ with $\mt{D}=\diag(\omega_{ik})$, the column of $\mt{U}\otimes\mt{V}$ for the pair $(i,k)$ being $\vt{u}_i\otimes\vt{v}_k$ (\cref{prop:kron}\ref{prop:kron:transp}, \ref{prop:kron:mix}). The floor is thus the same for all of them.
\end{remark}

\begin{remark}[EK-FAC is Frobenius-optimal in its basis]
\label{rem:ekfac_opt}
Let $\mt Q:=\mt U\otimes\mt V$ be the orthogonal eigenbasis of \cref{def:ekfac} (fixed by a choice of eigenvectors if eigenvalues repeat). For diagonal $\mt D$, orthogonal invariance of $\normF{\cdot}$ gives $\normF{\Fish_\ell-\mt Q\mt D\mt Q^\top}^2=\normF{\mt Q^\top\Fish_\ell\mt Q-\mt D}^2$, which splits into the off-diagonal entries of $\mt Q^\top\Fish_\ell\mt Q$, independent of $\mt D$, and $\sum_{i,k}\big((\vt u_i\otimes\vt v_k)^\top\Fish_\ell(\vt u_i\otimes\vt v_k)-\omega_{ik}\big)^2$, with $\mt D=\diag(\omega_{ik})$ as in \cref{rem:asym_floor}. The minimum is thus attained at $\omega_{ik}=(\vt u_i\otimes\vt v_k)^\top\Fish_\ell(\vt u_i\otimes\vt v_k)$, the diagonal of $\mt Q^\top\Fish_\ell\mt Q$, which is the EK-FAC diagonal; this is \citet[Thm.~2]{george2018ekfac}, and the scale-free consequence below is ours. Since $c\,\Fkfac=\mt Q(cT_\ell\mt\Delta\otimes\mt\Theta)\mt Q^\top$ is of this form for every $c\in\R$, $e_F^\star(\text{EK-FAC})\le e_F^\star(\Fkfac)$, with $e_F^\star$ as in \cref{fig:kfacgap}.
\end{remark}
\subsubsection{Proof of \cref{thm:kfac3terms}}
\label{app:proof_3terms}
Let $\mathcal I_\ell:=\{(n,t):1\le n\le N,\ 1\le t\le T_\ell\}$, so that $\Eemp{\mathcal I_\ell}[\cdot]$ is the uniform average over $\mathcal I_\ell$
and $|\mathcal I_\ell|=NT_\ell$. In particular
\begin{equation}
  \frac1N\sum_{n=1}^N\sum_{t=1}^{T_\ell}(\cdot)=T_\ell\,\Eemp{\mathcal I_\ell}[\cdot].
  \label{eq:sum_to_avg}
\end{equation}

Starting from \cref{eq:layer_block}:
 \begin{equation*}
    \Fish_\ell = \frac{1}{N} \sum_{n=1}^N \sum_{t,t'=1}^{T_\ell} \mt{A}_{\ell,n,t,t'} \otimes \mt{G}_{\ell,n,t,t'}.
\end{equation*}

\emph{Step 1: separate same-position and cross-position terms.} Splitting the double sum
according to $t=t'$ or $t\neq t'$,
\begin{equation}
  \Fish_\ell=\underbrace{\frac1N\sum_{n,t}\mt{A}_{\ell,n,t,t}\otimes \mt{G}_{\ell,n,t,t}}_{=:\Fish_\ell^{\mathrm{same}}}
     +\underbrace{\frac1N\sum_{n}\sum_{t\neq t'}\mt{A}_{\ell,n,t,t'}\otimes \mt{G}_{\ell,n,t,t'}}_{=\Fcross}.
  \label{eq:split_same_cross}
\end{equation}
In particular, $\Fcross=\mt{0}$ when $T_\ell=1$ (empty sum).

\emph{Step 2: mean and covariance over the $NT_\ell$ pairs.} Let us apply $\Rr$ to $\Fish_\ell^{\mathrm{same}}$.
By \cref{lem:rearr} term by term,
\begin{equation*}
  \Rr\big(\Fish_\ell^{\mathrm{same}}\big)
  =T_\ell\,\Eemp{\mathcal I_\ell}\big[\vect(\mt{A}_{\ell,n,t,t})\,\vect(\mt{G}_{\ell,n,t,t})^\top\big].
\end{equation*}
Then, by applying \cref{lem:meancov} with $\mathcal I=\mathcal I_\ell$, $\vt{u}_{(n,t)}=\vect(\mt{A}_{\ell,n,t,t})$ and
$\vt{w}_{(n,t)}=\vect(\mt{G}_{\ell,n,t,t})$, $\bar{\vt{u}}=\vect(\bar{\mt{A}}_\ell)$ and $\bar{\vt{w}}=\vect(\bar{\mt{G}}_\ell)$ by linearity of $\vect$:
\begin{equation*}  \Rr\big(\Fish_\ell^{\mathrm{same}}\big)=T_\ell\big[\vect(\bar{\mt{A}}_\ell)\vect(\bar{\mt{G}}_\ell)^\top+\mt{\Sigma}_\ell\big]
\end{equation*}
where:
\begin{equation*}
\mt{\Sigma}_\ell=\Eemp{\mathcal I_\ell}\big[\big(\vect(\mt{A}_{\ell,n,t,t})-\vect(\bar{\mt{A}}_\ell)\big)\,\big(\vect(\mt{G}_{\ell,n,t,t})-\vect(\bar{\mt{G}}_\ell)\big)^\top\big]=\Eemp{\mathcal I_\ell}\big[\vect(\mt{A}_{\ell,n,t,t}-\bar{\mt{A}}_\ell)\,\vect(\mt{G}_{\ell,n,t,t}-\bar{\mt{G}}_\ell)^\top\big]
\end{equation*}

\emph{Step 3: return through $\Rr^{-1}$.} Since $\Rr$ is a linear bijection, and
$\Rr^{-1}\big(\vect(\bar{\mt{A}}_\ell)\vect(\bar{\mt{G}}_\ell)^\top\big)=\bar{\mt{A}}_\ell\otimes\bar{\mt{G}}_\ell$ by \cref{lem:rearr},
\begin{equation*}
\Fish_\ell^{\mathrm{same}}=T_\ell\,\bar{\mt{A}}_\ell\otimes\bar{\mt{G}}_\ell+T_\ell\,\Rr^{-1}(\mt{\Sigma}_\ell)= \Fkfac + \Fcov.
\end{equation*}
Substituting into \cref{eq:split_same_cross} gives the three-term decomposition, and the exact expressions:
$\Fkfac=T_\ell\,\bar{\mt{A}}_\ell\otimes\bar{\mt{G}}_\ell=\bar{\mt{A}}_\ell\otimes(T_\ell\bar{\mt{G}}_\ell)$ with
$T_\ell\bar{\mt{G}}_\ell=\frac1N\sum_{n,t}\mt{G}_{\ell,n,t,t}$ by \cref{eq:sum_to_avg} and
$\bar{\mt{A}}_\ell=\frac1{NT_\ell}\sum_{n,t}\vt{a}_{\ell,n,t}\vt{a}_{\ell,n,t}^\top$ by definition; 
$\Fcov = T_\ell\Rr^{-1}(\mt{\Sigma}_\ell)=T_\ell\Eemp{\mathcal I_\ell}\big[(\mt{A}_{\ell,n,t,t}-\bar{\mt{A}}_\ell)\otimes(\mt{G}_{\ell,n,t,t}-\bar{\mt{G}}_\ell)\big]$ by linearity of $\mathcal{R}^{-1}$ and $\Eemp{\mathcal I_\ell}$.\hfill$\square$

\begin{proof}[Proof of the case $T_\ell=1$ of \cref{thm:kfac3terms}]
For $T_\ell=1$ the set $\{(t,t'):t\neq t'\}$ is empty, so $\Fcross=\mt{0}$; $\Eemp{\mathcal I_\ell}[\cdot]$ is the
average over $n$ and $T_\ell=1$ in \cref{thm:kfac3terms}, which gives both lines.
\end{proof}

\subsubsection{The shares of \cref{def:shares}}
\label{app:shares}

We write $b_i:=\ipF{\Fish_\ell^{(i)}}{\Fish_\ell}$. The
following proposition is the content of \cref{def:shares}.

\begin{proposition}[Properties of the shares]
\label{prop:shares}
For each term $i\in\{\mathrm{kfac},\mathrm{cov},\times\}$ of \cref{def:gram}, with $\Fish_\ell\neq\mt{0}$, and writing $\cos\varphi_\ell^{(i)}:=s_\ell^{(i)}/\rho_\ell^{(i)}$ whenever $\Fish_\ell^{(i)}\neq\mt{0}$ (items (i)--(iii) only use $\sum_i\Fish_\ell^{(i)}=\Fish_\ell$, so they hold verbatim for the four terms of \cref{eq:4terms}, with $\mt\Gamma_\ell$ their $4\times4$ Gram matrix):
\begin{enumerate}[label=(\roman*), ref=\theproposition(\roman*)]
  \item\label[proposition]{prop:shares:proj} $\big(\mt{\Gamma}_\ell\mathbf 1\big)_i=b_i$, so $s_\ell^{(i)}$ is the
  coefficient of the orthogonal projection of $\Fish_\ell^{(i)}$ onto $\Fish_\ell$, as in
  \cref{eq:proj}, and $\sum_i\Fish_\ell^{(i)\perp}=\mt{0}$, $\sum_i s_\ell^{(i)}=1$;
  \item\label[proposition]{prop:shares:pyth} $\big(\rho_\ell^{(i)}\big)^2=\big(s_\ell^{(i)}\big)^2
  +\normF{\Fish_\ell^{(i)\perp}}^2/\normF{\Fish_\ell}^2$, hence
  $\big|s_\ell^{(i)}\big|\le\rho_\ell^{(i)}$ and, if $\Fish_\ell^{(i)}\neq\mt{0}$, $\cos\varphi_\ell^{(i)}$ is the cosine of the
  Frobenius angle between $\Fish_\ell^{(i)}$ and $\Fish_\ell$;
  \item\label[proposition]{prop:shares:resc} if $\Fish_\ell^{(i)}\neq\mt{0}$,
  $\min_{c\in\R}\normF{\Fish_\ell-c\,\Fish_\ell^{(i)}}^2
  =\normF{\Fish_\ell}^2\big(1-\cos^2\varphi_\ell^{(i)}\big)$;
  \item\label[proposition]{prop:shares:sign} $\sFkfac\ge0$;
  \item\label[proposition]{prop:shares:kfac} for the three terms of \cref{eq:3terms}, $\normF{\Fcov+\Fcross}^2/\normF{\Fish_\ell}^2
  =1-2\,\sFkfac+\big(\rhoFkfac\big)^2$.
\end{enumerate}
\end{proposition}

\begin{proof}
(i) By \cref{def:gram},
$\big(\mt{\Gamma}_\ell\mathbf 1\big)_i=\sum_j\ipF{\Fish_\ell^{(i)}}{\Fish_\ell^{(j)}}
=\ipF{\Fish_\ell^{(i)}}{\Fish_\ell}=b_i$, so $s_\ell^{(i)}=b_i/\normF{\Fish_\ell}^2$ is the
projection coefficient and $\Fish_\ell^{(i)\perp}:=\Fish_\ell^{(i)}-s_\ell^{(i)}\Fish_\ell$ satisfies
$\ipF{\Fish_\ell^{(i)\perp}}{\Fish_\ell}=b_i-s_\ell^{(i)}\normF{\Fish_\ell}^2=0$. Summing
\cref{eq:proj} over $i$ and using $\sum_i\Fish_\ell^{(i)}=\Fish_\ell$ gives
$\big(1-\sum_is_\ell^{(i)}\big)\Fish_\ell=\sum_i\Fish_\ell^{(i)\perp}$, whose left-hand side is
collinear to $\Fish_\ell$ and the right-hand side orthogonal to it, so both are zero. Equivalently
$\sum_i s_\ell^{(i)}=\mathbf 1^\top\mt{\Gamma}_\ell\mathbf 1/\normF{\Fish_\ell}^2=1$, by the identity of \cref{sec:shares}.

(ii) The two parts of \cref{eq:proj} are orthogonal, so
$\normF{\Fish_\ell^{(i)}}^2=\big(s_\ell^{(i)}\big)^2\normF{\Fish_\ell}^2
+\normF{\Fish_\ell^{(i)\perp}}^2$; divide by $\normF{\Fish_\ell}^2$. The bound follows, and
$\cos\varphi_\ell^{(i)}=s_\ell^{(i)}/\rho_\ell^{(i)}
=b_i/\big(\normF{\Fish_\ell^{(i)}}\normF{\Fish_\ell}\big)$ by \cref{eq:shares}.

(iii) The minimum of the quadratic is attained at
$c^\star=b_i/\normF{\Fish_\ell^{(i)}}^2$ and equals
$\normF{\Fish_\ell}^2-b_i^2/\normF{\Fish_\ell^{(i)}}^2$, which is
$\normF{\Fish_\ell}^2\big(1-\cos^2\varphi_\ell^{(i)}\big)$ by (ii).

(iv) $\bar{\mt{A}}_\ell$ and $\bar{\mt{G}}_\ell$ are PSD, as
averages of $\vt{a}\vt{a}^\top$ and of $\mathbb{E}_{y\sim q_n}[\vt{g}\vt{g}^\top]$, hence so is
$\Fkfac=T_\ell\,\bar{\mt{A}}_\ell\otimes\bar{\mt{G}}_\ell$ by \cref{prop:kron}\ref{prop:kron:spec}; $\Fish_\ell$ is
PSD by \cref{eq:unifim}. For two such matrices
$\ipF{\mt{X}}{\mt{Y}}=\tr(\mt{X}\mt{Y})=\tr\big(\mt{X}^{1/2}\mt{Y}\mt{X}^{1/2}\big)\ge0$, so
$\sFkfac=\ipF{\Fkfac}{\Fish_\ell}/\normF{\Fish_\ell}^2\ge0$.

(v) $\Fcov+\Fcross=\Fish_\ell-\Fkfac$ by \cref{thm:kfac3terms}, and expanding
$\normF{\Fish_\ell-\Fkfac}^2=\normF{\Fish_\ell}^2-2b_{\mathrm{kfac}}+\normF{\Fkfac}^2$ and dividing by
$\normF{\Fish_\ell}^2$ gives the claim.
\end{proof}

\subsection{Proofs for \cref{sec:cross}}
\label{app:proofs_cross}

Let $\mathcal I^\times_\ell:=\{(n,t,t'):1\le n\le N,\ 1\le t,t'\le T_\ell,\ t\neq t'\}$, of cardinality $NT_\ell(T_\ell-1)$,
so that $\frac1N\sum_n\sum_{t\neq t'}(\cdot)=T_\ell(T_\ell-1)\,\Eemp{\mathcal I^\times_\ell}[\cdot]$.
When $T_\ell=1$ this set is empty, $\bar{\mt A}^\times_\ell$ and $\bar{\mt G}^\times_\ell$ are undefined, and we set $\Fcm=\Fxcov:=\mt 0$ and read $(T_\ell-1)\bar{\mt A}^\times_\ell=(T_\ell-1)\bar{\mt G}^\times_\ell=\mt 0$, consistent with $\Fcross=\mt 0$.

\Cref{eq:cross_split} is \cref{thm:kfac3terms} applied to $\mathcal I^\times_\ell$ in place of
$\mathcal I_\ell$. Indeed $\Fcross=T_\ell(T_\ell-1)\,\Eemp{\mathcal I^\times_\ell}\big[\mt A_{\ell,n,t,t'}\otimes\mt G_{\ell,n,t,t'}\big]$,
and Steps 2 and 3 of \cref{app:proof_3terms} apply verbatim: $\Rr$ term by term, then \cref{lem:meancov}
with $\vt u_{(n,t,t')}=\vect(\mt A_{\ell,n,t,t'})$ and $\vt w_{(n,t,t')}=\vect(\mt G_{\ell,n,t,t'})$, then
$\Rr^{-1}$. This gives $\Fcross=\Fcm+\Fxcov$.

\begin{proposition}[K-FAC \emph{expand} and \emph{reduce} inside the decomposition]
\label{prop:refine}
Let $\mt{S}^{\mathrm{exp}}_\ell$ and $\mt{S}^{\mathrm{red}}_\ell$ be the two approximations of $\Fish_\ell$
of \cref{def:sharingkfac}. Then $\mt{S}^{\mathrm{exp}}_\ell=\Fkfac$, while
\begin{equation}
  \label{eq:kred_kron}
  \mt{S}^{\mathrm{red}}_\ell
  =\big(\bar{\mt A}_\ell+(T_\ell-1)\bar{\mt A}^\times_\ell\big)\otimes
   \big(\bar{\mt G}_\ell+(T_\ell-1)\bar{\mt G}^\times_\ell\big)
\end{equation}
is a single Kronecker product, whose expansion reads
\begin{equation}
  \label{eq:kred_terms}
  T_\ell\,\mt{S}^{\mathrm{red}}_\ell=\Fkfac+(T_\ell-1)\,\Fcm
  +T_\ell(T_\ell-1)\big(\bar{\mt A}_\ell\otimes\bar{\mt G}^\times_\ell
   +\bar{\mt A}^\times_\ell\otimes\bar{\mt G}_\ell\big).
\end{equation}
For $T_\ell=1$, $\mt{S}^{\mathrm{red}}_\ell=\mt{S}^{\mathrm{exp}}_\ell=\Fkfac$.
\end{proposition}

\begin{proof}
Expand drops the terms $t\neq t'$ of \cref{eq:layer_block} and applies \cref{def:kfac} to what is left, which \cref{thm:kfac3terms} gives as $T_\ell\,\bar{\mt A}_\ell\otimes\bar{\mt G}_\ell=\Fkfac$.

Reduce replaces the score by $\hat{\vt a}_{\ell,n}\otimes\hat{\vt g}_{\ell,n}(y)$ and applies
\cref{def:kfac} over $n$, that is $\mt{S}^{\mathrm{red}}_\ell=\hat{\mt A}_\ell\otimes\hat{\mt G}_\ell$
with $\hat{\mt A}_\ell:=\frac1N\sum_n\hat{\vt a}_{\ell,n}\hat{\vt a}_{\ell,n}^\top$ and
$\hat{\mt G}_\ell:=\frac1N\sum_n\mathbb E_{y\sim q_n}\big[\hat{\vt g}_{\ell,n}(y)\hat{\vt g}_{\ell,n}(y)^\top\big]$.
By \cref{def:sharingkfac} and bilinearity,
$\hat{\vt a}_{\ell,n}\hat{\vt a}_{\ell,n}^\top=\frac1{T_\ell^2}\sum_{t,t'}\mt A_{\ell,n,t,t'}$, and
$\mathbb E_{y\sim q_n}\big[\hat{\vt g}_{\ell,n}\hat{\vt g}_{\ell,n}^\top\big]=\sum_{t,t'}\mt G_{\ell,n,t,t'}$
since the expectation is linear and the sums are finite. Averaging over $n$ and splitting each double
sum at $t=t'$, the diagonal part being $T_\ell\,\Eemp{\mathcal I_\ell}[\cdot]$ and the rest
$T_\ell(T_\ell-1)\,\Eemp{\mathcal I^\times_\ell}[\cdot]$,
\begin{equation*}
  \hat{\mt A}_\ell=\frac1{T_\ell}\big(\bar{\mt A}_\ell+(T_\ell-1)\bar{\mt A}^\times_\ell\big),
  \qquad
  \hat{\mt G}_\ell=T_\ell\big(\bar{\mt G}_\ell+(T_\ell-1)\bar{\mt G}^\times_\ell\big).
\end{equation*}
The two scalars cancel in the Kronecker product, which gives \cref{eq:kred_kron}; expanding it by
bilinearity and substituting $\Fkfac=T_\ell\,\bar{\mt A}_\ell\otimes\bar{\mt G}_\ell$ and
$\Fcm=T_\ell(T_\ell-1)\,\bar{\mt A}^\times_\ell\otimes\bar{\mt G}^\times_\ell$ gives
\cref{eq:kred_terms}.
\end{proof}

Both approximations depend on the data only through the four mean matrices, so neither represents the
covariance terms $\Fcov$ and $\Fxcov$. And \cref{eq:kred_terms} is not $\Fkfac+\Fcm$ up to scale: reduce
pays for its single Kronecker product with the two mixed products
$\bar{\mt A}_\ell\otimes\bar{\mt G}^\times_\ell$ and $\bar{\mt A}^\times_\ell\otimes\bar{\mt G}_\ell$,
which belong to no term of the decomposition. Nor does it weight the two terms it does contain as
$\Fish_\ell$ does: in \cref{eq:kred_terms} the cross-position mean $\Fcm$ enters with weight $T_\ell-1$
against $1$ for $\Fkfac$, whereas both have weight $1$ in \cref{eq:4terms}.

\subsection{Proofs for \cref{sec:step}}
\label{app:step}

The layer $\ell$, the vector $\vt\gamma\neq\vt{0}$ and the damping $\lambda>0$ are fixed throughout, and
we write
\begin{equation*}
  \Fish_{\ell,\lambda}:=\Fish_\ell+\lambda\mt{I},
  \qquad
  \ipFl{\vt v}{\vt w}:=\vt v^\top\Fish_{\ell,\lambda}\,\vt w,
  \qquad
  \nFl{\vt v}:=\ipFl{\vt v}{\vt v}^{1/2},
  \qquad
  m(\vt\delta):=-\vt\gamma^\top\vt\delta+\tfrac12\vt\delta^\top\Fish_{\ell,\lambda}\vt\delta ,
\end{equation*}
keeping $\norm\cdot$ for the Euclidean norm. $\Fish_N$ is an average of expectations of outer products
(\cref{eq:unifim}), hence positive semi-definite, and $\Fish_\ell$ is one of its principal submatrices,
so $\Fish_\ell\succeq\mt{0}$ and $\Fish_{\ell,\lambda}\succ\mt{0}$: $\ipFl{\cdot}{\cdot}$ is an inner
product. The proofs below use only the fact that the four terms of \cref{eq:4terms}
sum to $\Fish_\ell$; no assumption is made on $T_\ell$. All four are symmetric ($\Fkfac$, $\Fcov$ and $\Fcm$ are sums of Kronecker products of symmetric factors, and $\Fxcov$ is $\Fish_\ell$ minus the other three). Only $\Fkfac=T_\ell\,\bar{\mt{A}}_\ell\otimes\bar{\mt{G}}_\ell$ is positive
semi-definite in general, as a Kronecker product of the positive semi-definite factors
$\bar{\mt{A}}_\ell$ and $\bar{\mt{G}}_\ell$ (\cref{prop:kron}\ref{prop:kron:spec}); the other three need not be.

The proofs of \cref{prop:stepterm,prop:step} rest on the identity:
\begin{equation}
  \label{eq:resolvent}
  \mt{Y}^{-1}-\mt{X}^{-1}=\mt{X}^{-1}(\mt{X}-\mt{Y})\,\mt{Y}^{-1},
\end{equation}
valid for any invertible $\mt{X},\mt{Y}$ of the same size, which follows by multiplying by $\mt{X}$ on
the left and by $\mt{Y}$ on the right.

\begin{lemma}[Damped model and its minimizer]
\label{lem:qexp}
The model $m$ is strictly convex, its unique minimizer is
$\vt\delta_F=\Fish_{\ell,\lambda}^{-1}\vt\gamma$, and
\begin{equation}
  \label{eq:qexp}
  m(\vt\delta_F+\vt v)=m(\vt\delta_F)+\tfrac12\nFl{\vt v}^2
  \quad\text{for every }\vt v ,
  \qquad
  -2m(\vt\delta_F)=\nFl{\vt\delta_F}^2=\vt\gamma^\top\Fish_{\ell,\lambda}^{-1}\vt\gamma>0 .
\end{equation}
Consequently, for every $\vt\delta$,
\begin{equation}
  \label{eq:eta_generic}
  \frac{m(\vt\delta)}{m(\vt\delta_F)}=1-\frac{\nFl{\vt\delta-\vt\delta_F}^2}{\nFl{\vt\delta_F}^2} .
\end{equation}
\end{lemma}

\begin{proof}
$\nabla m(\vt\delta)=-\vt\gamma+\Fish_{\ell,\lambda}\vt\delta$ and
$\nabla^2m=\Fish_{\ell,\lambda}\succ\mt{0}$, so $m$ is strictly convex and its gradient vanishes only
at $\vt\delta_F$. Expanding $m$ at $\vt\delta_F$ and using $\nabla m(\vt\delta_F)=\vt{0}$ gives the
left-hand identity of \cref{eq:qexp}; the value is
$m(\vt\delta_F)=-\tfrac12\vt\gamma^\top\Fish_{\ell,\lambda}^{-1}\vt\gamma$, which is negative since
$\Fish_{\ell,\lambda}\succ\mt{0}$ and $\vt\gamma\neq\vt{0}$. Taking $\vt v=\vt\delta-\vt\delta_F$ and
dividing by $m(\vt\delta_F)=-\tfrac12\nFl{\vt\delta_F}^2$ gives \cref{eq:eta_generic}.
\end{proof}

\begin{proposition}[Contribution and price of a term]
\label{prop:stepterm}
For each of the four terms $i\in\mathcal T:=\{\mathrm{kfac},\mathrm{cov},\times\mathrm{m},\times\mathrm{cov}\}$ of \cref{eq:4terms} let $\pi^{(i)}:=\vt\delta_F^\top\Fish_\ell^{(i)}\vt\delta_F/\nFl{\vt\delta_F}^2$ and
$\piFlam:=\lambda\norm{\vt\delta_F}^2/\nFl{\vt\delta_F}^2$. Then
\begin{enumerate}[label=(\roman*), ref=\theproposition(\roman*)]
  \item\label[proposition]{prop:stepterm:pi}
  $\sum_{i\in\mathcal T}\pi^{(i)}+\piFlam=1$, with $\piFlam>0$, and $\pi^{(i)}\ge0$ whenever
  $\Fish_\ell^{(i)}\succeq\mt{0}$;
  \item\label[proposition]{prop:stepterm:ablate}
  if $\mt{M}_i:=\Fish_{\ell,\lambda}-\Fish_\ell^{(i)}$ is invertible, the ablated step
  $\vt\delta_{(i)}:=\mt{M}_i^{-1}\vt\gamma$ and its achieved fraction
  $\eta^{(i)}:=m(\vt\delta_{(i)})/m(\vt\delta_F)$ satisfy
  \begin{equation}
    \label{eq:ablate}
    \vt u^{(i)}:=\vt\delta_{(i)}-\vt\delta_F=\Fish_{\ell,\lambda}^{-1}\Fish_\ell^{(i)}\vt\delta_{(i)},
    \qquad
    1-\eta^{(i)}=\frac{\nFl{\vt u^{(i)}}^2}{\nFl{\vt\delta_F}^2} .
  \end{equation}
\end{enumerate}
\end{proposition}

Part (i) is the left identity of \cref{eq:terms_body}, part
(ii) the right one. Both are properties of the four terms of \cref{eq:4terms}, the vector $\vt\gamma$ and
$\lambda$ alone: no structure enters.

\begin{proof}
(i) From $\vt\gamma=\Fish_{\ell,\lambda}\vt\delta_F$ and \cref{eq:4terms},
\begin{equation*}
  \nFl{\vt\delta_F}^2=\vt\delta_F^\top\big(\Fish_\ell+\lambda\mt{I}\big)\vt\delta_F
  =\sum_i\vt\delta_F^\top\Fish_\ell^{(i)}\vt\delta_F+\lambda\norm{\vt\delta_F}^2,
\end{equation*}
and $\nFl{\vt\delta_F}^2>0$ by \cref{eq:qexp}; dividing by it gives the identity, and $\piFlam>0$
since $\vt\delta_F\neq\vt{0}$. If $\Fish_\ell^{(i)}\succeq\mt{0}$ then
$\vt\delta_F^\top\Fish_\ell^{(i)}\vt\delta_F\ge0$, which is the sign statement; the other three terms
are in general indefinite, so their $\pi^{(i)}$ may be negative.

(ii) Applying \cref{eq:resolvent} with $\mt{X}=\Fish_{\ell,\lambda}$ and
$\mt{Y}=\mt{M}_i$, whose difference is $\mt{X}-\mt{Y}=\Fish_\ell^{(i)}$, at the vector $\vt\gamma$,
\begin{equation*}
  \vt u^{(i)}=\big(\mt{M}_i^{-1}-\Fish_{\ell,\lambda}^{-1}\big)\vt\gamma
  =\Fish_{\ell,\lambda}^{-1}\Fish_\ell^{(i)}\mt{M}_i^{-1}\vt\gamma
  =\Fish_{\ell,\lambda}^{-1}\Fish_\ell^{(i)}\vt\delta_{(i)} .
\end{equation*}
The second identity of \cref{eq:ablate} is \cref{eq:eta_generic} with $\vt\delta=\vt\delta_{(i)}$.
\end{proof}

Invertibility of $\mt{M}_i$ is exactly what the ablated step requires. Since the four terms are symmetric, $\mt{M}_i=\Fish_\ell-\Fish_\ell^{(i)}+\lambda\mt{I}$ is symmetric, and
\begin{equation*}
  \mt{M}_i\succ\mt{0}
  \iff
  \lambda>-\lambda_{\min}\big(\Fish_\ell-\Fish_\ell^{(i)}\big) ,
\end{equation*}
so $\mt{M}_i$ is positive definite, hence invertible, for every $\lambda>0$ when
$\Fish_\ell-\Fish_\ell^{(i)}\succeq\mt{0}$.

\begin{proposition}[Error and achieved decrease of a structure]
\label{prop:step}
Let $\mt{S}$ and $\mt{C}_\lambda$ be any matrices such that
$\mt{S}_\lambda:=\mt{S}+\lambda\mt{I}+\mt{C}_\lambda$ is invertible. With
$\vt\delta_S:=\mt{S}_\lambda^{-1}\vt\gamma$, $\vt u_S:=\vt\delta_S-\vt\delta_F$ and
$\eta_S:=m(\vt\delta_S)/m(\vt\delta_F)$,
\begin{equation}
  \label{eq:struct_app}
  \vt u_S=\Fish_{\ell,\lambda}^{-1}\big(\Fish_\ell-\mt{S}-\mt{C}_\lambda\big)\vt\delta_S ,
  \qquad
  1-\eta_S=\frac{\nFl{\vt u_S}^2}{\nFl{\vt\delta_F}^2} .
\end{equation}
\end{proposition}

\begin{proof}
Applying \cref{eq:resolvent} with $\mt{X}=\Fish_{\ell,\lambda}$ and $\mt{Y}=\mt{S}_\lambda$, whose
difference is $\Fish_{\ell,\lambda}-\mt{S}_\lambda=\Fish_\ell-\mt{S}-\mt{C}_\lambda$, at the vector
$\vt\gamma$ gives
$\vt u_S=\big(\mt{S}_\lambda^{-1}-\Fish_{\ell,\lambda}^{-1}\big)\vt\gamma
=\Fish_{\ell,\lambda}^{-1}(\Fish_\ell-\mt{S}-\mt{C}_\lambda)\vt\delta_S$. The second identity is
\cref{eq:eta_generic} with $\vt\delta=\vt\delta_S$.
\end{proof}

The left-hand identity is the one quoted in \cref{sec:step}. Since \cref{eq:eta_generic} holds for an arbitrary $\vt\delta$, the
right-hand identity of \cref{eq:struct_app} needs nothing of $\vt\delta_S$: a
relative loss of decrease, $1-m(\vt\delta)/m(\vt\delta_F)$, is always the squared $\Fish_{\ell,\lambda}$-distance to the exact step divided by
$\nFl{\vt\delta_F}^2$. The left-hand identity, on the other hand, presumes
$\vt\delta_S=\mt{S}_\lambda^{-1}\vt\gamma$. Invertibility of $\mt{S}_\lambda$ is all the proof uses.
If in addition $\mt{S}_\lambda\succ\mt{0}$, then $\vt\delta_S$ minimizes a convex model. This holds
for the two dampings in use \cite{martens2015kfac}: the exact one, $\mt{C}_\lambda=\mt{0}$ with
$\mt{S}\succeq\mt{0}$, and the factored damping of a single Kronecker product
$\mt{S}=\mt{A}\otimes\mt{G}$ with $\mt{A},\mt{G}\succeq\mt{0}$. For a split factor $\kappa>0$, the latter reads
\begin{equation*}
  (\mt{A}+\kappa\sqrt\lambda\mt{I})\otimes(\mt{G}+\kappa^{-1}\sqrt\lambda\mt{I})
  =\mt{S}+\lambda\mt{I}+\mt{C}_\lambda,
  \qquad
  \mt{C}_\lambda=\sqrt\lambda\big(\kappa^{-1}\mt{A}\otimes\mt{I}_{d_{\ell,\mathrm{out}}}
   +\kappa\,\mt{I}_{d_{\ell,\mathrm{in}}}\otimes\mt{G}\big)\succeq\mt{0}
\end{equation*}
by \cref{prop:kron}\ref{prop:kron:spec}. Positive semi-definiteness of the two factors is a hypothesis on the
structure: the mean cross-position factors of \cref{sec:cross} are in general
indefinite, so for a structure built on them factored damping no longer guarantees $\mt{S}_\lambda\succ\mt{0}$, and exact damping is the safe choice.

\begin{remark}[Scoring a step at its optimal length]
\label{rem:score}
The score $1-m(\vt\delta)/m(\vt\delta_F)$ of \cref{eq:eta_generic} depends on the length of
$\vt\delta$, and can exceed $1$ when $\vt\delta$ overshoots. When a learning rate sets that length,
score the update $\vt\delta\neq\vt 0$ at its best length instead: $\alpha\mapsto
m(\alpha\vt\delta)=-\alpha\,\vt\gamma^\top\vt\delta+\tfrac12\alpha^2\nFl{\vt\delta}^2$ is a quadratic
with positive leading coefficient, minimized at $\alpha^\star=\vt\gamma^\top\vt\delta/\nFl{\vt\delta}^2$
and, using $\vt\gamma=\Fish_{\ell,\lambda}\vt\delta_F$,
\begin{equation}
  \label{eq:score_cos}
  \max_{\alpha\in\R}\frac{m(\alpha\vt\delta)}{m(\vt\delta_F)}
  =\frac{(\vt\delta^\top\Fish_{\ell,\lambda}\vt\delta_F)^2}
        {\nFl{\vt\delta}^2\,\nFl{\vt\delta_F}^2} ,
\end{equation}
the squared $\Fish_{\ell,\lambda}$-cosine with the exact step: a number in $[0,1]$, free of the step
length. The optimal $\alpha^\star$ is positive exactly when $\vt\gamma^\top\vt\delta>0$, i.e.\ when
$\vt\delta$ is a descent direction.
\end{remark}

\begin{remark}[The step error of K-FAC \emph{expand}, term by term]
\label{rem:usplit}
Take $\mt S=\Fkfac$ with exact damping ($\mt C_\lambda=\mt 0$). The missing part of the block is
$\Fish_\ell-\mt S=\Fcov+\Fcm+\Fxcov$ (\cref{thm:kfac3terms,eq:cross_split}), so the left-hand identity
of \cref{eq:struct_app} splits the step error into one vector per dropped term,
\begin{equation}
  \label{eq:usplit}
  \vt u_S=\sum_{i\neq\mathrm{kfac}}\Fish_{\ell,\lambda}^{-1}\Fish_\ell^{(i)}\vt\delta_S ,
\end{equation}
the same three terms whose mass \cref{sec:shares} measured. As there, the split is of the vector, not
of its norm: the squared $\Fish_{\ell,\lambda}$-norms of the three vectors need not add up to
$\nFl{\vt u_S}^2$, since the cross-products $\ipFl{\Fish_{\ell,\lambda}^{-1}\Fish_\ell^{(i)}\vt\delta_S}
{\Fish_{\ell,\lambda}^{-1}\Fish_\ell^{(j)}\vt\delta_S}$ need not vanish for $i\neq j$.
\end{remark}

\section{Protocol of the experiments}
\label{app:protocol}

The campaign has three stages. It trains each network, it keeps the weights at
$35$ steps of the run, and it measures the exact Fisher block of selected
layers at each of these steps. No stage uses an approximation of the Fisher, so the weights are never
produced by a method that the measurement then judges. Normalization layers
are left out: their exact Fisher is Hadamard-structured, so no Kronecker
statement applies to them.
\Cref{tab:nets} gives the networks, \cref{tab:optim} the five optimizers, and
\cref{tab:hparams} the operating point of each of the $60$ pairs of network
and optimizer.

\begin{table}[!ht]
  \centering
  \small
  \setlength{\tabcolsep}{6pt}
  \begin{tabular}{@{}llrccl@{}}
    \toprule
    network & architecture & $\lvert\vt\theta\rvert$ (M) & layers & $T_\ell$
      & $d_\ell$ \\
    \midrule
    MLP & $3072$--$256$--$256$--$C$, LayerNorm
      & $0.856$ / $0.879$ & $3$ of $3$ & $1$ & $2\,570$--$786\,688$ \\
    CNN-GN & $3\times3$ conv.\ $16$--$32$--$64$, GroupNorm
      & $0.0245$ / $0.0303$ & $4$ of $4$ & $1$--$1\,024$ & $448$--$18\,496$ \\
    ResNet-20 & $9$ basic blocks, $16$--$32$--$64$
      & $0.270$ / $0.276$ & $20$ of $20$ & $1$--$1\,024$ & $432$--$36\,864$ \\
    ResNet-50 & $16$ bottleneck blocks, $64$--$2\,048$
      & $23.52$ / $23.71$ & $6$ of $54$ & $1$--$1\,024$
      & $1\,728$--$2\,359\,296$ \\
    CCT-2/3$\times$2 & conv.\ tokenizer, $2$ blocks, width $128$
      & $0.284$ / $0.295$ & $12$ of $12$ & $1$--$1\,024$ & $129$--$73\,728$ \\
    ViT-Lite-6/4 & patch $4$, $6$ blocks, width $256$, \emph{CLS}
      & $3.19$ / $3.21$ & $10$ of $26$ & $1$--$65$ & $2\,570$--$196\,608$ \\
    \bottomrule
  \end{tabular}
  \caption{\textbf{The six networks
  \cite{he2016resnet,wu2018groupnorm,dosovitskiy2021vit,hassani2021cct}.}
  $\lvert\vt\theta\rvert$: parameters, CIFAR-10 then CIFAR-100.
  \emph{layers}: measured blocks, of the \texttt{Linear} and \texttt{Conv2d}
  layers the network has; the measured set holds the first layer, the last
  layer and one layer of each stage. $T_\ell$ and $d_\ell$: positions and
  block side over the measured layers, the bias column included in $d_\ell$.
  Every vision loss here has one term per image, the \emph{reduce} setting of
  \citet{eschenhagen2023kfac}; Pythia's per-token loss is their \emph{expand}
  setting.}
  \label{tab:nets}
\end{table}

\textbf{Settings shared by every run.} All $180$ runs (five optimizers, six
networks, two datasets, three seeds) completed their $70\,200$ steps, wrote
their $35$ checkpoints, and recorded no non-finite loss.

\begin{itemize}[leftmargin=1.3em,itemsep=1.5pt,topsep=3pt,parsep=0pt]
  \item \textbf{Data.} CIFAR-10 and CIFAR-100 \cite{krizhevsky2009cifar}:
    $45\,000$ training, $5\,000$ validation and $10\,000$ test images. One
    seeded permutation of the official training set makes the first two splits.
    The run reads the test set one time, at the end.
  \item \textbf{Transforms.} Training: $4$ pixels of padding on each side, a
    random $32\times32$ crop, a random horizontal flip, per-channel
    normalization, then one square hole of $16$ pixels. Probes and evaluation:
    normalization only.
  \item \textbf{Schedule.} $200$ epochs at batch size $128$, which gives $351$
    steps an epoch and $70\,200$ steps. The rate rises linearly over the
    warm-up, then falls as a cosine to zero. The warm-up is $10$ epochs on the
    two transformers and zero elsewhere, except $5$ for SGD.
  \item \textbf{Checkpoints.} $35$ steps: a $16$-point logarithmic grid, which
    follows the start of training, and the $21$ points at every $5\,\%$ of the
    run. Each checkpoint carries its step, its epoch, its seed and the
    \texttt{sha256} of its weights.
  \item \textbf{Probes.} The first $N$ images of the run's own training split,
    with no augmentation, and a content hash over their bytes. The sampled
    block has $m=NC$ rows for the true Fisher and $m=N$ rows for the empirical
    one, in two halves of equal size. We call $m/d_\ell$ the
    \emph{probe-to-dimension ratio} of the reading. It is a budget ratio and
    nothing more: $m/d_\ell\ge1$ says that the probe count reaches the
    dimension of the block, not that the sampled block has full rank, and not
    that any quantity read from it has converged. Pooled over the two datasets at
    the end of training, $33$ blocks reach $m/d_\ell\ge1$: $23$ convolutions,
    $8$ classifier heads and $2$ sequence-pooling layers, and no attention or
    feed-forward projection. \Cref{fig:inverse} and the inverse reading of
    \cref{sec:expstep} are read on those blocks. The budget is on $m$, and not on $N$: a
    budget on $N$ would give the CIFAR-100 true Fisher ten times the cost of
    the CIFAR-10 one for the same statement. The true Fisher takes $N=3\,200$
    (MLP, CNN-GN, CCT), $1\,600$ (ResNet-20, ViT-Lite) and $320$ (ResNet-50) on
    CIFAR-10, and $320$, $160$ and $200$ on CIFAR-100. The empirical Fisher
    takes $N=32\,000$, $16\,000$, $8\,000$ and $6\,400$ on the two datasets
    alike.
  \item \textbf{Measurement.} The exact block $\Fish_\ell$ (\cref{def:fim}),
    its four terms (\cref{eq:4terms}), their $4\times4$ Gram matrix, the shares
    (\cref{def:shares}), the Frobenius errors of K-FAC \emph{expand} and K-FAC
    \emph{reduce}, and the step quantities of \cref{sec:step} at six dampings
    $\lambda_\ell=\alpha_\lambda\tr(\Fish_\ell)/d_\ell$,
    $\alpha_\lambda\in\{10^{-4},10^{-3},10^{-2},10^{-1},1,10\}$.
    $\alpha_\lambda=1$ is the \emph{reference damping} that the abstract and
    \cref{sec:expstep} read at, and the one \cref{tab:stepcoverage} is taken
    at: it sets $\lambda_\ell$ to the mean eigenvalue of the block, so the
    damping is on the scale of the curvature it damps and not on an absolute
    one. On
    ViT-Lite-6/4 the block is also split by group of positions, the class token
    against the $64$ patches, which gives $a_{\mathrm{cls}}$
    (\cref{fig:vitfinal}b).
  \item \textbf{Precision.} \texttt{float64}, TF32 off, cuDNN deterministic,
    model in evaluation mode, on one NVIDIA H100 80\,GB (PyTorch 2.14.1). TF32
    puts the per-example gradients about $10^{-3}$ relative away. In training
    mode a layer that normalizes over the batch has no per-example gradient.
  \item \textbf{Checks.} Each reference checks its rows against autograd, by
    the sum rule and on one example, to $10^{-10}$ relative. The four dense
    terms add up to the block to $10^{-12}$ of its largest entry, and the four
    shares add up to $1$ on each layer.
\end{itemize}

\begin{table}[t]
  \centering
  \small
  \setlength{\tabcolsep}{4pt}
  \begin{tabular}{@{}lp{0.70\textwidth}@{}}
    \toprule
    AdamW \cite{loshchilov2019adamw} & no decay on the $1$-D parameters and the
      biases of CCT-2/3$\times$2 and ViT-Lite-6/4 \\
    SGD \cite{polyak1964some} & momentum $0.9$, no Nesterov; on the two
      transformers, gradient clip at norm $1.0$ and no decay on the $1$-D
      parameters \\
    Muon \cite{jordan2024muon} & momentum $0.95$, Nesterov; AdamW on each
      parameter that is not a matrix, at that network's own AdamW point \\
    Shampoo \cite{gupta2018shampoo} & $\beta_1=0.9$, $\beta_2=1.0$,
      $\epsilon=10^{-12}$; new preconditioner every $100$ steps; largest
      preconditioner block $1\,024$; grafting at $\beta_2=0.999$,
      $\epsilon=10^{-8}$ \\
    SOAP \cite{vyas2025soap} & $\beta_1=\beta_2=0.95$, $\epsilon=10^{-8}$; new
      preconditioner every $10$ steps; largest preconditioner dimension
      $10\,000$ \\
    \bottomrule
  \end{tabular}
  \caption{\textbf{The five optimizers.} Each row holds what does not change
  with the network; the learning rate and decay are tuned
  (\cref{tab:hparams}).}
  \label{tab:optim}
\end{table}

\textbf{Choice of the learning rate and the weight decay.} These two values are
tuned for each pair of network and optimizer, on a grid over the rate $\eta$
and the decay $\gamma$. The criterion is the mean validation accuracy of the
last five epochs, on the $5\,000$ held-out validation images. We read the last epochs rather than the best one because the measured weights
are the final weights, and because the best of $200$ epochs is biased upward
by $0.4$ to $0.65$ points. When the best point lands on an edge of its grid we
extend the grid one step past that edge, until it is interior along both axes.
The test accuracy is read once, at the selected point, and never during
selection. The recorded grid of SGD, at
batch $128$, is: ResNet-20 $\eta\in\{0.05,0.1,0.2\}$,
$\gamma\in\{1,5\}\cdot10^{-4}$; ResNet-50 $\eta\in\{0.05,0.1,0.2\}$,
$\gamma\in\{2.5,5\}\cdot10^{-4}$; CNN-GN $\eta\in\{0.03,0.1,0.3\}$,
$\gamma\in\{5\cdot10^{-5},5\cdot10^{-4}\}$; the MLP and the transformers
$\eta\in\{0.01,0.03,0.1\}$, $\gamma\in\{10^{-4},10^{-3}\}$. The edge rule then
adds the points outside these sets, such as $\eta=0.316$ on ViT-Lite-6/4. Over
the twelve pairs of network and dataset, the five optimizers are $0.3$ to $7.1$
accuracy points apart, median $4.2$, so none trains on a trajectory the
others cannot reach.

\begin{table}[t]
  \centering
  \small
  \setlength{\tabcolsep}{4.5pt}
  \begin{tabular}{@{}l rrr rrr rrr rrr rrr@{}}
    \toprule
    & \multicolumn{3}{c}{AdamW} & \multicolumn{3}{c}{SGD}
    & \multicolumn{3}{c}{Muon} & \multicolumn{3}{c}{Shampoo}
    & \multicolumn{3}{c}{SOAP} \\
    \cmidrule(lr){2-4}\cmidrule(lr){5-7}\cmidrule(lr){8-10}\cmidrule(lr){11-13}\cmidrule(lr){14-16}
    network & $\eta$ & $\gamma$ & acc.\ & $\eta$ & $\gamma$ & acc.\
    & $\eta$ & $\gamma$ & acc.\ & $\eta$ & $\gamma$ & acc.\
    & $\eta$ & $\gamma$ & acc.\ \\
    \midrule
    \multicolumn{16}{@{}l}{\emph{CIFAR-10}} \\
    MLP              & 3.16 &  50 & 61.1 & 100 & 0.1  & 60.8 & 63.2 & 2.5  & 61.4 & 3.16 &  50 & 63.1 & 0.949 & 100 & 66.0 \\
    CNN-GN           & 10   &   5 & 77.4 & 300 & 0.05 & 77.9 & 20   & 2.5  & 73.2 & 10   &   5 & 77.8 & 30    &  10 & 78.6 \\
    ResNet-20        & 1    & 500 & 92.9 &  50 & 0.5  & 93.1 & 63.2 & 25   & 93.6 & 1    & 500 & 93.6 & 3     & 100 & 93.7 \\
    ResNet-50        & 0.316& 500 & 96.3 &  50 & 0.5  & 96.4 & 6.32 & 25   & 96.2 & 3.16 &  50 & 96.3 & 3     & 100 & 96.4 \\
    CCT-2/3$\times$2 & 1.74 &  60 & 89.7 & 100 & 0.1  & 88.6 & 6.32 & 16.5 & 89.7 & 3.16 &  60 & 90.4 & 3     & 100 & 90.7 \\
    ViT-Lite-6/4     & 0.55 & 600 & 87.5 & 316 & 0.1  & 86.4 & 6.32 & 16.5 & 90.1 & 1    &  60 & 88.5 & 3     & 100 & 89.7 \\
    \midrule
    \multicolumn{16}{@{}l}{\emph{CIFAR-100}} \\
    MLP              & 3.16 &  50 & 31.2 &  30 & 0.1  & 30.7 & 20   & 25   & 31.0 & 3.16 &  50 & 33.3 & 0.949 & 100 & 36.1 \\
    CNN-GN           & 10   &   5 & 43.2 & 300 & 0.05 & 44.7 & 20   & 25   & 38.7 & 10   &   5 & 44.5 & 9.49  &  10 & 45.0 \\
    ResNet-20        & 3.16 &  50 & 68.3 & 100 & 0.5  & 69.5 & 20   & 25   & 69.6 & 10   &  50 & 70.6 & 9.49  & 100 & 70.9 \\
    ResNet-50        & 1    & 500 & 78.8 &  50 & 1    & 81.3 & 200  & 25   & 78.8 & 1    & 500 & 80.1 & 30    &  10 & 77.4 \\
    CCT-2/3$\times$2 & 5.5  &  60 & 65.1 & 316 & 0.1  & 64.1 & 63.2 & 16.5 & 66.3 & 3.16 &  60 & 67.2 & 9.49  & 100 & 68.6 \\
    ViT-Lite-6/4     & 0.55 & 600 & 62.9 & 300 & 0.1  & 59.7 & 20   & 16.5 & 66.2 & 1    &  60 & 62.3 & 3     &  10 & 66.8 \\
    \bottomrule
  \end{tabular}
  \caption{\textbf{The selected operating point of each of the $60$ pairs of
  network and optimizer.} $\eta$ is the peak learning rate and $\gamma$ the
  weight decay, both in units of $10^{-3}$, selected on seed~$0$ and kept for
  the other two. \emph{acc.}\ is the top-1 accuracy on the official test set,
  in percent, as the mean over the three seeds, whose range is $0.4$ points in median,
  $1.7$ at worst; \cref{tab:optim} holds the settings each column keeps fixed.}
  \label{tab:hparams}
\end{table}

\textbf{The two probe halves, and the reading floor.} Every quantity is measured
once on each probe half, and the gap between the two halves is that
reading's own estimate of its sampling variability. It is an empirical
agreement check between two draws, not a bound on either's error. A structure is also fitted on one half and scored
on the other, which the campaign calls \emph{held out}, so no error reads
the half that built it; every $\eta^\star$ \cref{sec:exp} quotes is held out. The
range of a share over seeds~$0$, $1$ and~$2$ has a median of $0.019$ and a
ninth decile of $0.15$, so $0.05$ is the seed spread of a typical layer and
not a bound on it. A difference therefore counts only above
$2\max(\text{half gap},0.05)$, which gives the floor of $0.10$ that
\cref{sec:exp} applies.

\begin{figure}[h]
  \centering
  \ifdefined\xpearson\else\input{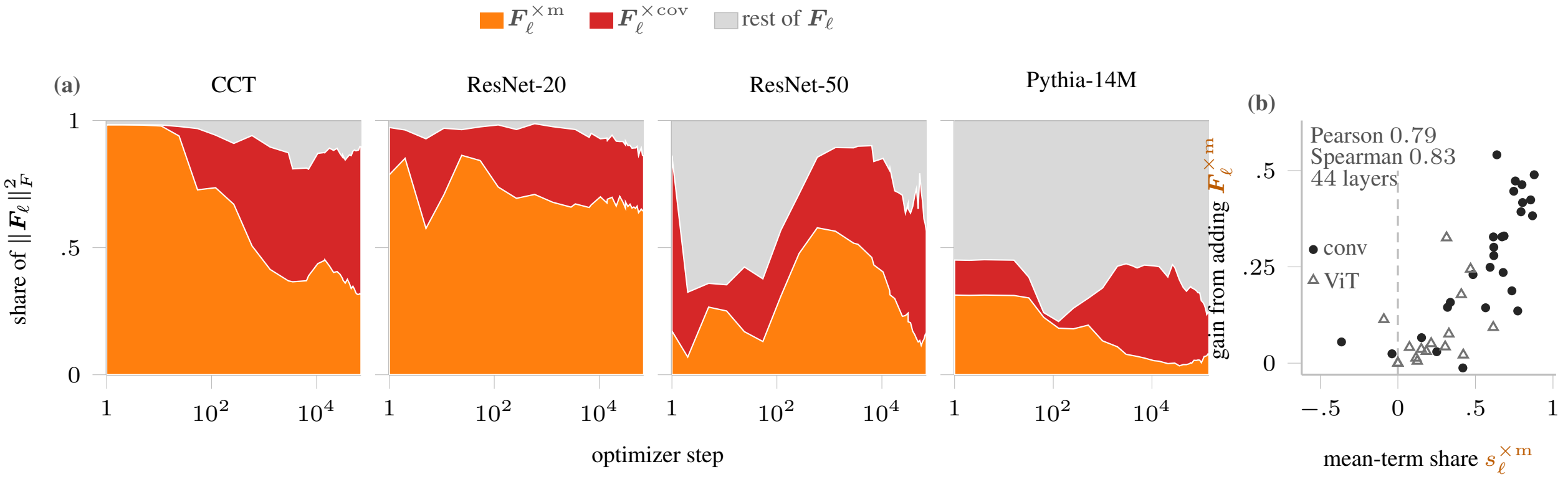}\fi

\begin{tikzpicture}

\pgfplotsset{
  stax/.style={
    font=\scriptsize, width=2.70cm, height=2.70cm, scale only axis,
    xmode=log, xmin=1, log basis x=10,
    xtick={1,1e2,1e4}, xticklabels={$1$,$10^{2}$,$10^{4}$},
    ymin=0, ymax=1, ytick={0,0.5,1}, yticklabels={$0$,$.5$,$1$},
    axis line style={draw=cRule, line width=.6pt},
    tick align=outside, xtick style={draw=cRule}, ytick style={draw=cRule},
    every tick label/.append style={font=\scriptsize},
    axis x line*=bottom, axis y line*=left,
    enlarge x limits=false, clip=true,
    title style={font=\scriptsize, yshift=-1pt},
  },
  band/.style={draw=white, line width=.4pt},
}
\begin{groupplot}[
  group style={group size=4 by 1, horizontal sep=0.30cm,
               yticklabels at=edge left},
  stax,
]
%
\newcommand{\stack}[3]{%
  \nextgroupplot[title={#2}, xmax=#3]
  \addplot[draw=none, fill=cFill] coordinates {(1,1) (#3,1)} \closedcycle;
  \addplot[band, fill=cFxcovMark] table[col sep=comma, x=step, y=cmd]
    {data/crossterms_#1.csv} \closedcycle;
  \addplot[band, fill=cFcmMark] table[col sep=comma, x=step, y=cm]
    {data/crossterms_#1.csv} \closedcycle;
  \draw[cRule, line width=.4pt] (axis cs:1,1) -- (axis cs:#3,1);
}
\stack{cct}{CCT}{70200}
\stack{resnet20}{ResNet-20}{70200}
\stack{resnet50}{ResNet-50}{70200}
\stack{pythia14m}{Pythia-14M}{143000}
\end{groupplot}

\node[anchor=south, font=\scriptsize, cNote, inner sep=0pt] at
  ($(group c1r1.north west)!0.5!(group c4r1.north east)+(0pt,26pt)$) {%
  \tikz[baseline=-.5ex]{\fill[cFcmMark] (0,-2.4pt) rectangle (7pt,2.4pt);}%
    \,$\Fish_\ell^{\times\mathrm{m}}$\quad
  \tikz[baseline=-.5ex]{\fill[cFxcovMark] (0,-2.4pt) rectangle (7pt,2.4pt);}%
    \,$\Fish_\ell^{\times\mathrm{cov}}$\quad
  \tikz[baseline=-.5ex]{\draw[cRule, line width=.3pt, fill=cFill]
    (0,-2.4pt) rectangle (7pt,2.4pt);}\,rest of $\Fish_\ell$%
};
\node[font=\scriptsize, anchor=north] at
  ($(group c1r1.south west)!0.5!(group c4r1.south east)+(0pt,-18pt)$)
  {optimizer step};
\node[font=\scriptsize, rotate=90, anchor=south] at
  ($(group c1r1.south west)!0.5!(group c1r1.north west)+(-19pt,0pt)$)
  {share of $\lVert\Fish_\ell\rVert_F^2$};
\node[font=\scriptsize, cNote, anchor=south east] at
  ($(group c1r1.north west)+(-4.26pt,3.8pt)$) {\textbf{(a)}};

\begin{axis}[
  name=gain,
  at={($(group c4r1.north east)+(28pt,0pt)$)}, anchor=north west,
  font=\scriptsize, width=2.70cm, height=2.70cm, scale only axis,
  xmin=-0.62, xmax=1.02, ymin=-0.03, ymax=0.63,
  xtick={-0.5,0,0.5,1}, xticklabels={$-.5$,$0$,$.5$,$1$},
  ytick={0,0.25,0.5}, yticklabels={$0$,$.25$,$.5$},
  axis line style={draw=cRule, line width=.6pt},
  tick align=outside, xtick style={draw=cRule}, ytick style={draw=cRule},
  every tick label/.append style={font=\scriptsize},
  axis x line*=bottom, axis y line*=left, clip=false,
  xlabel={mean-term share $\sFcm$},
  ylabel={gain from adding $\Fcm$},
  xlabel style={font=\scriptsize, yshift=-1pt},
  ylabel style={font=\scriptsize, yshift=-4pt},
]
\draw[cRule, line width=.6pt, densely dashed]
  (axis cs:0,-0.03) -- (axis cs:0,0.50);
\addplot[only marks, mark=*, mark size=1.15pt, cInk]
  table[x=s_cm, y=gain, col sep=comma] {data/crossterms_gain_conv.csv};
\addplot[only marks, mark=triangle, mark size=1.6pt, line width=.6pt, cInkB]
  table[x=s_cm, y=gain, col sep=comma] {data/crossterms_gain_tfmr.csv};
%
\node[font=\scriptsize, cNote, anchor=north west, inner sep=1.5pt,
      align=left]
  at (axis cs:-0.60,0.628)
  {Pearson $\xpearson$\\[-1.5pt]Spearman $\xspearman$\\[-1.5pt]$\xpoints$ layers};
\addplot[only marks, mark=*, mark size=1.15pt, cInk, forget plot]
  coordinates {(-0.545,0.295)};
\addplot[only marks, mark=triangle, mark size=1.6pt, line width=.6pt, cInkB,
         forget plot] coordinates {(-0.545,0.215)};
\node[font=\scriptsize, cNote, anchor=west, inner sep=1.5pt]
  at (axis cs:-0.515,0.295) {conv};
\node[font=\scriptsize, cNote, anchor=west, inner sep=1.5pt]
  at (axis cs:-0.515,0.215) {ViT};
\end{axis}
\node[font=\scriptsize, cNote, anchor=east] at
  ($(gain.north west)+(-4.26pt,5pt)$) {\textbf{(b)}};

\path ([shift={(-3pt,-10pt)}]current bounding box.south west)
      ([shift={(3pt,3pt)}]current bounding box.north east);
\end{tikzpicture}
  \caption{\textbf{Cross-position shares and the error reduction from adding
  the mean term.} \textbf{(a)} Median cross-position mean and covariance
  shares during training. Gray fills the gap to one. \textbf{(b)} Reduction
  in K-FAC error after rescaling, plotted against the share of the added
  term.}
  \label{fig:crossterms}
\end{figure}

\begin{figure}[h]
  \centering
  \scalebox{0.94}{\input{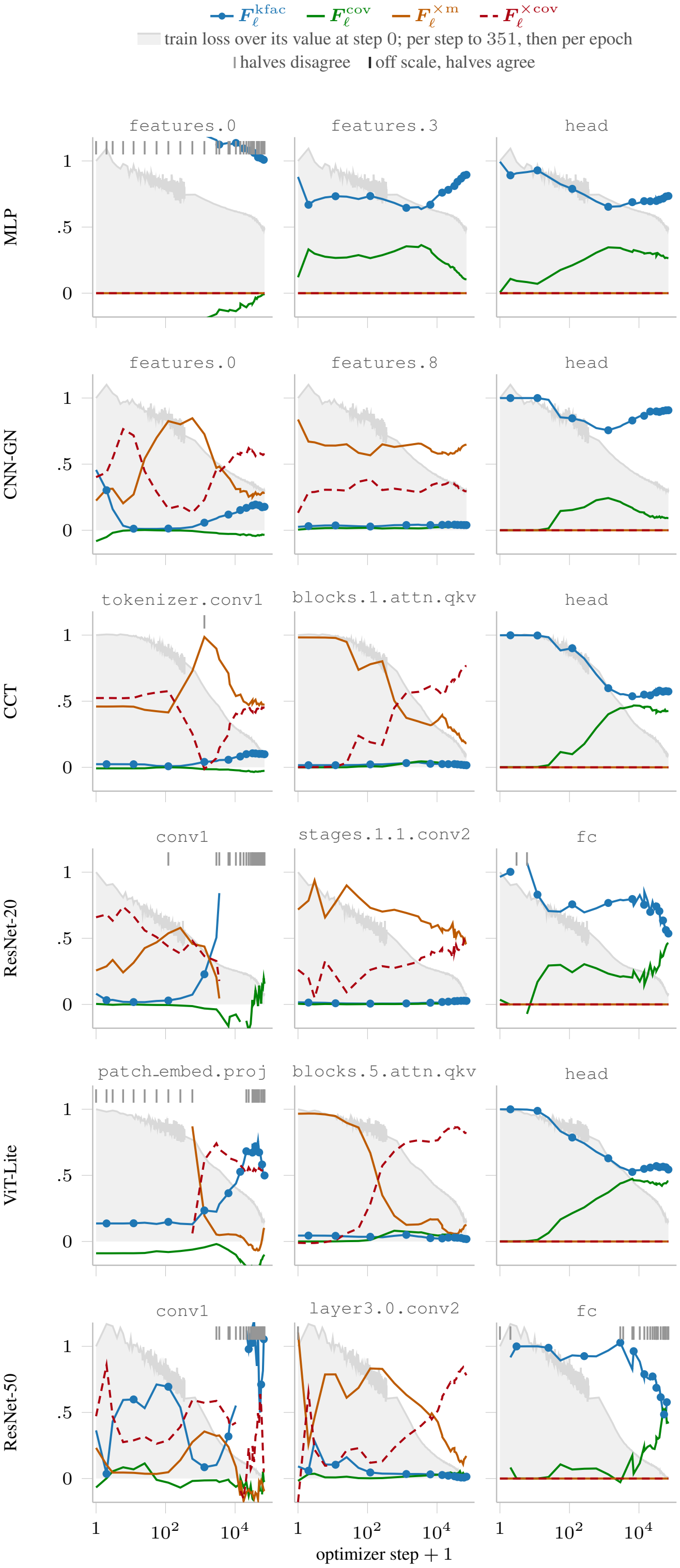}
\begin{tikzpicture}
\pgfplotsset{
  llax/.style={
    font=\scriptsize,
    width=2.45cm, height=2.45cm, scale only axis,
    xmode=log, xmin=0.8, xmax=1.2e5, log basis x=10,
    xtick={1,1e2,1e4}, xticklabels={$1$,$10^{2}$,$10^{4}$},
    ymin=-0.18, ymax=1.18, ytick={0,0.5,1}, yticklabels={$0$,$.5$,$1$},
    axis line style={draw=cRule, line width=.5pt},
    tick align=outside, xtick style={draw=cRule}, ytick style={draw=cRule},
    every tick label/.append style={font=\scriptsize},
    axis x line*=bottom, axis y line*=left,
    grid=none,
    clip=true, unbounded coords=jump,
    title style={font=\scriptsize, cNote, yshift=-7pt},
  },
  lay/.style={no marks, line width=.8pt},
  layE/.style={line width=.8pt, mark=*, mark size=1.15pt, mark repeat=3,
               mark phase=2,
               mark options={solid, draw=cFkfac, fill=cFkfac}},
  rug/.style={only marks, mark=|, mark size=2.6pt, cInkC, line width=.7pt},
  rugoff/.style={only marks, mark=|, mark size=2.6pt, cInk, line width=.9pt},
  tlfill/.style={draw=none, fill=cWash},
  tledge/.style={no marks, draw=cFill, line width=.7pt},
}
\begin{groupplot}[
  group style={group size=3 by 6, horizontal sep=0.30cm, vertical sep=0.78cm,
               xticklabels at=edge bottom,
               yticklabels at=edge left},
  llax,
]
\newcommand{\lpanel}[2]{%
  \nextgroupplot[title={\csname lossname#1#2\endcsname}]
  \addplot[tlfill] table[col sep=comma, x=step1, y=lossn]
    {data/loss_tl_#1.csv} \closedcycle;
  \addplot[tledge] table[col sep=comma, x=step1, y=lossn]
    {data/loss_tl_#1.csv};
  \addplot[layE, cFkfac]             table[col sep=comma, x=step1, y=kfac] {data/loss_lay_#1#2.csv};
  \addplot[lay, cFcov]               table[col sep=comma, x=step1, y=cov]  {data/loss_lay_#1#2.csv};
  \addplot[lay, cFcm]                table[col sep=comma, x=step1, y=xm]   {data/loss_lay_#1#2.csv};
  \addplot[lay, cFxcov, densely dashed] table[col sep=comma, x=step1, y=xcov] {data/loss_lay_#1#2.csv};
  \addplot[rug]    table[col sep=comma, x=badx, y expr=1.10] {data/loss_lay_#1#2.csv};
  \addplot[rugoff] table[col sep=comma, x=offx, y expr=1.10] {data/loss_lay_#1#2.csv};
}
\newcommand{\lrow}[1]{\lpanel{#1}{1}\lpanel{#1}{2}\lpanel{#1}{3}}
\lrow{mlp} \lrow{cnngn} \lrow{cct}
\lrow{resnet20} \lrow{vitlite} \lrow{resnet50}
\end{groupplot}
\foreach \r/\n in {1/MLP, 2/CNN-GN, 3/CCT, 4/ResNet-20, 5/ViT-Lite, 6/ResNet-50}
  \node[font=\scriptsize, rotate=90, anchor=south] at
    ($(group c1r\r.west)+(-26pt,0pt)$) {\n};
\node[font=\scriptsize, anchor=north] at
  ($(group c2r6.south west)!0.5!(group c2r6.south east)+(0pt,-14pt)$)
  {optimizer step $+\,1$};
\node[font=\scriptsize, cNote, anchor=south, align=center] at
  ($(group c1r1.north west)!0.5!(group c3r1.north east)+(0pt,22pt)$) {%
  \tikz[baseline=-.6ex]{\draw[cFkfac,line width=.9pt] (0,0) -- (9pt,0);
    \draw[cFkfac,fill=cFkfac] (4.5pt,0) circle (1.15pt);}\,$\Fkfac$\quad
  \tikz[baseline=-.6ex]{\draw[cFcov,line width=.9pt] (0,0) -- (7pt,0);}\,$\Fcov$\quad
  \tikz[baseline=-.6ex]{\draw[cFcm,line width=.9pt] (0,0) -- (7pt,0);}\,$\Fcm$\quad
  \tikz[baseline=-.6ex]{\draw[cFxcov,line width=.9pt,densely dashed] (0,0) -- (7pt,0);}\,$\Fxcov$\\[1pt]
  \tikz[baseline=-.6ex]{\fill[cWash] (0,-2.2pt) rectangle (9pt,2.2pt);
    \draw[cFill,line width=.7pt] (0,2.2pt) -- (9pt,2.2pt);}\,train loss over
    its value at step $0$; per step to $351$, then per epoch\\[1pt]
  \tikz[baseline=-.6ex]{\draw[cInkC,line width=.7pt] (0,-2.2pt) -- (0,2.2pt);}\ halves disagree\quad
  \tikz[baseline=-.6ex]{\draw[cInk,line width=.9pt] (0,-2.2pt) -- (0,2.2pt);}\ off scale, halves agree%
};
\path ([shift={(-3pt,-10pt)}]current bounding box.south west)
      ([shift={(3pt,3pt)}]current bounding box.north east);
\end{tikzpicture}}
  \caption{\textbf{Fisher shares change differently across layers of the same
  network.} Each row shows the first, middle, and last measured layers. Gray
  shading shows training loss from seed~0. Ticks mark omitted values outside
  $[-0.2,1.2]$. A gray tick means the two probe halves differ by more than
  $0.10$.}
  \label{fig:shareslayer}
\end{figure}

\textbf{Seeds.} Every pair of network and optimizer is trained on three seeds,
$0$, $1$ and~$2$, and every reading of the paper is the mean over the three.
\Cref{tab:kinds} therefore carries one reading per measured layer, the
three-seed mean, and its $n$ column sums to the $55$ measured layers on both
halves; an earlier round of the same protocol pooled the three seeds of the
MLP, CNN-GN and ResNet-20 as three observations each at a larger probe budget,
which is no longer what the merged tables hold.
\Cref{fig:kfacgap} and \cref{fig:crossterms} do come from that earlier round
and read seed~$0$ alone, and the per-step first epoch that
\cref{fig:shareslayer} draws behind its share curves is a replay of
seed~$0$.

\subsection{Pythia measurements}
\label{app:pythia}

The two language models are not trained here. The weights are EleutherAI's
released Pythia checkpoints \cite{biderman2023pythia} on the Pile
\cite{gao2020pile}, so only the measurement stage of the
campaign runs on them, and the paragraphs above apply to it unchanged except
where this subsection says otherwise.

\textbf{Models, checkpoints and projections.} Pythia-14M ($6$ blocks, width
$128$) at all $38$ released checkpoints, steps $0$ to $143\,000$, and
Pythia-160M ($12$ blocks, width $768$) at $5$ of them, steps $128$, $1\,000$,
$7\,000$, $36\,000$ and $143\,000$. Pythia advances $2^{21}=2\,097\,152$
tokens a step, which puts the last checkpoint at $300$B tokens and sets the
abscissa of \cref{fig:fisherstructure}b. Twelve projections per model, the
four of \cref{tab:kinds}'s transformer kinds in each of three blocks: $0$, $3$
and $5$ of $6$ on the 14M, $0$, $5$ and $11$ of $12$ on the 160M
(\cref{fig:pythiablocks} names them). Each reading stores the checkpoint's
Hugging Face revision and the \texttt{sha256} of its weight file. With the
bias column, $d_\ell$ runs $16\,512$--$66\,048$ on the 14M and
$590\,592$--$2\,362\,368$ on the 160M.

\textbf{Probes.} Sequences of the Pile \emph{training} split, $T_\ell=128$
tokens each: $4\,096$ sequences on the 14M and $2\,048$ on the 160M, in two
disjoint halves of equal size ($2\,048+2\,048$ and $1\,024+1\,024$) as on the
vision runs. One half therefore reads $262\,144$ tokens on the 14M and
$131\,072$ on the 160M. The probe set of a reading is identified by a content
digest stored beside it; the three probe seeds carry three different digests,
so they redraw the sequences rather than reusing one draw.

\textbf{Fisher source and Monte Carlo draws.} At a vocabulary of $50\,304$ the
exact type-2 root, which needs one column per class and per position, is out
of reach, so these blocks use the Monte Carlo root: a label is drawn from the
model's own predictive distribution at each position and the column is
$K^{-1/2}(\vt p-\vt e_{y})$, which is unbiased for $\diag(\vt p)-\vt p\vt
p^\top$ and gives one score row --- the gradient of the drawn sequence's
log-likelihood --- per draw. \textbf{$K=2$ on Pythia-14M and $K=1$ on
Pythia-160M}: the whole-block export of the 160M, which is the one read here,
draws one label per sequence, and only its discarded $64$-row slice export
draws two. The number of score rows in a half is $m=K\times$(sequences in that
half), hence $m=4\,096$ and $m=1\,024$, the two figures every
probe-to-dimension ratio below is formed from.

\textbf{Positions and causal masking.} The projection is applied at all
$T_\ell=128$ positions of a probe, so the cross-position index set
$\mathcal I^\times_\ell$ of \cref{sec:cross} holds $T_\ell(T_\ell-1)=16\,256$
ordered pairs per sequence and every position enters it. The causal mask is the model's own and
is not altered: it shapes the activations and the preactivation gradients, and
therefore the measured block, but not which pairs $(t,t')$
the sum of \cref{eq:layer_block} runs over. No position is dropped and no
position-group split is taken; the group reading of
\cref{fig:vitfinal}b exists on ViT-Lite alone.

\textbf{Probe budget per projection.} Within a model every projection is read
at the same $m$, so the depth comparison of \cref{sec:exp} carries no budget
difference; the ratio $m/d_\ell$ varies only through $d_\ell$:

\begin{center}\small
\begin{tabular}{@{}lrr@{}}
\toprule
projection & Pythia-14M & Pythia-160M \\
\midrule
attention in   & $0.083$ & $0.00058$ \\
attention out  & $0.248$ & $0.00173$ \\
feed-forward in  & $0.062$ & $0.00043$ \\
feed-forward out & $0.062$ & $0.00043$ \\
\midrule
median over the twelve & $0.073$ & $0.00051$ \\
\bottomrule
\end{tabular}
\end{center}

\textbf{Aggregation.} One rule, the vision rows' own. Within a seed, a value
is the mean of its two probe halves. Across the three probe seeds, it is the
mean of those three; the half gap a reading rule reads is the mean over seeds
of the per-seed $|v_0-v_1|$, never the gap of the averaged halves, which is
about $1/\sqrt3$ of it. Across the twelve projections the reduction is the
median and never the mean, both for the two Pythia rows of
\cref{tab:sharesgrid,fig:kfacgap} and for the per-block numbers of
\cref{sec:exp}, where it is the median of a block's four projections. The
Pythia errors of \cref{fig:kfacgap} are in-sample. Precision,
determinism and the row checks are those of the vision runs: \texttt{float64}
with TF32 off on one NVIDIA H100 80\,GB, with the sum rule holding to
$1.6\cdot10^{-15}$ and the one-example check to $9.6\cdot10^{-12}$ over the
$129$ measured cells.

\textbf{What these readings resolve.} The shares are resolved in the
probe-half sense and no better. Over the $48$ share cells of a model at the
last checkpoint, the half gap has median $0.008$ (14M) and $0.007$ (160M) and
ninth decile $0.043$ and $0.042$, against $0.004$ in median on the vision
rows. The probe-seed range is an order larger --- median $0.122$ and $0.046$,
ninth decile $0.44$ and $0.63$, above $0.05$ on $39$ of $48$ and $23$ of $48$
cells --- so the floor $2\max(\text{half gap},0.05)$ of the vision rows does
\emph{not} bound the variability of a single Pythia projection. Every Pythia
number in the paper is therefore a median over the twelve projections, and no
single-projection value is quoted outside \cref{fig:pythiablocks}, which
prints them all and flags the two cancellations.

\textbf{What they do not resolve: the step quantities.} The shares are ratios
of Frobenius inner products with $\Fish_\ell$ on both sides, but $\pi^{(i)}$
needs $\Fish_\ell$ itself to be resolved, not only its projections, and at
$m/d_\ell\le0.25$ it is not. The measurement says so at $\alpha_\lambda=1$.
The damping share $\piFlam$ runs $0.43$ to $0.97$ on the 14M and $0.996$ to
$1.000$ on \emph{all twelve} projections of the 160M, against $0.00$ to $0.52$
with median $0.15$ over the $55$ vision layers: the damping term absorbs the
whole step and the four curvature terms are left to cancel against each other.
They do so at an order the vision runs never reach --- $\piFkfac$ from $1.13$
to $5.25$ against $\piFxcov$ from $-5.32$ to $-1.03$ on the 14M, and
$\piFkfac$ up to $+603$ against $\piFxcov$ down to $-291$ on the 160M, against
$\piFkfac\in[0.05,2.93]$ and $\piFxcov\in[-1.23,0.70]$ on the vision layers. A
median pooled over either model would describe neither, so the six vision
networks alone carry \cref{tab:kinds}, \cref{fig:shareskinds}a and
\cref{sec:exp}'s step results.

\clearpage
\section{Supplementary material}
\label{app:supp}

\begin{figure}[h]
  \centering
  \begin{tikzpicture}[font=\scriptsize]

\def\pbName{1.95}  
\def\pbCol{3.25}   
\def\pbGap{0.28}   
\def\pbPan{3.48}   
\def\pbBar{3.2}    
\def\pbVgap{1.28}  

\pgfmathsetmacro{\pxA}{0.05+\pbName+0.12}
\pgfmathsetmacro{\pxB}{\pxA+\pbCol+\pbGap}
\pgfmathsetmacro{\pxC}{\pxB+\pbCol+\pbGap}
\pgfmathsetmacro{\pxD}{\pxC+\pbCol+\pbGap}
\pgfmathsetmacro{\pyTwo}{-\pbPan-\pbVgap}

\pgfplotsset{
  pbRow/.style={
    font=\scriptsize, scale only axis,
    width=\pbCol cm, height=\pbPan cm,
    xbar, bar width=\pbBar pt, y dir=reverse,
    xmin=-0.62, xmax=1.0, ymin=-0.7, ymax=11.7,
    ytick=data, yticklabels={,,,,,,,,,,,}, ytick style={draw=none},
    axis y line*=none,
    xtick={-0.5,0,0.5,1}, xticklabels={$-.5$,$0$,$.5$,$1$},
    xticklabel style={font=\scriptsize, color=cNote, yshift=1pt},
    axis x line*=bottom, axis line style={draw=cRule, line width=.5pt},
    tick align=outside, xtick style={draw=cRule, line width=.4pt},
    anchor=north west, clip=false,
    restrict x to domain*={-0.62:1.0},
  },
}
\def\pbback{%
  \draw[cRule, line width=.4pt] (axis cs:0,-0.7) -- (axis cs:0,11.7);
  \draw[cRule, line width=.3pt, densely dotted]
    (axis cs:-0.62,3.5) -- (axis cs:1.0,3.5);
  \draw[cRule, line width=.3pt, densely dotted]
    (axis cs:-0.62,7.5) -- (axis cs:1.0,7.5);}
\def\pbkind#1#2#3{%
  \pbback
  \addplot[draw=none, fill=#2]
    table[col sep=comma, y=y, x=#1] {data/pythia_blocks_#3.csv};}

\newcommand{\pbmodel}[3]{%
  \begin{axis}[pbRow, name=#3A, at={(\pxA cm,#2 cm)},
               yticklabels from table={data/pythia_blocks_#1.csv}{label},
               yticklabel style={font=\scriptsize, align=right,
                                 text width=\pbName cm, inner xsep=0pt}]
    \pbkind{kfac}{cFkfac}{#1}
  \end{axis}
  \begin{axis}[pbRow, name=#3B, at={(\pxB cm,#2 cm)}]
    \pbkind{cov}{cFcov}{#1}   \end{axis}
  \begin{axis}[pbRow, name=#3C, at={(\pxC cm,#2 cm)}]
    \pbkind{xm}{cFcm}{#1}     \end{axis}
  \begin{axis}[pbRow, name=#3D, at={(\pxD cm,#2 cm)}]
    \pbkind{xcov}{cFxcov}{#1} \end{axis}
  \foreach \ax/\sym in {#3A/{\uFkfac{\Fish_\ell^{\mathrm{kfac}}}},
                        #3B/{\uFcov{\Fish_\ell^{\mathrm{cov}}}},
                        #3C/{\uFcross{\Fish_\ell^{\times\mathrm{m}}}},
                        #3D/{\uFcross{\Fish_\ell^{\times\mathrm{cov}}}}}{%
    \node[anchor=south, inner sep=0pt, font=\scriptsize]
      at ($(\ax.north west)!0.5!(\ax.north east)+(0,0.06cm)$) {$\sym$};}}

\pgfplotstableset{col sep=comma}
\pbmodel{fourteen}{0}{pA}
\pbmodel{onesixty}{\pyTwo}{pB}

\node[anchor=south west, inner sep=0pt, font=\scriptsize]
  at ($(pAA.north west)+(-\pbName cm-0.12cm,0.06cm)$) {\textbf{Pythia-14M}};
\node[anchor=south west, inner sep=0pt, font=\scriptsize]
  at ($(pBA.north west)+(-\pbName cm-0.12cm,0.06cm)$) {\textbf{Pythia-160M}};

\path ([shift={(-3pt,-6pt)}]current bounding box.south west)
      ([shift={(3pt,3pt)}]current bounding box.north east);
\end{tikzpicture}
  \caption{\textbf{Fisher shares by projection in Pythia.} Bars show
  final-checkpoint shares and stop at the edge of the plot if off scale. The
  median K-FAC share rises at each sampled block in Pythia-14M and only at
  the last sampled block in Pythia-160M.}
  \label{fig:pythiablocks}
\end{figure}
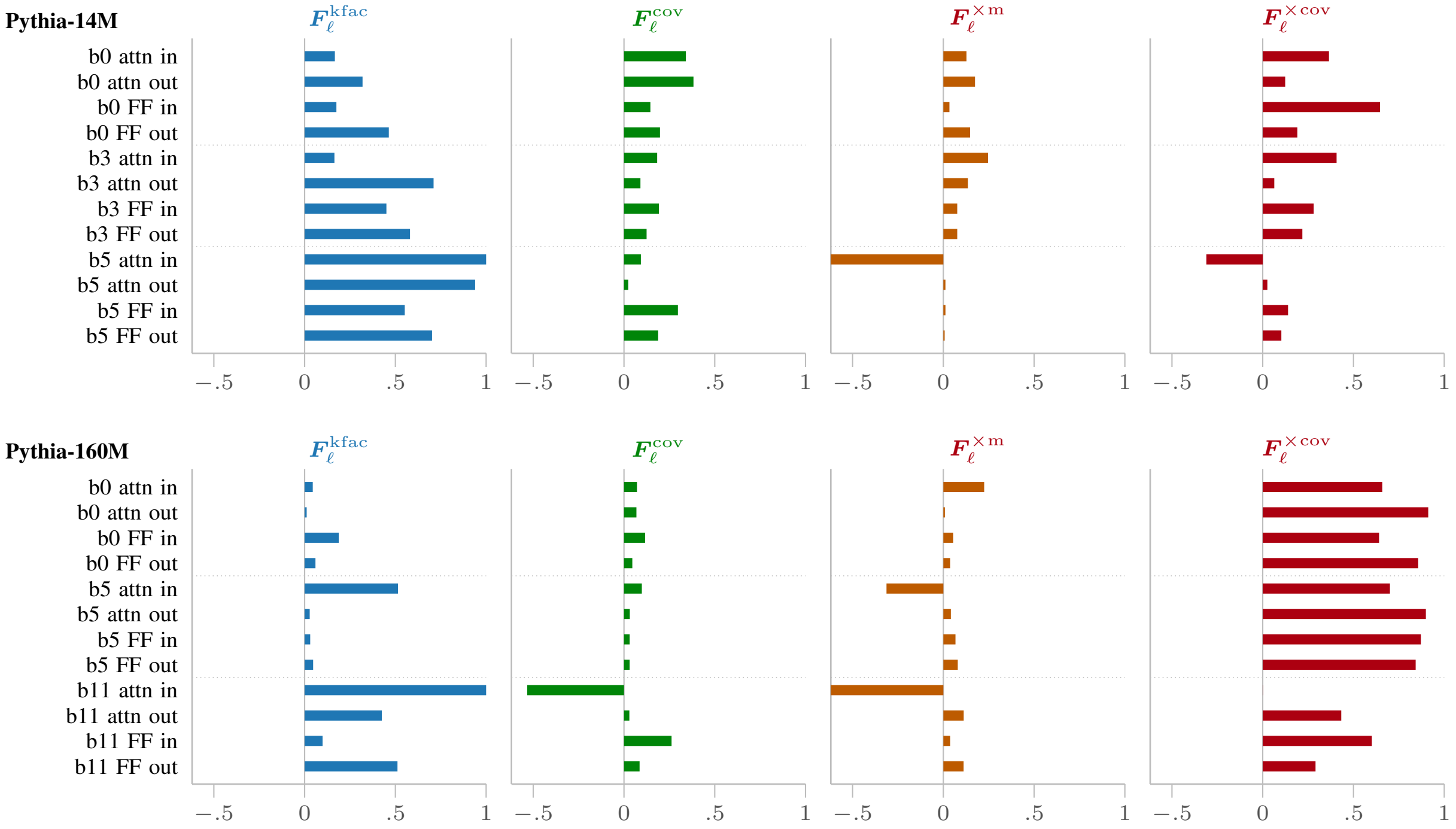

\begin{figure}[h]
  \centering
  \tikzset{
  tfterm kfac/.style={color=cFkfac, mark=*},
  tfterm cov/.style={color=cFcov, mark=square*},
  tfterm cross/.style={color=cFx, mark=triangle*},
  tfsrc true/.style={line width=0.7pt},
  tfsrc emp/.style={line width=0.6pt, densely dashed,
                    mark options={fill=white, solid}},
}
\pgfplotsset{
  tfStrip/.style={
    scale only axis, width=2.8cm, height=2.8cm,
    font=\scriptsize,
    xmin=1, xmax=7.1e4, log basis x=10,
    xtick={1,1e2,1e4}, xticklabels={$0$,$10^{2}$,$10^{4}$},
    axis line style={draw=cRule, line width=.6pt},
    tick align=outside, xtick style={draw=cRule}, ytick style={draw=cRule},
    every tick label/.append style={font=\scriptsize, color=cNote},
    axis x line*=bottom, axis y line*=left,
    enlarge x limits=false, clip=true,
    title style={font=\scriptsize, color=cInk, yshift=-2pt},
  },
}
\newcommand{\tfpair}[2]{%
  \addplot[tfterm #2, tfsrc true, mark size=1.1pt, mark repeat=6, mark phase=2]
    table[x=x, y=#2_t, col sep=comma] {data/truefisher_evo_#1.csv};
  \addplot[tfterm #2, tfsrc emp, mark size=1.1pt, mark repeat=6, mark phase=5]
    table[x=x, y=#2_e, col sep=comma] {data/truefisher_evo_#1.csv};}
\newcommand{\tfstrip}[1]{%
  \addplot[cRule, line width=0.3pt, forget plot]
    coordinates {(1,0) (7.1e4,0)};
  \tfpair{#1}{kfac}\tfpair{#1}{cov}\tfpair{#1}{cross}}
\newcommand{\tfrule}{%
  \draw[cInkB, line width=0.45pt, densely dotted]
    (axis cs:1406,\pgfkeysvalueof{/pgfplots/ymin})
    -- (axis cs:1406,\pgfkeysvalueof{/pgfplots/ymax});}

\input{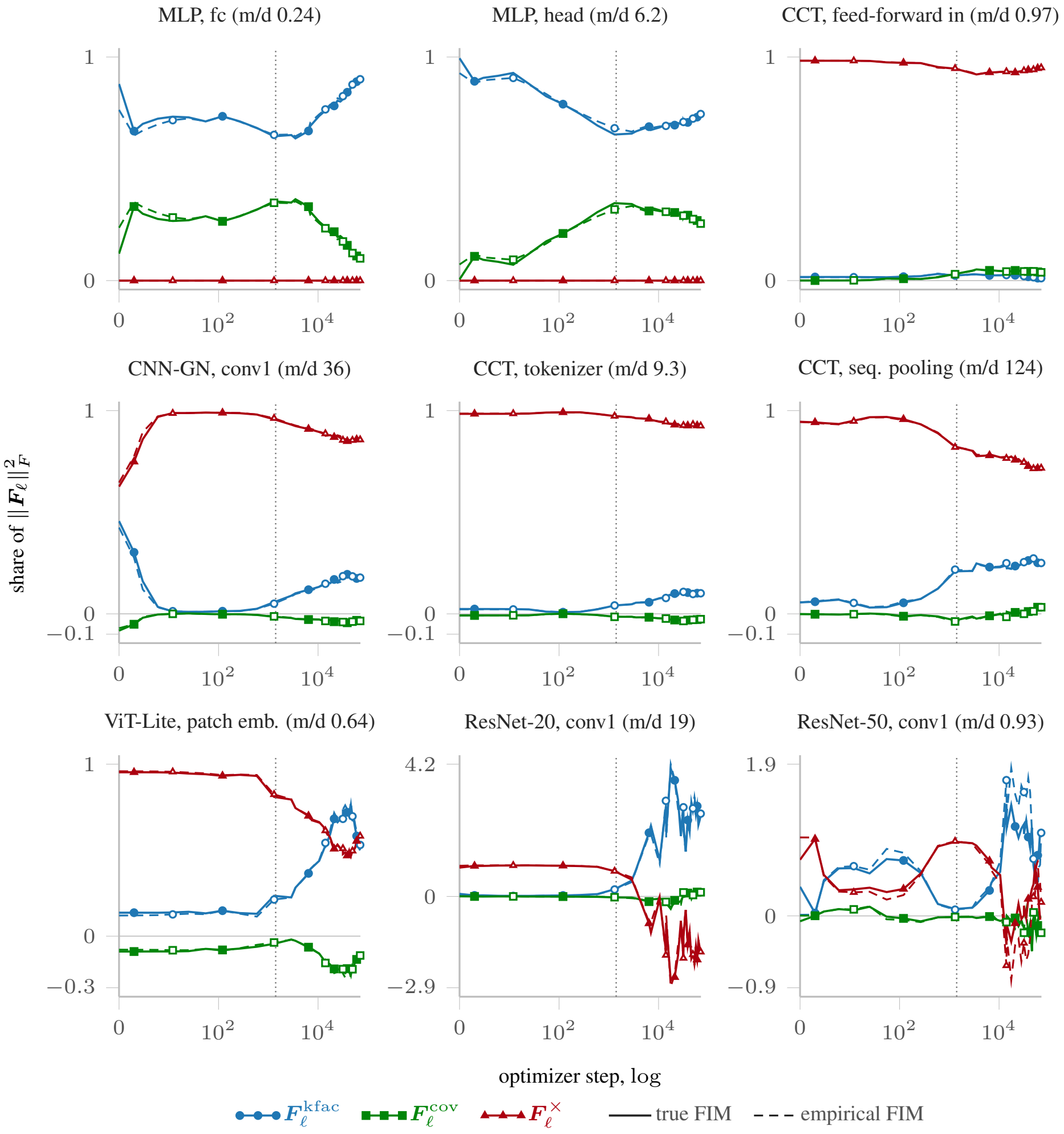}

\begin{tikzpicture}
\begin{groupplot}[
  group style={group size=3 by 3, horizontal sep=1.15cm, vertical sep=1.30cm},
  xmode=log,
  tfStrip,
]
\nextgroupplot[\tfPanelmlpfc]    \tfstrip{mlpfc}\tfrule
\nextgroupplot[\tfPanelmlphead]  \tfstrip{mlphead}\tfrule
\nextgroupplot[\tfPanelcctff]    \tfstrip{cctff}\tfrule
\nextgroupplot[\tfPanelcnnconv]  \tfstrip{cnnconv}\tfrule
\nextgroupplot[\tfPanelccttok]   \tfstrip{ccttok}\tfrule
\nextgroupplot[\tfPanelcctpool]  \tfstrip{cctpool}\tfrule
\nextgroupplot[\tfPanelvitpatch] \tfstrip{vitpatch}\tfrule
\nextgroupplot[\tfPanelrtwenty]  \tfstrip{rtwenty}\tfrule
\nextgroupplot[\tfPanelrfifty]   \tfstrip{rfifty}\tfrule
\end{groupplot}


\node[font=\scriptsize, anchor=north] at
  ($(group c2r3.south west)!0.5!(group c2r3.south east)+(0pt,-20pt)$)
  {optimizer step, $\log$};
\node[font=\scriptsize, rotate=90, anchor=south] at
  ($(group c1r2.south west)!0.5!(group c1r2.north west)+(-26pt,0pt)$)
  {share of $\lVert\Fish_\ell\rVert_F^2$};

\node[anchor=north, font=\scriptsize, color=cNote, inner sep=0pt] at
  ($(group c2r3.south west)!0.5!(group c2r3.south east)+(0pt,-34pt)$)
  {\tikz[baseline=-.5ex]{\draw[tfterm kfac, tfsrc true, mark size=1.1pt]
     plot coordinates {(0,0) (6pt,0) (12pt,0)};}\,$\Fkfac$\quad
   \tikz[baseline=-.5ex]{\draw[tfterm cov, tfsrc true, mark size=1.1pt]
     plot coordinates {(0,0) (6pt,0) (12pt,0)};}\,$\Fcov$\quad
   \tikz[baseline=-.5ex]{\draw[tfterm cross, tfsrc true, mark size=1.1pt]
     plot coordinates {(0,0) (6pt,0) (12pt,0)};}\,$\Fcross$\qquad
   \tikz[baseline=-.5ex]{\draw[cInk, tfsrc true] (0,0) -- (14pt,0);}\,true
     FIM\quad
   \tikz[baseline=-.5ex]{\draw[cInk, tfsrc emp] (0,0) -- (14pt,0);}\,empirical
     FIM};
\path ([shift={(-3pt,-10pt)}]current bounding box.south west)
      ([shift={(3pt,3pt)}]current bounding box.north east);
\end{tikzpicture}
  \caption{\textbf{True and empirical Fisher shares track closely in most
  layers.} Solid lines show the true Fisher and dashed lines show the
  empirical Fisher. Vertical dotted lines mark epoch~4.}
  \label{fig:truefisherevo}
\end{figure}

\Cref{tab:kinds} gives the exact numbers for \cref{fig:shareskinds}a. Each cell is a median over the measured layers of its kind (so a step row need not add to $1$), pooled over the architectures that measured it; $n$ counts the layer observations behind it and ``nets'' how many architectures they come
from. Both halves rest on the same population: the $55$ measured layers of the six CIFAR-10 networks at step $70\,200$, each layer read once as the mean over the three weight seeds. The two Pythia models are \emph{not} pooled in. Their shares are measured at a probe-to-dimension ratio two to three orders of magnitude below the vision rows' and with the Monte Carlo rather than the true Fisher, and their step quantities are not resolved at all, so pooling them into the four transformer kinds left the filled and the hollow bar of one row standing on two different sets of layers; they are reported on their own rows in \cref{tab:sharesgrid,fig:kfacgap} and, projection by projection, in \cref{fig:pythiablocks}. $\Sigma$ is the sum of the four medians: the four shares sum to $1$ \emph{per layer}
(\cref{prop:shares}), but each median is reached on a different layer, so a row need not.

\begin{table}[h]
  \centering
  \small
\begin{tabular}{l rr rrrr r @{\qquad} r rrrr r}
\toprule
& \multicolumn{7}{c}{inside the block, $s_\ell^{(i)}$}
& \multicolumn{6}{c}{along the exact step, $\pi^{(i)}$ at $\alpha_\lambda=1$} \\
\cmidrule(r){2-8}\cmidrule(l){9-14}
layer kind & $n$ & nets & $\Fkfac$ & $\Fcov$ & $\Fcm$ & $\Fxcov$ & $\Sigma$ & $n$ & $\Fkfac$ & $\Fcov$ & $\Fcm$ & $\Fxcov$ & $\lambda\mt{I}$ \\
\midrule
\emph{fully connected} & 2 & 1 & 0.95 & 0.05 & 0.00 & 0.00 & 1.00 & 2 & 1.61 & -0.85 & 0.00 & 0.00 & 0.24 \\
\emph{classifier head} & 6 & 6 & 0.58 & 0.42 & 0.00 & 0.00 & 1.00 & 6 & 0.72 & -0.08 & 0.00 & 0.00 & 0.27 \\
\midrule
\emph{patch embedding} & 1 & 1 & 0.50 & -0.10 & 0.10 & 0.50 & 1.00 & 1 & 0.56 & -0.07 & 0.13 & 0.20 & 0.18 \\
\emph{sequence pooling} & 1 & 1 & 0.25 & 0.04 & -0.09 & 0.81 & 1.00 & 1 & 0.45 & -0.23 & -0.20 & 0.60 & 0.40 \\
\emph{attention in} & 4 & 2 & 0.02 & 0.03 & 0.24 & 0.71 & 1.00 & 4 & 0.20 & 0.04 & 0.43 & 0.29 & 0.05 \\
\emph{attention out} & 4 & 2 & 0.20 & 0.02 & 0.36 & 0.38 & 0.96 & 4 & 0.56 & -0.04 & 0.15 & 0.33 & 0.09 \\
\emph{feed-forward in} & 4 & 2 & 0.03 & 0.05 & 0.13 & 0.68 & 0.90 & 4 & 0.20 & 0.06 & 0.11 & 0.43 & 0.06 \\
\emph{feed-forward out} & 4 & 2 & 0.06 & 0.02 & 0.20 & 0.48 & 0.75 & 4 & 0.52 & -0.08 & 0.07 & 0.20 & 0.07 \\
\emph{convolution} & 29 & 4 & 0.05 & 0.01 & 0.58 & 0.25 & 0.89 & 29 & 0.20 & 0.01 & 0.21 & 0.34 & 0.17 \\
\bottomrule
\end{tabular}

  \caption{\textbf{The four terms by kind of layer.} End of training;
  the numbers of \cref{fig:shareskinds}a. Both halves are the $55$ measured
  layers of the six CIFAR-10 networks (true FIM, AdamW, three-seed mean), so
  the two $n$ columns agree row by row; the medians are not renormalized. The
  first two kinds have $T_\ell=1$, so their cross-position terms are zero by
  \cref{thm:kfac3terms}.}
  \label{tab:kinds}
\end{table}

\begin{figure}[h]
  \centering
  \input{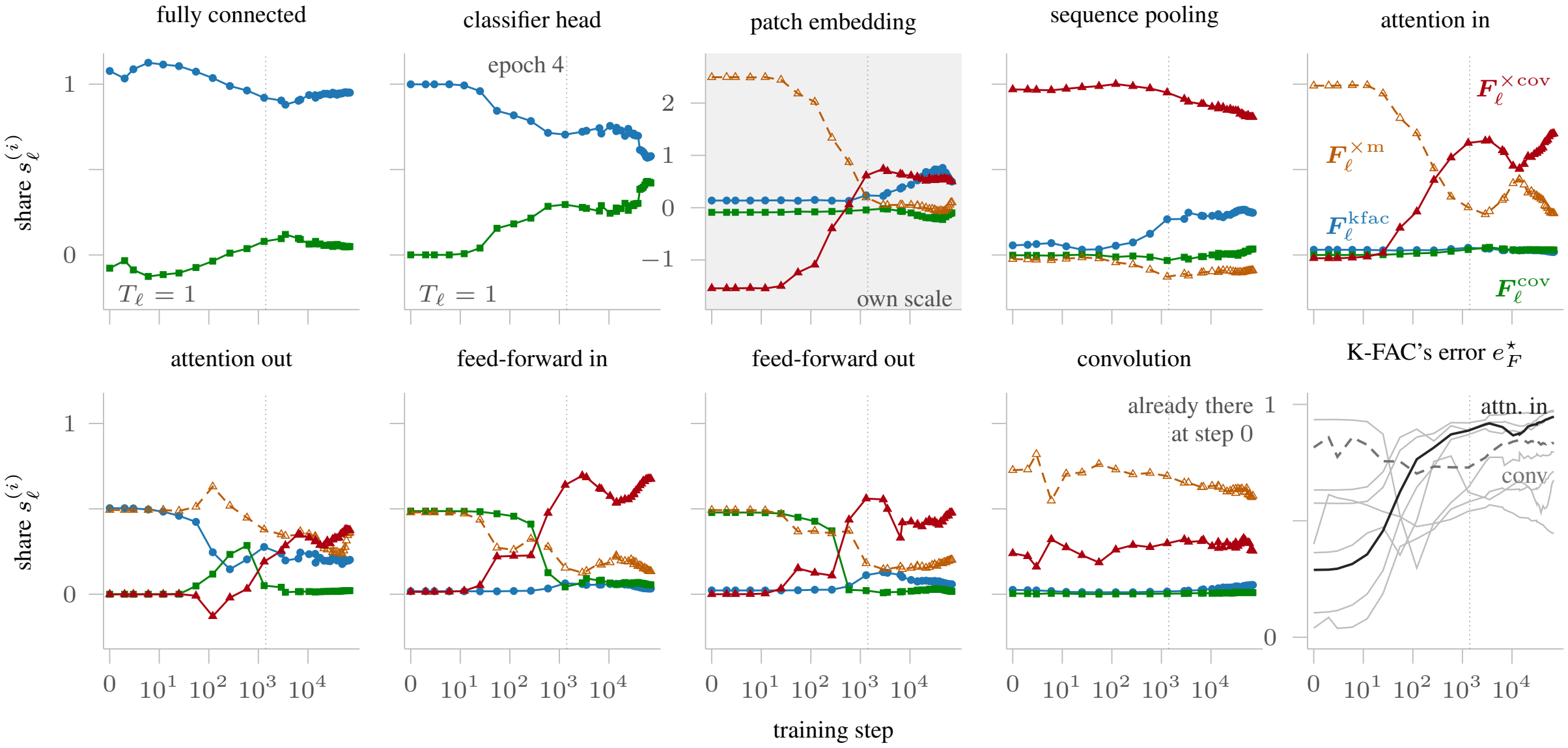}
  \caption{\textbf{Fisher shares during training by layer type.} Each share
  curve shows the median across layers of that type. The bottom-right panel
  compares K-FAC error after rescaling.}
  \label{fig:evobig}
\end{figure}

\begin{figure}[h]
  \centering
  \input{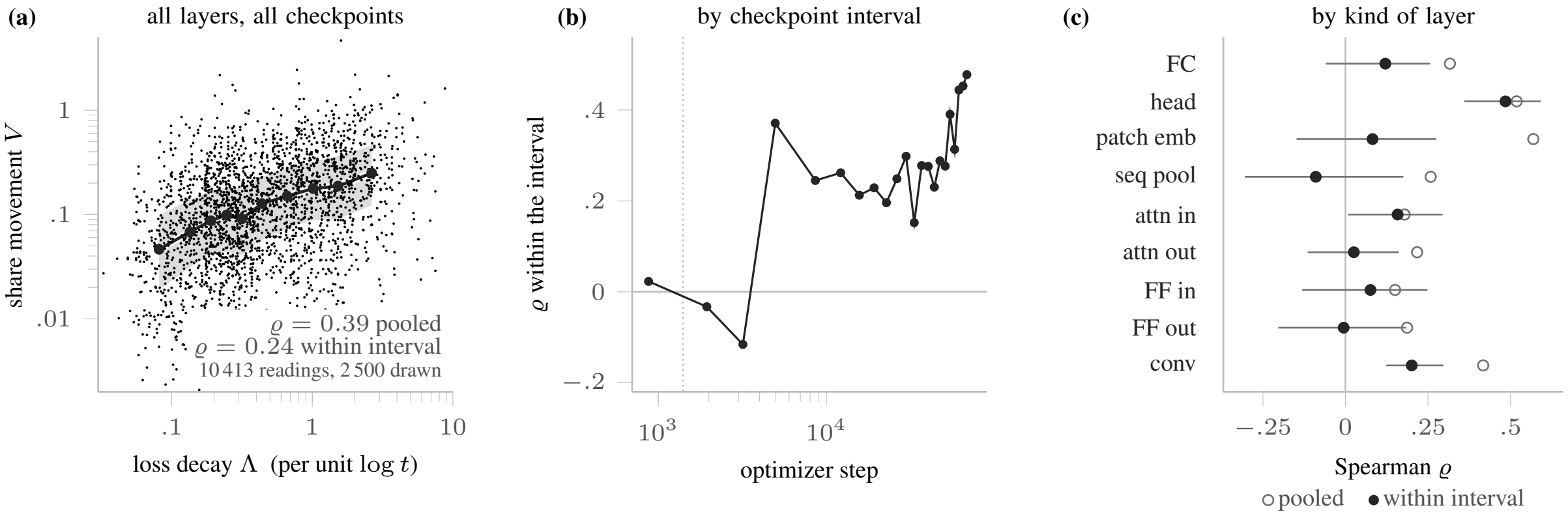}

\begin{tikzpicture}[font=\scriptsize]

\def\pA{3.60}     
\def\pB{3.60}     
\def\pC{3.45}     
\def\hPan{3.60}   
\def\tickA{0.62}  
\def\tickB{0.45}
\def\wName{1.35}  
\def\wLab{0.42}   
\def\gPan{0.95}   

\pgfmathsetmacro{\xA}{0.10+\wLab+\tickA}
\pgfmathsetmacro{\xB}{\xA+\pA+\gPan+\wLab+\tickB}
\pgfmathsetmacro{\xC}{\xB+\pB+\gPan+\wName+0.10}

\pgfplotsset{
  pan/.style={
    font=\scriptsize, width=#1 cm, height=\hPan cm, scale only axis,
    anchor=north west,
    axis line style={draw=cRule, line width=.5pt},
    tick align=outside, xtick style={draw=cRule}, ytick style={draw=cRule},
    every tick label/.append style={font=\scriptsize, color=cNote},
    axis x line*=bottom, axis y line*=left,
    enlarge x limits=false, enlarge y limits=false,
    xlabel style={font=\scriptsize, yshift=1pt},
    ylabel style={font=\scriptsize, yshift=-3pt},
  },
}
\def\head#1#2#3{%
  \node[anchor=south, inner sep=0pt, font=\scriptsize, align=center,
        text width=#3 cm]
    at ($(#1.north west)!0.5!(#1.north east)+(0,0.08cm)$) {#2};}

%
\begin{axis}[pan=\pA, name=pa, at={(\xA cm,0)},
  xmode=log, ymode=log,
  xmin=0.03, xmax=10, xtick={0.1,1,10}, xticklabels={$.1$,$1$,$10$},
  ymin=0.002, ymax=5, ytick={0.01,0.1,1},
  yticklabels={$.01$,$.1$,$1$},
  xlabel={loss decay $\Lambda$ \ (per unit $\log t$)},
  ylabel={share movement $V$},
]
\addplot[only marks, mark=*, mark size=0.16pt, draw=none, fill=cInkC,
         fill opacity=0.40]
  table[col sep=comma, x=L, y=V] {data/lossstruct_cloud.csv};
\addplot[draw=none, name path=lsq] table[col sep=comma, x=L, y=q25]
  {data/lossstruct_decile.csv};
\addplot[draw=none, name path=usq] table[col sep=comma, x=L, y=q75]
  {data/lossstruct_decile.csv};
\addplot[draw=none, fill=cFill, opacity=0.92] fill between[of=lsq and usq];
\addplot[white, line width=2.0pt, forget plot]
  table[col sep=comma, x=L, y=med] {data/lossstruct_decile.csv};
\addplot[cInk, line width=.9pt, mark=*, mark size=1.1pt,
         mark options={fill=cInk, draw=cInk}]
  table[col sep=comma, x=L, y=med] {data/lossstruct_decile.csv};
\end{axis}
\node[anchor=south east, inner sep=1.5pt, font=\scriptsize, color=cNote,
      align=right, fill=white, fill opacity=1]
  at ($(pa.south east)+(-1.5pt,1.5pt)$)
  {$\varrho=\lsRho$ pooled\\[-1.5pt]$\varrho=\lsRhoW$ within interval%
   \\[-1.5pt]{\tiny \lsN\ readings, \lsDrawn\ drawn}};
\head{pa}{all layers, all checkpoints}{\pA}

\begin{axis}[pan=\pB, name=pb, at={(\xB cm,0)},
  xmode=log, xmin=700, xmax=90000,
  xtick={1e3,1e4}, xticklabels={$10^{3}$,$10^{4}$},
  ymin=-0.22, ymax=0.56, ytick={-0.2,0,0.2,0.4},
  yticklabels={$-.2$,$0$,$.2$,$.4$},
  xlabel={optimizer step},
  ylabel={$\varrho$ within the interval},
]
\draw[cRule, line width=.5pt] (axis cs:700,0) -- (axis cs:90000,0);
\draw[cRule, line width=.5pt, densely dotted]
  (axis cs:1404,-0.22) -- (axis cs:1404,0.56);
\addplot[cInk, line width=.6pt, mark=*, mark size=1.0pt,
         mark options={fill=cInk, draw=cInk}]
  table[col sep=comma, x=mid, y=rho] {data/lossstruct_bins.csv};
\end{axis}
\head{pb}{by checkpoint interval}{\pB}

%
\begin{axis}[pan=\pC, name=pc, at={(\xC cm,0)},
  xmin=-0.37, xmax=0.66, xtick={-0.25,0,0.25,0.5},
  xticklabels={$-.25$,$0$,$.25$,$.5$},
  ymin=-0.7, ymax=8.7, y dir=reverse,
  ytick={0,1,2,3,4,5,6,7,8},
  yticklabels={FC, head, patch emb, seq pool, attn in, attn out,
               FF in, FF out, conv},
  ytick style={draw=none},
  every y tick label/.append style={font=\scriptsize, color=cInk},
  xlabel={Spearman $\varrho$},
]
\draw[cRule, line width=.5pt] (axis cs:0,-0.7) -- (axis cs:0,8.7);
\addplot[only marks, mark=o, mark size=1.5pt, line width=.5pt, cInkB]
  table[col sep=comma, x=pooled, y=y] {data/lossstruct_kinds.csv};
\addplot[only marks, mark=*, mark size=1.5pt, cInk,
         mark options={fill=cInk, draw=cInk, line width=.4pt},
         error bars/.cd, x dir=both, x explicit,
         error bar style={cInkB, line width=.5pt}, error mark=none]
  table[col sep=comma, x=win, y=y,
        x error minus=eminus, x error plus=eplus]
    {data/lossstruct_kinds.csv};
\end{axis}
\head{pc}{by kind of layer}{\pC}
\node[anchor=north, font=\scriptsize, color=cNote, inner sep=0pt]
  at ($(pc.south west)!0.5!(pc.south east)+(0,-0.98cm)$) {%
  \tikz[baseline=-.5ex]{\draw[cInkB, line width=.5pt]
    (0,0) circle (1.5pt);}\,pooled\quad
  \tikz[baseline=-.5ex]{\fill[cInk] (0,0) circle (1.5pt);}\,within interval};

\foreach \n/\l/\o in {pa/(a)/\tickA, pb/(b)/\tickB, pc/(c)/\wName}{%
  \node[font=\scriptsize, anchor=south east, inner sep=0pt]
    at ($(\n.north west)+(-\o cm,0.08cm)$) {\textbf{\l}};}

\path ([shift={(-3pt,-6pt)}]current bounding box.south west)
      ([shift={(3pt,3pt)}]current bounding box.north east);
\end{tikzpicture}
  \caption{\textbf{Rates of change in training loss and Fisher shares.}
  \textbf{(a)} Rate of change in Fisher shares versus rate of loss decrease
  between checkpoints, with medians by loss-decay decile. \textbf{(b)}
  Spearman correlation within each checkpoint interval. \textbf{(c)} Pooled
  and within-interval correlations by layer type, with $95\%$ intervals for
  the latter.}
  \label{fig:lossstruct}
\end{figure}

\begin{figure*}[p]
  \centering
  \input{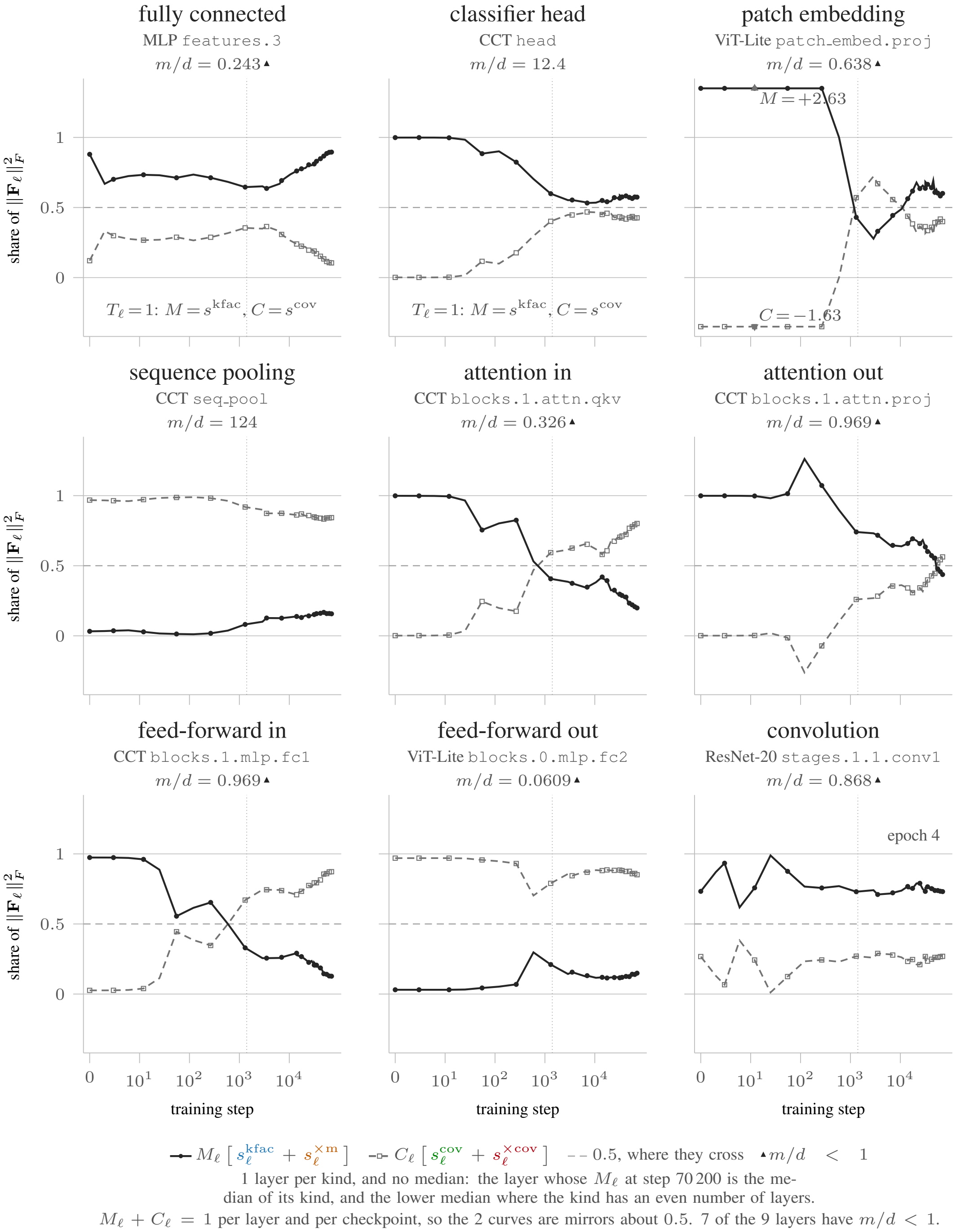}
  \caption{\textbf{Mean-product and covariance shares in representative
  layers.} For each layer type, we plot the layer with the median final
  mean-product share (lower median for even counts). Triangles at the plot
  boundary mark off-scale values.}
  \label{fig:mcpair}
\end{figure*}

\begin{figure*}[h]
  \centering
  \def\aW{70pt}      
\def\aH{70pt}      
\def\aHs{12pt}     
\def\aVs{26pt}     

\begin{tikzpicture}
\pgfplotsset{
  ladder panel/.style={
    scale only axis,
    axis line style={cRule, line width=0.35pt},
    tick style={cRule, line width=0.35pt},
    tick align=outside,
    axis x line*=bottom, axis y line*=left,
    every tick label/.append style={font=\scriptsize, color=cNote},
    label style={font=\scriptsize},
    title style={font=\scriptsize, yshift=-2pt},
    minor tick num=0,
    clip marker paths=true,
    xmode=log, xmin=0.75, xmax=1.1e5, log basis x=10,
    xtick={1,10,100,1000,10000},
    xticklabels={$0$,$10^{1}$,$10^{2}$,$10^{3}$,$10^{4}$},
    ymin=-0.32, ymax=1.18, ytick={0,0.5,1}, yticklabels={$0$,,$1$},
  },
  ladder zero/.style={axis background/.style={fill=cWash}},
  ladder kfac/.style={line width=0.55pt, mark size=1.0pt, mark repeat=1,
    color=cFkfac, mark=*,
    mark options={fill=cFkfac, draw=cFkfac, line width=0.3pt}},
  ladder cov/.style={line width=0.55pt, mark repeat=1,
    color=cFcov, mark=square*, mark size=0.85pt,
    mark options={fill=cFcov, draw=cFcov, line width=0.3pt}},
  ladder xm/.style={line width=0.55pt, mark repeat=1,
    color=cFcm, densely dashed, mark=triangle, mark size=1.3pt,
    mark options={solid, fill=white, draw=cFcm, line width=0.3pt}},
  ladder xcov/.style={line width=0.55pt, mark repeat=1,
    color=cFxcov, mark=triangle*, mark size=1.3pt,
    mark options={fill=cFxcov, draw=cFxcov, line width=0.3pt}},
  ladder err/.style={line width=0.45pt, mark=none, color=cRule},
  ladder rule/.style={cInkC, line width=0.3pt, densely dotted},
}
\tikzset{
  ladder note/.style={font=\scriptsize, color=cNote, inner sep=0pt},
  ladder tag/.style={font=\scriptsize, inner sep=0.5pt},
}

\begin{groupplot}[
    group style={group size=4 by 2, horizontal sep=\aHs, vertical sep=\aVs,
                 xticklabels at=edge bottom, yticklabels at=edge left},
    ladder panel, width=\aW, height=\aH,
  ]

\nextgroupplot[title={attention in\\[-1pt]\scriptsize $m/d=0.041$},
               title style={font=\scriptsize, align=center, yshift=-2pt},
               ylabel={$s_\ell^{(i)}$, \texttt{blocks.0}}]
  \addplot[ladder rule, forget plot] coordinates {(1405,-0.32) (1405,1.18)};
  \addplot[ladder err]  table[x=x,y=ef,col sep=comma]     {data/vit_layer_vit_b0qkv.csv};
  \addplot[ladder kfac] table[x=x,y=s_kfac,col sep=comma] {data/vit_layer_vit_b0qkv.csv};
  \addplot[ladder cov]  table[x=x,y=s_cov,col sep=comma]  {data/vit_layer_vit_b0qkv.csv};
  \addplot[ladder xm]   table[x=x,y=s_xm,col sep=comma]   {data/vit_layer_vit_b0qkv.csv};
  \addplot[ladder xcov] table[x=x,y=s_xcov,col sep=comma] {data/vit_layer_vit_b0qkv.csv};
  \node[ladder tag, color=cInkB, anchor=south east] at (axis cs:7.5e4,0.80)
       {$e_F^{\star}$};
  \node[ladder note, anchor=south west] at (axis cs:1.4,-0.30) {half $119$};

\nextgroupplot[title={attention out\\[-1pt]\scriptsize $m/d=0.122$},
               title style={font=\scriptsize, align=center, yshift=-2pt}]
  \addplot[ladder rule, forget plot] coordinates {(1405,-0.32) (1405,1.18)};
  \node[ladder note, anchor=north east] at (axis cs:1300,1.17) {epoch 4};
  \addplot[ladder err]  table[x=x,y=ef,col sep=comma]     {data/vit_layer_vit_b0proj.csv};
  \addplot[ladder kfac] table[x=x,y=s_kfac,col sep=comma] {data/vit_layer_vit_b0proj.csv};
  \addplot[ladder cov]  table[x=x,y=s_cov,col sep=comma]  {data/vit_layer_vit_b0proj.csv};
  \addplot[ladder xm]   table[x=x,y=s_xm,col sep=comma]   {data/vit_layer_vit_b0proj.csv};
  \addplot[ladder xcov] table[x=x,y=s_xcov,col sep=comma] {data/vit_layer_vit_b0proj.csv};
  \node[ladder note, anchor=south west] at (axis cs:1.4,-0.30) {half $1305$};

\nextgroupplot[title={feed-forward in\\[-1pt]\scriptsize $m/d=0.061$},
               title style={font=\scriptsize, align=center, yshift=-2pt}]
  \addplot[ladder rule, forget plot] coordinates {(1405,-0.32) (1405,1.18)};
  \addplot[ladder err]  table[x=x,y=ef,col sep=comma]     {data/vit_layer_vit_b0fc1.csv};
  \addplot[ladder kfac] table[x=x,y=s_kfac,col sep=comma] {data/vit_layer_vit_b0fc1.csv};
  \addplot[ladder cov]  table[x=x,y=s_cov,col sep=comma]  {data/vit_layer_vit_b0fc1.csv};
  \addplot[ladder xm]   table[x=x,y=s_xm,col sep=comma]   {data/vit_layer_vit_b0fc1.csv};
  \addplot[ladder xcov] table[x=x,y=s_xcov,col sep=comma] {data/vit_layer_vit_b0fc1.csv};
  \node[ladder note, anchor=south west] at (axis cs:1.4,-0.30) {half $588$};

\nextgroupplot[title={feed-forward out\\[-1pt]\scriptsize $m/d=0.061$},
               title style={font=\scriptsize, align=center, yshift=-2pt}]
  \addplot[ladder rule, forget plot] coordinates {(1405,-0.32) (1405,1.18)};
  \addplot[ladder err]  table[x=x,y=ef,col sep=comma]     {data/vit_layer_vit_b0fc2.csv};
  \addplot[ladder kfac] table[x=x,y=s_kfac,col sep=comma] {data/vit_layer_vit_b0fc2.csv};
  \addplot[ladder cov]  table[x=x,y=s_cov,col sep=comma]  {data/vit_layer_vit_b0fc2.csv};
  \addplot[ladder xm]   table[x=x,y=s_xm,col sep=comma]   {data/vit_layer_vit_b0fc2.csv};
  \addplot[ladder xcov] table[x=x,y=s_xcov,col sep=comma] {data/vit_layer_vit_b0fc2.csv};
  \node[ladder note, anchor=south west] at (axis cs:1.4,-0.30) {half $588$};

\nextgroupplot[ylabel={$s_\ell^{(i)}$, \texttt{blocks.5}},
               xlabel={training step}]
  \addplot[ladder rule, forget plot] coordinates {(1405,-0.32) (1405,1.18)};
  \addplot[ladder err]  table[x=x,y=ef,col sep=comma]     {data/vit_layer_vit_b5qkv.csv};
  \addplot[ladder kfac] table[x=x,y=s_kfac,col sep=comma] {data/vit_layer_vit_b5qkv.csv};
  \addplot[ladder cov]  table[x=x,y=s_cov,col sep=comma]  {data/vit_layer_vit_b5qkv.csv};
  \addplot[ladder xm]   table[x=x,y=s_xm,col sep=comma]   {data/vit_layer_vit_b5qkv.csv};
  \addplot[ladder xcov] table[x=x,y=s_xcov,col sep=comma] {data/vit_layer_vit_b5qkv.csv};
  \node[ladder note, anchor=south west] at (axis cs:1.4,-0.30) {half $265$};

\nextgroupplot[ladder zero, xlabel={training step}]
  \addplot[ladder rule, forget plot] coordinates {(1405,-0.32) (1405,1.18)};
  \addplot[ladder err]  table[x=x,y=ef,col sep=comma]     {data/vit_layer_vit_b5proj.csv};
  \addplot[ladder kfac] table[x=x,y=s_kfac,col sep=comma] {data/vit_layer_vit_b5proj.csv};
  \addplot[ladder cov]  table[x=x,y=s_cov,col sep=comma]  {data/vit_layer_vit_b5proj.csv};

\nextgroupplot[ladder zero, xlabel={training step}]
  \addplot[ladder rule, forget plot] coordinates {(1405,-0.32) (1405,1.18)};
  \addplot[ladder err]  table[x=x,y=ef,col sep=comma]     {data/vit_layer_vit_b5fc1.csv};
  \addplot[ladder kfac] table[x=x,y=s_kfac,col sep=comma] {data/vit_layer_vit_b5fc1.csv};
  \addplot[ladder cov]  table[x=x,y=s_cov,col sep=comma]  {data/vit_layer_vit_b5fc1.csv};

\nextgroupplot[ladder zero, xlabel={training step}]
  \addplot[ladder rule, forget plot] coordinates {(1405,-0.32) (1405,1.18)};
  \addplot[ladder err]  table[x=x,y=ef,col sep=comma]     {data/vit_layer_vit_b5fc2.csv};
  \addplot[ladder kfac] table[x=x,y=s_kfac,col sep=comma] {data/vit_layer_vit_b5fc2.csv};
  \addplot[ladder cov]  table[x=x,y=s_cov,col sep=comma]  {data/vit_layer_vit_b5fc2.csv};
\end{groupplot}

\node[ladder note, anchor=north west, align=left,
      text width=\dimexpr\aW*4+\aHs*3\relax]
     at ($(group c1r2.south west)+(0,-34pt)$)
     {\tikz[baseline=-0.5ex]{\draw[cFkfac, line width=0.55pt] (0,0) -- (12pt,0);
        \fill[cFkfac] (6pt,0) circle (1.0pt);}\,$\Fkfac$\quad
      \tikz[baseline=-0.5ex]{\draw[cFcov, line width=0.55pt] (0,0) -- (12pt,0);
        \fill[cFcov] (5.1pt,-0.85pt) rectangle (6.9pt,0.85pt);}\,$\Fcov$\quad
      \tikz[baseline=-0.5ex]{\draw[cFcm, line width=0.55pt, densely dashed]
          (0,0) -- (12pt,0);
        \draw[cFcm, line width=0.3pt, fill=white]
          (4.7pt,-0.8pt) -- (7.3pt,-0.8pt) -- (6pt,1.5pt) -- cycle;}\,$\Fcm$\quad
      \tikz[baseline=-0.5ex]{\draw[cFxcov, line width=0.55pt] (0,0) -- (12pt,0);
        \draw[cFxcov, line width=0.3pt, fill=cFxcov]
          (4.7pt,-0.8pt) -- (7.3pt,-0.8pt) -- (6pt,1.5pt) -- cycle;}\,$\Fxcov$\quad
      \tikz[baseline=-0.5ex]{\draw[cRule, line width=0.45pt] (0,0) -- (12pt,0);}%
        \,$e_F^{\star}$, K-FAC's held-out error};
\path ([yshift=-4pt]current bounding box.south);
\end{tikzpicture}
  \caption{\textbf{Cross-position terms vanish in three ViT-Lite projections
  throughout training.} Curves show Fisher shares and held-out K-FAC error
  in the first and final blocks. In shaded panels, only the class token has
  a nonzero output gradient. \emph{Half} marks when the cross-position
  covariance share completes half of its change.}
  \label{fig:vitladder}
\end{figure*}
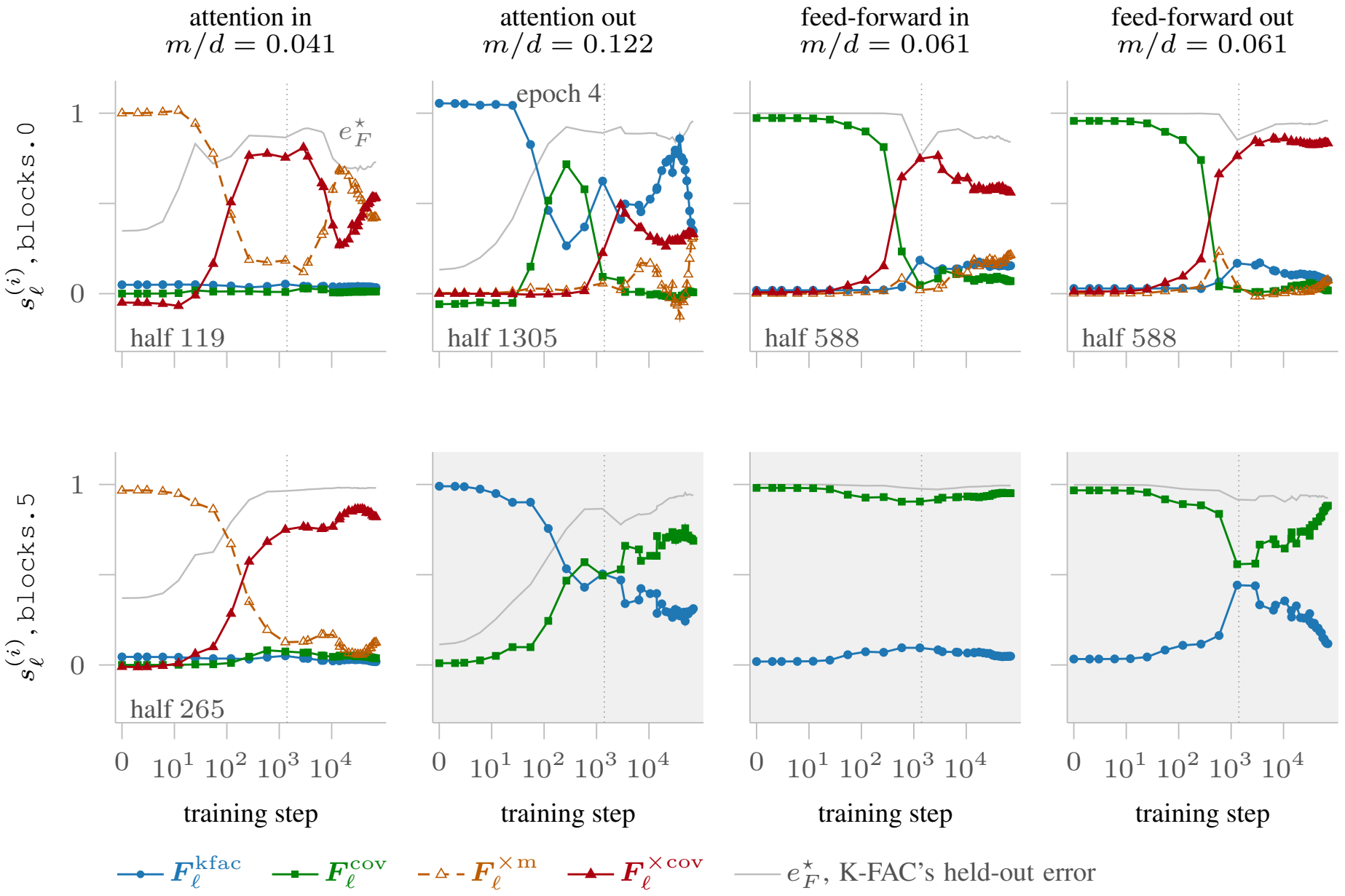

\begin{figure*}[h]
  \centering
  \input{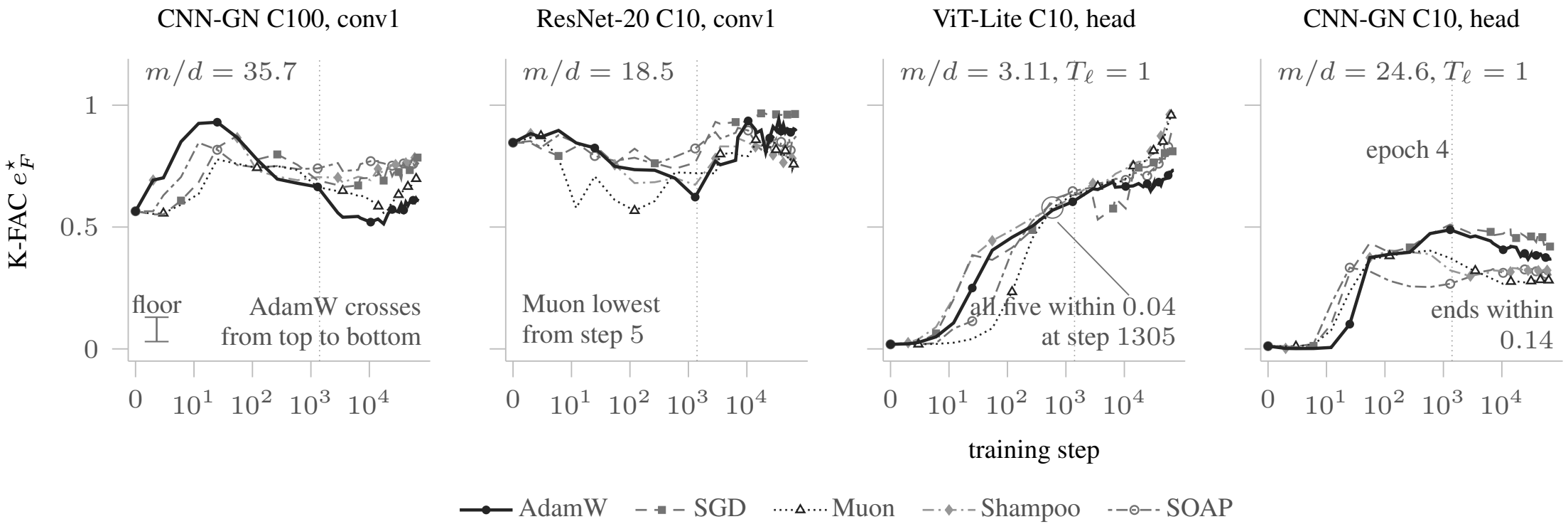}
  \caption{\textbf{Optimizer differences in K-FAC error exceed the threshold
  in four blocks.} Curves show held-out error after rescaling. The ruler
  marks the minimum threshold of $0.10$.}
  \label{fig:opt-c}
\end{figure*}

\begin{table}[h]
  \centering
  \footnotesize
\setlength{\tabcolsep}{4pt}%
\begin{tabular}{l r rr rr rr rr @{\qquad} rrr}
\toprule
& & \multicolumn{8}{c}{$s_\ell^{(i)}$: median over the five optimizers, and their range}& \multicolumn{3}{c}{K-FAC $e_F^{\star}$} \\
\cmidrule(lr){3-10}\cmidrule(l){11-13}
network & $n$ & \multicolumn{2}{c}{$\Fkfac$}& \multicolumn{2}{c}{$\Fcov$} & \multicolumn{2}{c}{$\Fcm$}& \multicolumn{2}{c}{$\Fxcov$} & $n$ & med. & range \\
\midrule
MLP C10 & 3 & 0.87 & 0.20 & 0.13 & 0.20 & --- & --- & --- & --- & 1 & 0.50 & 0.10 \\
CNN-GN C10 & 4 & 0.13 & 0.06 & 0.02 & 0.02 & 0.47 & 0.21 & 0.23 & 0.20 & 3 & 0.65 & 0.11$^\dagger$ \\
ResNet-20 C10 & 20 & 0.05 & 0.02 & 0.01 & 0.00 & 0.62 & 0.06 & 0.28 & 0.12 & 9 & 0.81 & 0.03 \\
ResNet-50 C10 & 6 & 0.03 & 0.07 & 0.02 & 0.04 & 0.16 & 0.22 & 0.51 & 0.32 & 0 & --- & --- \\
CCT-2/3$\times$2 C10 & 12 & 0.04 & 0.02 & 0.02 & 0.02 & 0.32 & 0.16 & 0.57 & 0.19 & 3 & 0.77 & 0.05 \\
ViT-Lite-6/4 C10 & 10 & 0.14 & 0.29 & 0.05 & 0.03 & 0.05 & 0.09 & 0.60 & 0.33 & 1 & 0.89 & 0.24$^\dagger$ \\
MLP C100 & 3 & 0.75 & 0.40 & 0.25 & 0.40 & --- & --- & --- & --- & 0 & --- & --- \\
CNN-GN C100 & 4 & 0.11 & 0.09 & 0.02 & 0.02 & 0.53 & 0.27 & 0.21 & 0.18 & 3 & 0.76 & 0.17 \\
ResNet-20 C100 & 20 & 0.05 & 0.01 & 0.01 & 0.00 & 0.64 & 0.07 & 0.25 & 0.08 & 9 & 0.81 & 0.04 \\
ResNet-50 C100 & 6 & 0.04 & 0.12 & 0.02 & 0.01 & 0.16 & 0.18 & 0.47 & 0.13 & 1 & 0.97 & 0.08 \\
CCT-2/3$\times$2 C100 & 12 & 0.03 & 0.03 & 0.04 & 0.02 & 0.21 & 0.11 & 0.67 & 0.12 & 3 & 0.97 & 0.06 \\
ViT-Lite-6/4 C100 & 10 & 0.04 & 0.03 & 0.08 & 0.22 & 0.03 & 0.06 & 0.72 & 0.34 & 0 & --- & --- \\
\bottomrule
\end{tabular}

  \caption{\textbf{The four terms per network, and how much the optimizer
  moves them.} End of training, true FIM, three seeds averaged per pair of
  network and optimizer; \emph{C10} is CIFAR-10 and \emph{C100} CIFAR-100.
  $n$ is the number of measured layers of the row. Each term is given twice:
  the median over the five optimizers of their per-optimizer median share
  $s_\ell^{(i)}$, then the range of those five medians. The last three
  columns do the same for K-FAC's held-out directional error $e_F^{\star}$
  on the blocks with $m/d_\ell\ge1$, counted by the second $n$. A dagger
  ($\dagger$) marks a range that clears the reading floor of
  \cref{app:protocol}: those are the only rows where the optimizer moves
  $e_F^{\star}$ by more than the measurement noise. A dash is a quantity
  that does not exist.}
  \label{tab:optimnets}
\end{table}

\begin{table}[h]
  \centering
  \footnotesize
\setlength{\tabcolsep}{4pt}%
\begin{tabular}{lc r rr rr rr rr @{\qquad} rrr}
\toprule
& & & \multicolumn{8}{c}{$s_\ell^{(i)}$: median over the five optimizers, and their range}& \multicolumn{3}{c}{K-FAC $e_F^{\star}$} \\
\cmidrule(lr){4-11}\cmidrule(l){12-14}
layer kind & nets & $n$ & \multicolumn{2}{c}{$\Fkfac$}& \multicolumn{2}{c}{$\Fcov$} & \multicolumn{2}{c}{$\Fcm$}& \multicolumn{2}{c}{$\Fxcov$} & $n$ & med. & range \\
\midrule
\emph{fully connected} & 2 & 4 & 0.82 & 0.25 & 0.18 & 0.25 & --- & --- & --- & --- & 0 & --- & --- \\
\emph{classifier head} & 12 & 12 & 0.55 & 0.04 & 0.45 & 0.04 & --- & --- & --- & --- & 8 & 0.70 & 0.03 \\
\emph{patch embedding} & 2 & 2 & 0.10 & 0.30 & 0.00 & 0.07 & 0.08 & 0.09 & 0.82 & 0.28 & 0 & --- & --- \\
\emph{sequence pooling} & 2 & 2 & 0.31 & 0.27 & 0.14 & 0.23 & $-$0.14 & 0.20 & 0.68 & 0.31 & 2 & 0.93 & 0.10$^\dagger$ \\
\emph{attention in} & 4 & 8 & 0.01 & 0.01 & 0.02 & 0.03 & 0.22 & 0.10 & 0.75 & 0.09 & 0 & --- & --- \\
\emph{attention out} & 4 & 8 & 0.07 & 0.05 & 0.04 & 0.03 & 0.21 & 0.19 & 0.48 & 0.28 & 0 & --- & --- \\
\emph{feed-forward in} & 4 & 8 & 0.02 & 0.03 & 0.06 & 0.03 & 0.12 & 0.10 & 0.69 & 0.12 & 0 & --- & --- \\
\emph{feed-forward out} & 4 & 8 & 0.04 & 0.05 & 0.03 & 0.03 & 0.15 & 0.09 & 0.60 & 0.42 & 0 & --- & --- \\
\emph{convolution} & 8 & 58 & 0.05 & 0.02 & 0.01 & 0.00 & 0.59 & 0.07 & 0.32 & 0.08 & 23 & 0.80 & 0.03 \\
\bottomrule
\end{tabular}

  \caption{\textbf{The same per kind of layer.} Same quantities, same
  reading rule and same dagger as \cref{tab:optimnets}, with the rows
  grouped by the nine functional kinds of \cref{tab:kinds} instead of by
  network and pooling both datasets: \emph{nets} counts the (network,
  dataset) pairs a row draws on and $n$ the measured layers in them.}
  \label{tab:optimkinds}
\end{table}

\begin{figure}[h]
  \centering
  \tikzset{
  opq kfac/.style={color=cFkfac, mark=*},
  opq cov/.style={color=cFcov, mark=square*},
  opq efs/.style={color=cInkB, mark=triangle*},
  opo a/.style={line width=0.7pt},
  opo m/.style={line width=0.6pt, densely dashed,
                mark options={fill=white, solid}},
}
\pgfplotsset{
  opStrip/.style={
    scale only axis, width=4.2cm, height=4.2cm,
    font=\scriptsize,
    xmin=1, xmax=7.1e4, log basis x=10,
    xtick={1,1e2,1e4}, xticklabels={$0$,$10^{2}$,$10^{4}$},
    axis line style={draw=cRule, line width=.6pt},
    tick align=outside, xtick style={draw=cRule}, ytick style={draw=cRule},
    every tick label/.append style={font=\scriptsize, color=cNote},
    axis x line*=bottom, axis y line*=left,
    enlarge x limits=false, clip=true,
    title style={font=\scriptsize, color=cInk, yshift=-2pt},
  },
}
\newcommand{\oppair}[2]{%
  \addplot[opq #2, opo a, mark size=1.1pt, mark repeat=5, mark phase=2]
    table[x=x, y=#2_a, col sep=comma] {data/optim_head_#1.csv};
  \addplot[opq #2, opo m, mark size=1.1pt, mark repeat=5, mark phase=4]
    table[x=x, y=#2_m, col sep=comma] {data/optim_head_#1.csv};}
\newcommand{\opstrip}[1]{%
  \addplot[cRule, line width=0.3pt, forget plot]
    coordinates {(1,0) (7.1e4,0)};
  \oppair{#1}{kfac}\oppair{#1}{cov}\oppair{#1}{efs}}
\newcommand{\oprule}{%
  \draw[cInkB, line width=0.45pt, densely dotted]
    (axis cs:1406,\pgfkeysvalueof{/pgfplots/ymin})
    -- (axis cs:1406,\pgfkeysvalueof{/pgfplots/ymax});}

\input{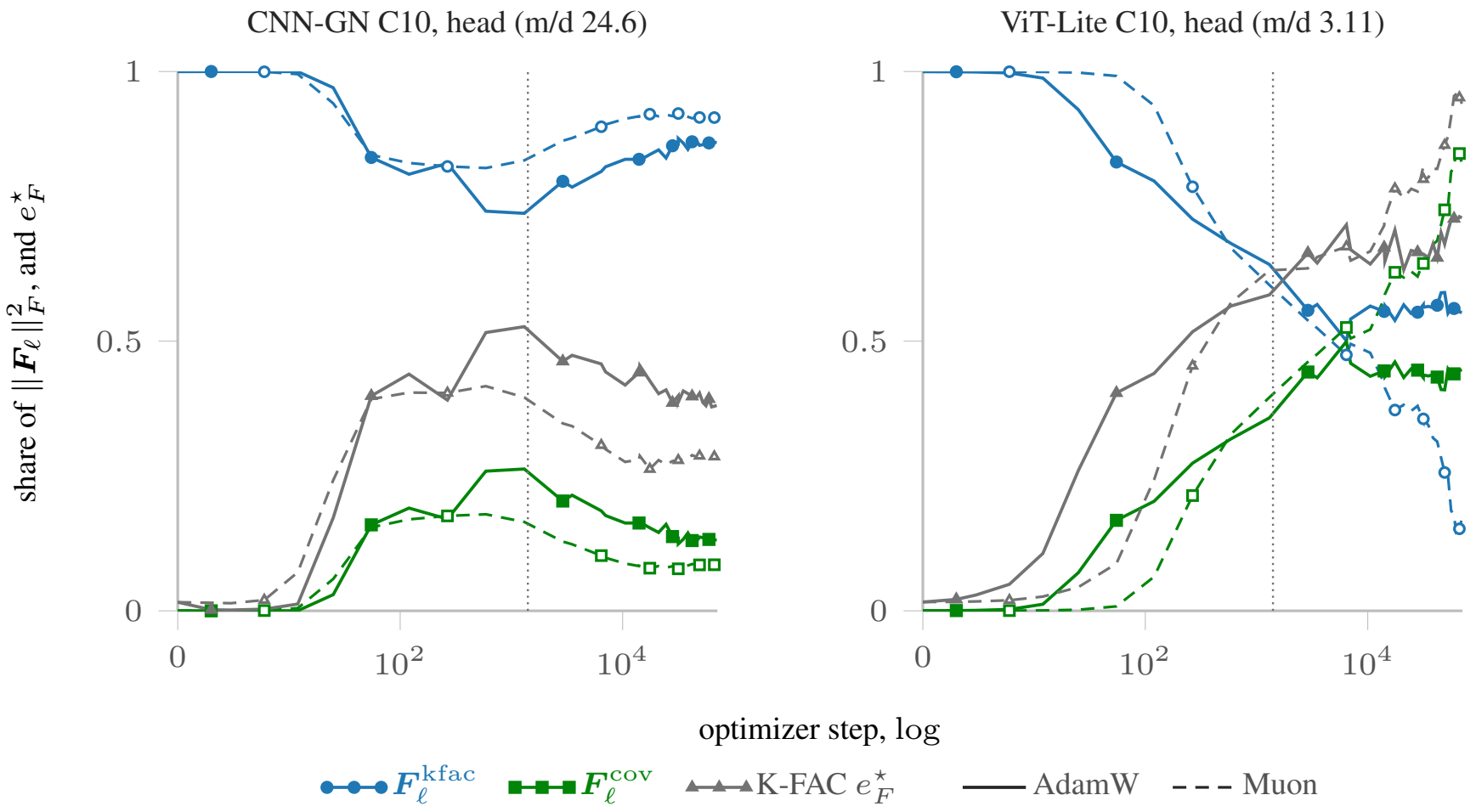}

\begin{tikzpicture}
\begin{groupplot}[
  group style={group size=2 by 1, horizontal sep=1.6cm},
  opStrip,
  xmode=log,
]
\nextgroupplot[\opPanelcnnhead] \opstrip{cnnhead}\oprule
\nextgroupplot[\opPanelvithead] \opstrip{vithead}\oprule
\end{groupplot}

\node[font=\scriptsize, anchor=north] at
  ($(group c1r1.south east)!0.5!(group c2r1.south west)+(0pt,-20pt)$)
  {optimizer step, $\log$};
\node[font=\scriptsize, rotate=90, anchor=south] at
  ($(group c1r1.south west)!0.5!(group c1r1.north west)+(-26pt,0pt)$)
  {share of $\lVert\Fish_\ell\rVert_F^2$, and $e_F^{\star}$};

\node[anchor=north, font=\scriptsize, color=cNote, inner sep=0pt] at
  ($(group c1r1.south east)!0.5!(group c2r1.south west)+(0pt,-34pt)$)
  {\tikz[baseline=-.5ex]{\draw[opq kfac, opo a, mark size=1.1pt]
     plot coordinates {(0,0) (6pt,0) (12pt,0)};}\,$\Fkfac$\quad
   \tikz[baseline=-.5ex]{\draw[opq cov, opo a, mark size=1.1pt]
     plot coordinates {(0,0) (6pt,0) (12pt,0)};}\,$\Fcov$\quad
   \tikz[baseline=-.5ex]{\draw[opq efs, opo a, mark size=1.1pt]
     plot coordinates {(0,0) (6pt,0) (12pt,0)};}\,K-FAC $e_F^{\star}$\qquad
   \tikz[baseline=-.5ex]{\draw[cInk, opo a] (0,0) -- (14pt,0);}\,AdamW\quad
   \tikz[baseline=-.5ex]{\draw[cInk, opo m] (0,0) -- (14pt,0);}\,Muon};
\path ([shift={(-3pt,-10pt)}]current bounding box.south west)
      ([shift={(3pt,3pt)}]current bounding box.north east);
\end{tikzpicture}
  \caption{\textbf{Fisher shares under AdamW and Muon in two classifier
  heads.} Solid lines show AdamW and dashed lines show Muon. Both panels
  also show held-out K-FAC error.}
  \label{fig:optimheads}
\end{figure}

\begin{figure}[h]
  \centering
  \input{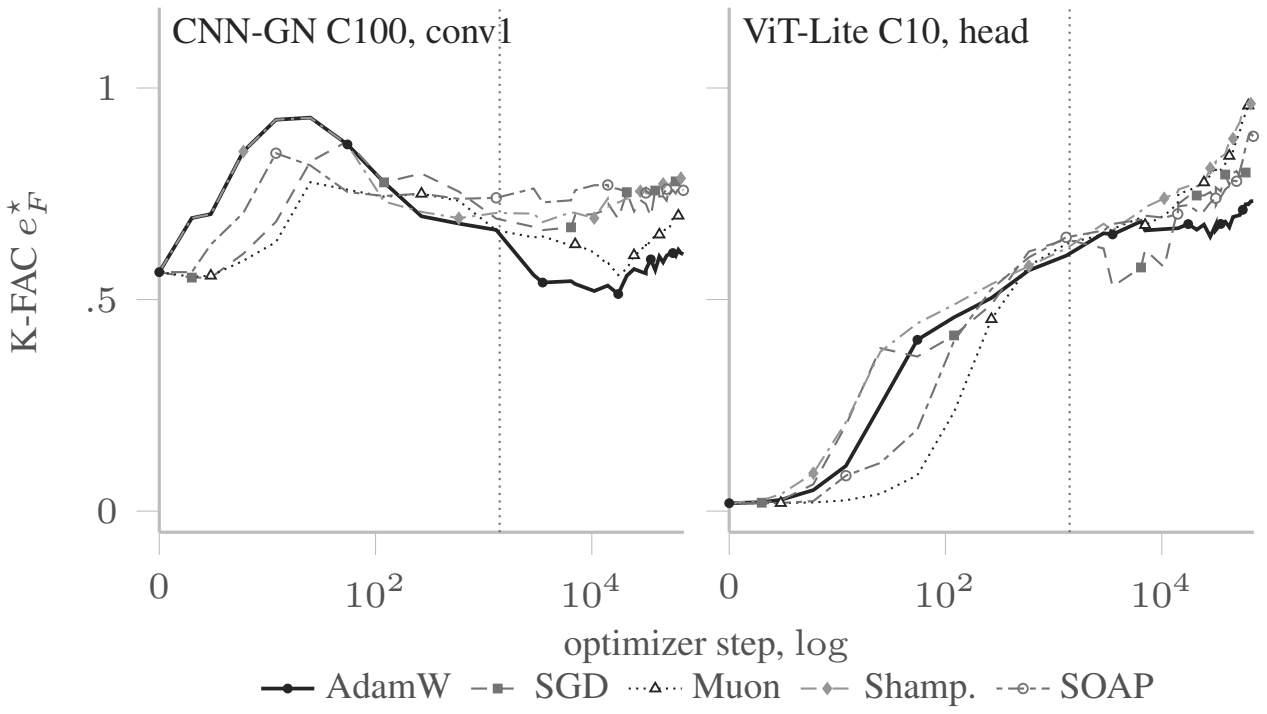}
  \caption{\textbf{K-FAC error in the CNN-GN first convolution and ViT-Lite
  head.} Curves show held-out error after rescaling on CIFAR-100 and
  CIFAR-10, respectively. Vertical dotted lines mark epoch~4.}
  \label{fig:optimcorrterms}
\end{figure}

\begin{figure}[h]
  \centering
%
\input{figures/optim_corr_defs}

\begin{tikzpicture}
  \let\opcellboth\opcell
  \renewcommand{\opcell}[5]{\ifnum#1>#2\relax\else\opcellboth{#1}{#2}{#3}{#4}{#5}\fi}
  \opCorrB
  \node[anchor=north, font=\scriptsize, color=cNote, align=center, inner sep=0pt]
    at (2.5*\opcw, -5*\opch-0.14cm)
    {each cell: Spearman $\rho$ over the blocks with $m/d_\ell\ge1$,\\
     and their median $|\text{difference}|$ below it};
\end{tikzpicture}
  \caption{\textbf{K-FAC error across optimizers.} Each cell gives the
  Spearman correlation and median absolute difference in held-out error
  after rescaling, across 33 blocks with $m/d_\ell\ge1$ at the final
  checkpoint.}
  \label{fig:optimcorr}
\end{figure}

\Cref{tab:truefisherfull,tab:truefisherfullc} give both Fisher sources on
every network and optimizer. They carry two error columns, which read
differently. The scale-free one,
$e_F^{\star}=\sqrt{1-\cos^2(\Fkfac,\Fish_\ell)}\in[0,1]$
(\cref{fig:kfacgap}a), asks only whether K-FAC points the right way;
$e_F:=\normF{\Fish_\ell-\Fkfac}/\normF{\Fish_\ell}$ keeps the scale
mismatch of \cref{fig:kfacgap}b and is not bounded above. Every claim of the
paper is made on $e_F^{\star}$. That is why two $e_F$ entries sit far past
$1$ --- $49.44$ on CIFAR-10 and $2.38$ on CIFAR-100, both ResNet-50 under
SGD. They are the scale term on the network whose blocks are the least
completely probed of the campaign and whose two probe halves disagree the
most, not a change of direction: the $e_F^{\star}$ beside each of them is
$0.98$ to $0.99$. The \emph{noise} column counts the $4n$ (layer, term)
comparisons of a row ($2n$ where the cross-position terms do not exist) whose
$\lvert\text{emp.}-\text{true}\rvert$ clears the floor
$2\max(\text{half gap of either source},0.05)$.

\begin{table}[h]
  \centering
  \scriptsize
\setlength{\tabcolsep}{3pt}%
\begin{tabular}{ll r rr rr rr rr rr rr r}
\toprule
& & & \multicolumn{2}{c}{$\Fkfac$} & \multicolumn{2}{c}{$\Fcov$}& \multicolumn{2}{c}{$\Fcm$} & \multicolumn{2}{c}{$\Fxcov$}& \multicolumn{2}{c}{$e_F^{\star}$ K-FAC}& \multicolumn{2}{c}{$e_F$ K-FAC} & \\
\cmidrule(lr){4-5}\cmidrule(lr){6-7}\cmidrule(lr){8-9}\cmidrule(lr){10-11}\cmidrule(lr){12-13}\cmidrule(lr){14-15}
network & optimizer & $n$ & true & emp. & true & emp.& true & emp. & true & emp. & true & emp. & true & emp.& noise \\
\midrule
MLP & AdamW & 3 & 0.90 & 0.90 & 0.10 & 0.10 & --- & --- & --- & --- & 0.50 & 0.40 & 0.56 & 0.50 & 0/6 \\
 & SGD & 3 & 0.71 & 0.72 & 0.29 & 0.28 & --- & --- & --- & --- & 0.59 & 0.57 & 0.66 & 0.58 & 2/6 \\
 & Muon & 3 & 0.87 & 0.87 & 0.13 & 0.13 & --- & --- & --- & --- & 0.49 & 0.44 & 0.49 & 0.48 & 0/6 \\
 & Shampoo & 3 & 0.82 & 0.83 & 0.18 & 0.17 & --- & --- & --- & --- & 0.50 & 0.46 & 0.51 & 0.49 & 2/6 \\
 & SOAP & 3 & 0.91 & 0.94 & 0.09 & 0.06 & --- & --- & --- & --- & 0.50 & 0.45 & 0.50 & 0.49 & 0/6 \\
\midrule
CNN-GN & AdamW & 4 & 0.13 & 0.13 & 0.02 & 0.02 & 0.47 & 0.48 & 0.26 & 0.25 & 0.70 & 0.70 & 0.88 & 0.88 & 0/16 \\
 & SGD & 4 & 0.17 & 0.17 & 0.03 & 0.03 & 0.40 & 0.41 & 0.32 & 0.31 & 0.76 & 0.75 & 0.85 & 0.85 & 0/16 \\
 & Muon & 4 & 0.10 & 0.10 & 0.00 & 0.00 & 0.61 & 0.60 & 0.11 & 0.11 & 0.68 & 0.68 & 0.91 & 0.91 & 0/16 \\
 & Shampoo & 4 & 0.15 & 0.15 & 0.02 & 0.02 & 0.46 & 0.46 & 0.23 & 0.22 & 0.74 & 0.74 & 0.87 & 0.87 & 0/16 \\
 & SOAP & 4 & 0.12 & 0.12 & 0.01 & 0.01 & 0.48 & 0.49 & 0.20 & 0.19 & 0.76 & 0.76 & 0.89 & 0.89 & 0/16 \\
\midrule
ResNet-20 & AdamW & 20 & 0.05 & 0.05 & 0.01 & 0.01 & 0.65 & 0.65 & 0.21 & 0.23 & 0.82 & 0.83 & 0.97 & 0.97 & 0/80 \\
 & SGD & 20 & 0.05 & 0.04 & 0.01 & 0.01 & 0.60 & 0.57 & 0.27 & 0.30 & 0.84 & 0.86 & 0.97 & 0.97 & 0/80 \\
 & Muon & 20 & 0.05 & 0.05 & 0.01 & 0.01 & 0.59 & 0.59 & 0.33 & 0.34 & 0.83 & 0.84 & 0.96 & 0.96 & 0/80 \\
 & Shampoo & 20 & 0.04 & 0.04 & 0.01 & 0.01 & 0.65 & 0.64 & 0.28 & 0.29 & 0.83 & 0.84 & 0.96 & 0.96 & 0/80 \\
 & SOAP & 20 & 0.03 & 0.03 & 0.01 & 0.01 & 0.62 & 0.59 & 0.31 & 0.35 & 0.84 & 0.87 & 0.97 & 0.97 & 0/80 \\
\midrule
ResNet-50 & AdamW & 6 & 0.08 & 0.04 & 0.02 & 0.02 & 0.16 & 0.11 & 0.40 & 0.56 & 0.98 & 0.99 & 0.99 & 1.07 & 2/24 \\
 & SGD & 6 & 0.06 & 0.04 & 0.05 & 0.05 & 0.18 & 0.15 & 0.51 & 0.61 & 0.98 & 0.99 & 1.06 & 49.44 & 0/24 \\
 & Muon & 6 & 0.02 & 0.01 & 0.01 & 0.02 & 0.16 & 0.13 & 0.62 & 0.63 & 0.99 & 0.99 & 1.04 & 1.01 & 0/24 \\
 & Shampoo & 6 & 0.01 & 0.01 & 0.04 & 0.02 & 0.13 & 0.12 & 0.72 & 0.74 & 0.99 & 0.99 & 1.00 & 1.05 & 0/24 \\
 & SOAP & 6 & 0.03 & 0.02 & 0.02 & 0.02 & 0.35 & 0.25 & 0.45 & 0.61 & 0.95 & 0.99 & 1.01 & 1.03 & 2/24 \\
\midrule
CCT-2/3$\times$2 & AdamW & 12 & 0.04 & 0.04 & 0.02 & 0.02 & 0.32 & 0.34 & 0.58 & 0.54 & 0.95 & 0.94 & 0.98 & 0.98 & 0/48 \\
 & SGD & 12 & 0.06 & 0.06 & 0.02 & 0.02 & 0.25 & 0.30 & 0.57 & 0.52 & 0.95 & 0.94 & 0.97 & 0.97 & 0/48 \\
 & Muon & 12 & 0.04 & 0.04 & 0.04 & 0.04 & 0.24 & 0.25 & 0.65 & 0.65 & 0.94 & 0.94 & 0.98 & 0.98 & 0/48 \\
 & Shampoo & 12 & 0.04 & 0.04 & 0.02 & 0.02 & 0.37 & 0.39 & 0.51 & 0.50 & 0.89 & 0.89 & 0.97 & 0.97 & 0/48 \\
 & SOAP & 12 & 0.05 & 0.05 & 0.03 & 0.03 & 0.40 & 0.41 & 0.46 & 0.45 & 0.93 & 0.93 & 0.98 & 0.97 & 0/48 \\
\midrule
ViT-Lite-6/4 & AdamW & 10 & 0.14 & 0.16 & 0.05 & 0.06 & 0.09 & 0.09 & 0.42 & 0.38 & 0.93 & 0.92 & 0.96 & 0.96 & 0/40 \\
 & SGD & 10 & 0.34 & 0.45 & 0.05 & 0.04 & 0.01 & 0.01 & 0.60 & 0.50 & 0.89 & 0.86 & 0.93 & 0.92 & 2/40 \\
 & Muon & 10 & 0.05 & 0.03 & 0.03 & 0.04 & 0.05 & 0.03 & 0.75 & 0.79 & 0.99 & 0.99 & 1.06 & 1.02 & 0/40 \\
 & Shampoo & 10 & 0.05 & 0.04 & 0.05 & 0.19 & 0.02 & 0.01 & 0.67 & 0.66 & 0.99 & 0.99 & 1.05 & 1.08 & 0/40 \\
 & SOAP & 10 & 0.15 & 0.07 & 0.02 & 0.03 & 0.09 & 0.06 & 0.55 & 0.61 & 0.93 & 0.96 & 0.98 & 0.99 & 2/40 \\
\bottomrule
\end{tabular}

  \caption{\textbf{The four terms and K-FAC's error, both Fisher sources,
  every optimizer: CIFAR-10.} The true FIM (\cref{def:fim}) and the
  empirical FIM (\cref{def:empfim}) read at the same checkpoint of the same
  run; $n$ is the number of measured layers and every entry is a median over
  them. \emph{Terms:} the shares $s_\ell^{(i)}$ of \cref{def:shares}, a dash
  marking a term that is zero by \cref{thm:kfac3terms}. \emph{Errors:} K-FAC
  \emph{expand}'s held-out Frobenius error, scale-free ($e_F^{\star}$) and
  with the scale mismatch kept ($e_F$). \emph{noise:} how many of the row's
  (layer, term) comparisons separate the two Fisher sources by more than the
  measurement noise of either. End of training.}
  \label{tab:truefisherfull}
\end{table}

\begin{table}[h]
  \centering
  \scriptsize
\setlength{\tabcolsep}{3pt}%
\begin{tabular}{ll r rr rr rr rr rr rr r}
\toprule
& & & \multicolumn{2}{c}{$\Fkfac$} & \multicolumn{2}{c}{$\Fcov$}& \multicolumn{2}{c}{$\Fcm$} & \multicolumn{2}{c}{$\Fxcov$}& \multicolumn{2}{c}{$e_F^{\star}$ K-FAC}& \multicolumn{2}{c}{$e_F$ K-FAC} & \\
\cmidrule(lr){4-5}\cmidrule(lr){6-7}\cmidrule(lr){8-9}\cmidrule(lr){10-11}\cmidrule(lr){12-13}\cmidrule(lr){14-15}
network & optimizer & $n$ & true & emp. & true & emp.& true & emp. & true & emp. & true & emp. & true & emp.& noise \\
\midrule
MLP & AdamW & 3 & 0.80 & 0.93 & 0.20 & 0.07 & --- & --- & --- & --- & 0.74 & 0.35 & 0.79 & 0.52 & 6/6 \\
 & SGD & 3 & 0.43 & 0.68 & 0.57 & 0.32 & --- & --- & --- & --- & 0.82 & 0.60 & 0.85 & 0.61 & 6/6 \\
 & Muon & 3 & 0.75 & 0.90 & 0.25 & 0.10 & --- & --- & --- & --- & 0.76 & 0.39 & 0.77 & 0.54 & 6/6 \\
 & Shampoo & 3 & 0.67 & 0.85 & 0.33 & 0.15 & --- & --- & --- & --- & 0.77 & 0.45 & 0.78 & 0.62 & 6/6 \\
 & SOAP & 3 & 0.84 & 0.94 & 0.16 & 0.06 & --- & --- & --- & --- & 0.70 & 0.31 & 0.75 & 0.46 & 2/6 \\
\midrule
CNN-GN & AdamW & 4 & 0.11 & 0.10 & 0.02 & 0.02 & 0.53 & 0.53 & 0.23 & 0.20 & 0.68 & 0.66 & 0.90 & 0.91 & 0/16 \\
 & SGD & 4 & 0.15 & 0.15 & 0.03 & 0.03 & 0.44 & 0.46 & 0.27 & 0.24 & 0.77 & 0.75 & 0.88 & 0.88 & 0/16 \\
 & Muon & 4 & 0.07 & 0.07 & 0.00 & 0.00 & 0.66 & 0.68 & 0.09 & 0.08 & 0.65 & 0.64 & 0.93 & 0.93 & 0/16 \\
 & Shampoo & 4 & 0.15 & 0.14 & 0.02 & 0.02 & 0.49 & 0.52 & 0.21 & 0.18 & 0.75 & 0.73 & 0.88 & 0.89 & 0/16 \\
 & SOAP & 4 & 0.08 & 0.07 & 0.01 & 0.01 & 0.71 & 0.72 & 0.15 & 0.14 & 0.71 & 0.70 & 0.93 & 0.93 & 0/16 \\
\midrule
ResNet-20 & AdamW & 20 & 0.05 & 0.06 & 0.01 & 0.01 & 0.64 & 0.75 & 0.22 & 0.16 & 0.83 & 0.69 & 0.97 & 0.95 & 16/80 \\
 & SGD & 20 & 0.05 & 0.07 & 0.01 & 0.01 & 0.62 & 0.73 & 0.24 & 0.18 & 0.81 & 0.72 & 0.97 & 0.95 & 16/80 \\
 & Muon & 20 & 0.04 & 0.06 & 0.01 & 0.01 & 0.65 & 0.73 & 0.25 & 0.18 & 0.82 & 0.70 & 0.97 & 0.95 & 14/80 \\
 & Shampoo & 20 & 0.05 & 0.07 & 0.01 & 0.01 & 0.59 & 0.72 & 0.30 & 0.17 & 0.83 & 0.72 & 0.96 & 0.93 & 19/80 \\
 & SOAP & 20 & 0.04 & 0.05 & 0.01 & 0.01 & 0.66 & 0.75 & 0.26 & 0.14 & 0.82 & 0.69 & 0.97 & 0.95 & 14/80 \\
\midrule
ResNet-50 & AdamW & 6 & 0.14 & 0.06 & 0.02 & 0.02 & 0.14 & 0.12 & 0.39 & 0.62 & 0.98 & 0.99 & 1.12 & 1.84 & 2/24 \\
 & SGD & 6 & 0.12 & 0.10 & 0.02 & 0.02 & 0.11 & 0.10 & 0.40 & 0.50 & 0.99 & 0.99 & 1.04 & 2.38 & 0/24 \\
 & Muon & 6 & 0.03 & 0.02 & 0.02 & 0.01 & 0.27 & 0.26 & 0.47 & 0.53 & 0.96 & 0.97 & 0.99 & 1.00 & 2/24 \\
 & Shampoo & 6 & 0.04 & 0.01 & 0.02 & 0.01 & 0.16 & 0.12 & 0.50 & 0.72 & 0.97 & 1.00 & 1.00 & 1.08 & 1/24 \\
 & SOAP & 6 & 0.02 & 0.02 & 0.02 & 0.01 & 0.28 & 0.27 & 0.53 & 0.56 & 0.99 & 0.99 & 1.02 & 1.12 & 0/24 \\
\midrule
CCT-2/3$\times$2 & AdamW & 12 & 0.03 & 0.07 & 0.04 & 0.02 & 0.18 & 0.42 & 0.72 & 0.39 & 0.97 & 0.88 & 0.99 & 0.96 & 21/48 \\
 & SGD & 12 & 0.06 & 0.09 & 0.04 & 0.02 & 0.17 & 0.43 & 0.67 & 0.37 & 0.97 & 0.91 & 0.99 & 0.96 & 24/48 \\
 & Muon & 12 & 0.03 & 0.06 & 0.03 & 0.02 & 0.28 & 0.56 & 0.60 & 0.34 & 0.97 & 0.90 & 0.98 & 0.96 & 17/48 \\
 & Shampoo & 12 & 0.03 & 0.06 & 0.04 & 0.03 & 0.21 & 0.48 & 0.71 & 0.43 & 0.98 & 0.92 & 0.99 & 0.97 & 21/48 \\
 & SOAP & 12 & 0.04 & 0.07 & 0.04 & 0.03 & 0.24 & 0.49 & 0.62 & 0.35 & 0.97 & 0.92 & 0.99 & 0.97 & 17/48 \\
\midrule
ViT-Lite-6/4 & AdamW & 10 & 0.05 & 0.14 & 0.25 & 0.18 & 0.03 & 0.04 & 0.40 & 0.22 & 1.00 & 0.96 & 1.00 & 0.98 & 13/40 \\
 & SGD & 10 & 0.05 & 0.15 & 0.12 & 0.09 & 0.01 & 0.02 & 0.73 & 0.55 & 0.99 & 0.93 & 1.03 & 0.97 & 12/40 \\
 & Muon & 10 & 0.03 & 0.03 & 0.03 & 0.03 & 0.06 & 0.06 & 0.74 & 0.69 & 0.99 & 0.98 & 1.00 & 0.99 & 0/40 \\
 & Shampoo & 10 & 0.02 & 0.01 & 0.08 & 0.07 & 0.01 & 0.01 & 0.72 & 0.77 & 1.00 & 1.00 & 1.23 & 1.01 & 0/40 \\
 & SOAP & 10 & 0.04 & 0.03 & 0.02 & 0.02 & 0.07 & 0.10 & 0.70 & 0.73 & 1.00 & 1.00 & 3.57 & 1.00 & 0/40 \\
\bottomrule
\end{tabular}

  \caption{\textbf{On CIFAR-100 the two Fisher sources genuinely disagree,
  and the claim the paper rests on survives.} Columns, errors and reading
  floor as in \cref{tab:truefisherfull}. The \emph{noise} counts are much
  larger here than on CIFAR-10, where the two sources disagree almost
  nowhere: with $100$ classes the one-hot label is a poorer stand-in for the
  model's predictive distribution, so this is a real gap between the two
  curvatures and not a looser measurement. It is large enough to move which
  term is the largest --- on CCT the true FIM puts the mass in $\Fxcov$ and
  the empirical FIM in $\Fcm$ --- yet under either source $\sFkfac$ stays at
  or below $0.09$ on CCT while the two cross-position terms together hold at
  least $0.80$ of the block.}
  \label{tab:truefisherfullc}
\end{table}

\subsection{Step quality on the blocks the probe budget resolves}
\label{app:stepcoverage}

\def\dscNTany{97}
\def\dscEtaTany{0.39}
\def\dscOverTany{41}
\def\dscWorseTany{98}
\def\dscNTqtr{63}
\def\dscEtaTqtr{0.38}
\def\dscOverTqtr{27}
\def\dscWorseTqtr{97}
\def\dscNThalf{56}
\def\dscEtaThalf{0.37}
\def\dscOverThalf{21}
\def\dscWorseThalf{96}
\def\dscNTone{30}
\def\dscEtaTone{0.39}
\def\dscOverTone{10}
\def\dscWorseTone{93}
\def\dscEtaSweepLo{0.24}
\def\dscEtaSweepHi{0.52}
\def\dscWorseSweepLo{63}
\def\dscWorseSweepHi{96}
\def\dscN{33}
\def\dscNboth{30}
\def\dscNTen{17}
\def\dscEtaTen{0.44}
\def\dscOverTen{7.0}
\def\dscWorseTen{88}
\def\dscNHundred{13}
\def\dscEtaHundred{0.35}
\def\dscOverHundred{11}
\def\dscWorseHundred{100}
\def\dscGapMed{0.021}
\def\dscGapHi{0.041}
\def\dscTenAll{55}
\def\dscTenCut{38}
\def\dscSpearFull{0.21}
\def\dscSpearNFull{97}
\def\dscRedNFull{82}
\def\dscRedBetterFull{38}
\def\dscRedExpFull{0.39}
\def\dscRedRedFull{0.40}
\def\dscSpearRestr{0.87}
\def\dscSpearNRestr{30}
\def\dscRedNRestr{23}
\def\dscRedBetterRestr{17}
\def\dscRedExpRestr{0.35}
\def\dscRedRedRestr{0.43}

The step quantities of \cref{sec:expstep} are not read the way the
Frobenius shares are. A share is a ratio of inner products with
$\Fish_\ell$ on both sides, so it needs only the projections of the block.
Each step quantity divides by $\Fish_{\ell,\lambda}$, so it needs the block
itself. The reading floor of \cref{app:protocol} does not cover that
difference: it compares two draws of the same size and therefore cannot see
an error both halves make together.

The paper already applies a second, stricter rule wherever a quantity needs
the whole block. \Cref{tab:optimnets} and \cref{fig:optimcorr} restrict
K-FAC's absolute Frobenius error to the blocks whose probe-to-dimension ratio
reaches one, an error read at a lower ratio being pulled toward $1$, and the inverse result of \cref{sec:expstep} is read on exactly
that population of $\dscN$ blocks. This subsection applies the same rule to
the step and carries the values behind the three readings \cref{sec:expstep}
states in words.
On CIFAR-10 the rule is not a detail: $\dscTenCut$ of the $\dscTenAll$
measured layers sit below $m/d_\ell=1$.

\Cref{tab:stepcoverage} raises the threshold in four steps, with the half-gap
floor applied on every row, so the only thing a row changes is the coverage
condition. Two of the table's three readings do not move. The median $\eta^\star$ is
$\dscEtaTany$ over all $\dscNTany$ layers and $\dscEtaTone$ over the
$\dscNTone$ resolved blocks, and the share of blocks whose raw step raises
the local model falls only from $\dscWorseTany$\% to $\dscWorseTone$\%. The
third moves by a factor of four: the median overshoot $1/c^\star$ goes from
$\dscOverTany$ to $\dscOverTone$, and it falls at every threshold in between
($\dscOverTany$, $\dscOverTqtr$, $\dscOverThalf$, $\dscOverTone$). A monotone
drift with coverage is what an estimation bias looks like and not what a
different layer population looks like: a noisy $\Fish_{\ell,\lambda}$ in the
denominator makes the step look longer than it is. So the claim about the
step's \emph{direction} survives the restriction unchanged, and the number
that reports its \emph{length} does not. \Cref{sec:expstep} therefore says only that
the raw step is less oversized on the resolved blocks, without quoting either
value; only the resolved one reaches the abstract.

\Cref{tab:steprestricted} repeats the damping sweep on the same blocks. The
picture of \cref{sec:expstep} holds throughout: $\eta^\star$ stays between
$\dscEtaSweepLo$ and $\dscEtaSweepHi$, the raw step still raises the local
model on most blocks at every damping, and the overshoot is again the only
column damping repairs. Two differences from the unrestricted sweep are
worth stating. $\eta^\star$ varies more with the damping here than it does
pooled, and at $\alpha_\lambda=10$ the fraction of blocks where the raw step
is worse than standing still drops to $\dscWorseSweepLo$\%, which is lower
than any value the pooled sweep reaches.

Two paired comparisons change sign on the restricted set, and we state both
rather than report whichever is more convenient. \Cref{sec:expstep} quotes
neither, and says of the second only that \emph{reduce} wins more often once
the restriction is applied.
Spearman$(s_\ell^{\mathrm{kfac}},\eta^\star)$ is $\dscSpearFull$ over
$\dscSpearNFull$ layers and $\dscSpearRestr$ over $\dscSpearNRestr$ resolved
ones, and K-FAC \emph{reduce} beats \emph{expand} on $\eta^\star$ in
$\dscRedBetterFull$ of $\dscRedNFull$ weight-sharing layers pooled against
$\dscRedBetterRestr$ of $\dscRedNRestr$ resolved ones (median $\eta^\star$
$\dscRedRedRestr$ against $\dscRedExpRestr$). Neither reversal is a result.
The resolved blocks are convolutions, classifier heads and two
sequence-pooling layers, with no attention and no feed-forward projection, so
this sample cannot settle a question about the layers it leaves out, and
$\dscSpearNRestr$ observations drawn mostly from one network's first stage
are not a correlation estimate we would quote on their own. What the two
readings establish is that both comparisons depend on the probe budget,
weaker than either statement taken alone.

None of this is a convergence proof, and $m/d_\ell\ge1$ does not become one
by being applied. It remains the budget ratio of \cref{app:protocol}: the
probe count reaches the block's dimension, nothing more. The
control that would settle the question is a sweep of the step quantities
\emph{with} the budget, as in \cref{fig:suppbudget}, and the
campaign does not carry it: the reduced budgets are written for the shares,
the Gram entries and the two block errors only, not for any \texttt{step} or
\texttt{inv} quantity. Until that is measured, the monotone drift of
\cref{tab:stepcoverage} is evidence that $1/c^\star$ is budget-limited,
and the agreement of $\eta^\star$ across all four thresholds is evidence
that it is not. On the resolved blocks the half gap of $\eta^\star$ has
median $\dscGapMed$ and upper quartile $\dscGapHi$.

\begin{table}[h]
  \centering
  \footnotesize
\setlength{\tabcolsep}{3pt}%
\begin{tabular}{l r rrr rrr r}
\toprule
 & & \multicolumn{3}{c}{$\eta^\star$} & \multicolumn{3}{c}{$1/c^\star$} & \\
\cmidrule(lr){3-5}\cmidrule(lr){6-8}
$m/d_\ell\ge$ & $n$ & $q_{25}$ & med & $q_{75}$ & $q_{25}$ & med & $q_{75}$ & $1-\eta>1$ \\
\midrule
any & 97 & 0.33 & 0.39 & 0.53 & 14 & 41 & 100 & 98\% \\
$0.25$ & 63 & 0.31 & 0.38 & 0.47 & 10 & 27 & 50 & 97\% \\
$0.5$ & 56 & 0.31 & 0.37 & 0.47 & 8.2 & 21 & 42 & 96\% \\
$1$ & 30 & 0.31 & 0.39 & 0.61 & 2.8 & 10 & 18 & 93\% \\
\bottomrule
\end{tabular}

  \caption{\textbf{Raising the coverage threshold leaves $\eta^\star$ where
  it was and divides the overshoot by four.} Rows restrict to the blocks
  whose probe-to-dimension ratio $m/d_\ell$ reaches the stated value, and
  every row also applies the half-gap floor of $0.10$ on $\eta^\star$, so
  coverage is the only thing a row changes. $n$ counts the blocks of the row
  and the quartiles are the lower and upper halves' medians. $\eta^\star$ is
  the fraction of the ideal decrease the step keeps once a learning rate sets
  its length (\cref{eq:eta_star}), $1/c^\star$ how many times too long the
  raw step is (\cref{rem:score}), and the last column the fraction of blocks
  whose raw step raises the local quadratic model. End of training, true FIM,
  AdamW, K-FAC \emph{expand}, held-out probes, three seeds averaged, at the
  reference damping; CIFAR-10 and CIFAR-100 pooled.}
  \label{tab:stepcoverage}
\end{table}

\begin{table}[h]
  \centering
  \footnotesize
\setlength{\tabcolsep}{3pt}%
\begin{tabular}{l rr r r}
\toprule
$\alpha_\lambda$ & $n$ & $\eta^\star$ & $1/c^\star$ & $1-\eta>1$ \\
\midrule
$10^{-4}$ & 25 & 0.24 & 26 & 96\% \\
$10^{-3}$ & 24 & 0.25 & 25 & 96\% \\
$10^{-2}$ & 26 & 0.29 & 23 & 96\% \\
$10^{-1}$ & 27 & 0.33 & 17 & 96\% \\
$10^{0}$ & 30 & 0.39 & 10 & 93\% \\
$10^{1}$ & 27 & 0.52 & 6.1 & 63\% \\
\bottomrule
\end{tabular}

  \caption{\textbf{The damping sweep on the resolved blocks.} The same three
  readings and the same reading rules as \cref{tab:stepcoverage}, restricted
  throughout to $m/d_\ell\ge1$ and swept over the damping instead of the
  threshold. $n$ varies with $\alpha_\lambda$ because the half-gap floor
  removes a different block at each decade. Rows are the damping and not the
  network: a per-network median here would rest on one to six blocks.}
  \label{tab:steprestricted}
\end{table}

\subsection{Quantities measured but not read above}
\label{app:suppd}

\def\dpiKfacLo{1.49}
\def\dpiKfacHi{0.11}
\def\dpiCovLo{-0.17}
\def\dpiCovHi{0.01}
\def\dpiXcovLo{-0.27}
\def\dpiXcovHi{0.34}
\def\dpiXmLo{0.27}
\def\dpiXmHi{0.15}
\def\dpiLamHi{0.27}
\def\dpiOverLo{64}
\def\dpiOverHi{5}
\def\dpiRhoEtaLo{-0.12}
\def\dpiRhoEtaOne{0.47}
\def\dpiRhoEtaHi{0.63}
\def\dpiRhoPiLo{0.57}
\def\dpiRhoPiHi{0.87}
\def\dpiEtaOne{0.41}
\def\dpiN{47}
\def\dpiNall{55}
\def\dpiNetaLo{52}
\def\dpiNetaHi{54}

\def\dgramNone{8}
\def\dgramNconv{30}
\def\dgramNtok{17}
\def\dgramConvXmXcov{0.039}
\def\dgramTokXmXcov{-0.104}
\def\dgramTokRhoXcov{0.703}
\def\dgramTokRhoXcovLin{0.84}
\def\dgramTokSXcov{0.56}
\def\dgramConvRhoXm{0.589}
\def\dgramOneKfacCov{-0.078}
\def\dgramOneRhoKfac{0.738}
\def\dgramSumOne{1.02}
\def\dgramSumConv{1.02}
\def\dgramSumTok{0.98}
\def\dgramClosure{6\cdot10^{-15}}

\def\dbiN{204}
\def\dbiNlayer{55}
\def\dbiGap{0.008}
\def\dbiMedAll{0.020}
\def\dbiP90All{0.127}
\def\dbiMedKfac{0.011}
\def\dbiP90Kfac{0.120}
\def\dbiUpKfac{100}
\def\dbiMedCov{0.003}
\def\dbiP90Cov{0.039}
\def\dbiUpCov{36}
\def\dbiMedXm{0.043}
\def\dbiP90Xm{0.165}
\def\dbiUpXm{85}
\def\dbiMedXcov{0.055}
\def\dbiP90Xcov{0.275}
\def\dbiUpXcov{0}
\def\dbiKfacPlugLo{0.04}
\def\dbiKfacPlugHi{0.14}
\def\dbiKfacUnbLo{0.05}
\def\dbiKfacUnbHi{0.20}
\def\dbiCrossPlugLo{0.62}
\def\dbiCrossPlugHi{0.94}
\def\dbiCrossUnbLo{0.53}
\def\dbiCrossUnbHi{0.94}
\def\dbiWorstNet{ResNet-50}
\def\dbiWorstLayer{conv1}
\def\dbiWorstMod{0.93}
\def\dbiWorstPlugKfac{1.06}
\def\dbiWorstUnbKfac{1.87}
\def\dbiWorstPlugXcov{0.05}
\def\dbiWorstUnbXcov{-0.72}
\def\dbiCnnMed{0.001}
\def\dbiRho{-0.21}

\def\dbuN{55}
\def\dbuNpair{204}
\def\dbuGap{0.008}
\def\dbuMedAll{0.027}
\def\dbuP90All{0.131}
\def\dbuMono{91}
\def\dbuRhoAbs{-0.02}
\def\dbuRhoRel{-0.57}
\def\dbuAboveGap{145}
\def\dbuAboveFloor{40}
\def\dbuFamOne{0.92}
\def\dbuFamConv{0.76}
\def\dbuFamTok{0.61}
\def\dbuFamTokHalf{0.81}
\def\dbuMedKfac{0.015}
\def\dbuUpKfac{100}
\def\dbuMedCov{0.004}
\def\dbuUpCov{24}
\def\dbuMedXm{0.054}
\def\dbuUpXm{87}
\def\dbuMedXcov{0.092}
\def\dbuUpXcov{0}
\def\dbuMlpQuarter{0.730}
\def\dbuMlpFull{0.895}
\def\dbuMlpMod{0.243}
\def\dbuCnnQuarter{0.130}
\def\dbuCnnFull{0.132}
\def\dbuCnnMod{14}
\def\dbuRtwentyQuarter{0.035}
\def\dbuRtwentyFull{0.051}
\def\dbuRtwentyMod{0.868}
\def\dbuRfiftyQuarter{0.037}
\def\dbuRfiftyFull{0.079}
\def\dbuRfiftyMod{0.0271}
\def\dbuCctQuarter{0.028}
\def\dbuCctFull{0.039}
\def\dbuCctMod{0.969}
\def\dbuVitQuarter{0.083}
\def\dbuVitFull{0.136}
\def\dbuVitMod{0.0609}

\def\dpyTok{300}
\def\dpyNFourteen{38}
\def\dpyModFourteen{0.07253}
\def\dpyKfacFourteenMcInit{0.43}
\def\dpyKfacFourteenMcLast{0.51}
\def\dpyCrossFourteenMcLast{0.30}
\def\dpyKfacFourteenEmpInit{0.07}
\def\dpyKfacFourteenEmpLast{0.24}
\def\dpyCrossFourteenEmpLast{0.31}
\def\dpyGapFourteenInit{0.36}
\def\dpyGapFourteenMed{0.11}
\def\dpyGapFourteenMax{0.40}
\def\dpyNOnesixty{5}
\def\dpyModOnesixty{0.0005059}
\def\dpyKfacOnesixtyMcInit{0.20}
\def\dpyKfacOnesixtyMcLast{0.08}
\def\dpyCrossOnesixtyMcLast{0.79}
\def\dpyKfacOnesixtyEmpInit{0.06}
\def\dpyKfacOnesixtyEmpLast{0.07}
\def\dpyCrossOnesixtyEmpLast{0.72}
\def\dpyGapOnesixtyInit{0.14}
\def\dpyGapOnesixtyMed{0.01}
\def\dpyGapOnesixtyMax{0.14}
\def\dpyLadKfacFourteen{0.75}
\def\dpyLadKfacOnesixty{0.96}
\def\dpyLadTekfacFourteen{0.62}
\def\dpyLadTekfacOnesixty{0.90}
\def\dpyLadDiagFourteen{0.98}
\def\dpyLadDiagOnesixty{1.00}
\def\dpyLadN{9}
\def\dpyRankFourteen{3}
\def\dpyRankOnesixty{1}

\def\asymNConv{30}
\def\asymNToken{17}
\def\asymNLm{24}
\def\asymNVision{47}
\def\asymSMedConv{0.052}
\def\asymSMedToken{0.082}
\def\asymSMedLm{0.129}
\def\asymHistYmaxVision{22}
\def\asymSMedVision{0.056}
\def\asymHistBin{0.05}
\def\asymHistXmax{0.45}
\def\asymHistYmax{15}
\def\asymSMax{0.41}
\def\asymEvoNconv{30}
\def\asymEvoNtoken{14}
\def\asymEvoConvInit{0.12}
\def\asymEvoConvLast{0.23}
\def\asymEvoTokenInit{0.03}
\def\asymEvoTokenLast{0.38}
\def\asymFloorConv{0.23}
\def\asymEkConv{0.73}
\def\asymFloorToken{0.29}
\def\asymEkToken{0.89}
\def\asymFloorLm{0.36}
\def\asymEkLm{0.79}
\def\asymFloorMax{0.64}
\def\bandNConv{9}
\def\bandDmaxConv{7}
\def\bandOneConv{0.86}
\def\bandFarConv{0.14}
\def\bandEzeroConv{0.95}
\def\bandEfullConv{0.02}
\def\bandBmaxConv{6}
\def\bandNToken{14}
\def\bandDmaxToken{7}
\def\bandOneToken{0.51}
\def\bandFarToken{0.16}
\def\bandEzeroToken{0.95}
\def\bandEfullToken{0.05}
\def\bandBmaxToken{6}
\def\bandNLm{24}
\def\bandDmaxLm{127}
\def\bandOneLm{0.35}
\def\bandFarLm{0.23}
\def\bandEzeroLm{0.82}
\def\bandEfullLm{0.12}
\def\bandBmaxLm{96}
\def\bandEmidLm{0.62}

The campaign writes several families of quantities the main text does not
draw. One is the step contributions $\pi^{(i)}$ at all six dampings rather
than at $\alpha_\lambda=1$ alone (\cref{fig:suppdamping}). Two are
measurement controls the reading rules of \cref{app:protocol} cannot supply:
an unbiased cross-half estimator of every share, the cross-half Gram products
of \cref{sec:exp31} (\cref{fig:suppbias}), and two reduced probe budgets
(\cref{fig:suppbudget}). One reads the two language
models under both Fisher sources and at every rung of the structure ladder
(\cref{fig:supppythia}). Two further quantities are read in \cref{sec:exp}
itself --- the damped inverse (\cref{fig:inverse}) and the relative size
$\rho_\ell^{(i)}$ (\cref{fig:where}b) --- and \cref{fig:suppplane} adds the
covariance column to the plane, whose relative size is \emph{exactly}
K-FAC\,$+\,\Fcm$'s Frobenius error, since
$\Fish_\ell-(\Fkfac+\Fcm)=\Fcov+\Fxcov$ as matrices. The Gram matrix of
\cref{def:gram} underlies every share \cref{sec:exp} quotes, which reads the
sign of one of its cosines and leaves the rest here: \cref{fig:suppgram} carries both of its readings,
the cells in units of $\normF{\Fish_\ell}^2$ and as Frobenius cosines, on all
three families. In convolutions every off-diagonal cosine there is positive,
the $\Fcm$--$\Fxcov$ cell reading $\dgramConvXmXcov$ in units of the block
against $\dgramTokXmXcov$ in token layers. Its panels are medians over a
family, which is why a top panel sums to $\dgramSumOne$, $\dgramSumConv$ and
$\dgramSumTok$ rather than to $1$; per layer the closure holds to
$\dgramClosure$.

Both measurement controls move numbers the paper quotes, and they move them
the same way: the unbiased estimator widens \cref{tab:sharesgrid}'s K-FAC
range from $\dbiKfacPlugLo$--$\dbiKfacPlugHi$ to
$\dbiKfacUnbLo$--$\dbiKfacUnbHi$, and the budget sweep shows a share read at
a quarter of the full budget to be $\dbuFamTok$ of its converged value on the
token layers, and $\dbuAboveGap$ of the $\dbuNpair$ quarter-to-full drifts
exceed the median half gap. The abstract carries the corrected range, and \cref{sec:exp31}
reports that the cross-half estimator supports the same pattern without
quoting it; the budget reading is quoted here and, as the caveat that the
shares are not converged, in the abstract. Neither reverses a conclusion; both say that a share is resolved less finely
than the half gap of \cref{app:protocol} suggests.

The pairs campaign of \cref{app:protocol} resolves a cross-position block by
position pair, which the shares above do not. Two readings come out of it.
The first is the antisymmetric-factor share
$s_\ell^{\mathrm{asym}}:=\normF{\Fish_\ell^{\mathrm{asym}}}^2/\normF{\Fish_\ell}^2$
of \cref{rem:asym_floor}, whose square root floors the error of every
approximation built from symmetric Kronecker factors --- K-FAC
\emph{expand}, K-FAC \emph{reduce} and EK-FAC alike. Its median is
$\asymSMedConv$ in the convolutions, $\asymSMedToken$ in the token layers and
$\asymSMedLm$ in Pythia, and it reaches $\asymSMax$ on one Pythia projection
(\cref{fig:asym}); the floor is checked against all three measured errors on
every layer and is never violated. The second asks whether a \emph{banded}
cross-position correction, which keeps the pairs with $|t-t'|\le b$ and costs
$O(bT_\ell)$ factors instead of $O(T_\ell^2)$, could carry $\Fcross$. It
could not: the block error falls from $\bandEzeroConv$ at $b=0$ to
$\bandEfullConv$ only at $b=\bandBmaxConv$ in the convolutions, and in
Pythia a band of radius $16$ still leaves $\bandEmidLm$ of the block
(\cref{fig:band}).

\begin{figure}[t]
  \centering
  \ifdefined\dplCosConv\else\input{data/suppd_plane_meta}\fi
\input{figures/suppd_style}

\begin{tikzpicture}

\begin{axis}[
  name=pk, xmode=log, ymode=log, suppd,
  width=3.60cm, height=3.60cm,
  xmin=8e-3, xmax=9, ymin=5e-3, ymax=4,
  xtick={1e-2,1e-1,1,1e1}, xticklabels={$10^{-2}$,,$10^{0}$,},
  ytick={1e-2,1e-1,1}, yticklabels={$10^{-2}$,,$10^{0}$},
  xminorticks=false, yminorticks=false,
  xlabel={relative size $\rhoFkfac$},
  ylabel={share $\sFkfac$},
  clip=true,
]
\addplot[cosOne,  forget plot] coordinates {(8e-3,8e-3) (9,9)};
\addplot[cosHalf, forget plot] coordinates {(8e-3,4e-3) (9,4.5)};
\addplot[cosQtr,  forget plot] coordinates {(8e-3,2e-3) (9,2.25)};
\addplot[fConv] table[col sep=comma, x=rho_kfac, y=s_kfac]
  {data/suppd_plane_conv.csv};
\addplot[fTok] table[col sep=comma, x=rho_kfac, y=s_kfac]
  {data/suppd_plane_token.csv};
\addplot[fOne] table[col sep=comma, x=rho_kfac, y=s_kfac]
  {data/suppd_plane_T1.csv};
\node[anchor=north west, font=\scriptsize, cNote, inner sep=1pt]
  at (axis cs:9e-3,3.6)
  {$\cos\theta$:\,\suppdkey{cosOne}{$1$}\,\suppdkey{cosHalf}{$.5$}%
   \,\suppdkey{cosQtr}{$.25$}};
\end{axis}

\begin{axis}[
  name=pc, suppd,
  at={($(pk.south east)+(72pt,0pt)$)}, anchor=south west,
  width=3.60cm, height=3.60cm,
  xmin=0, xmax=1.25, ymin=-0.28, ymax=1.05,
  xtick={0,0.5,1}, xticklabels={$0$,$.5$,$1$},
  ytick={0,0.5,1}, yticklabels={$0$,$.5$,$1$},
  xlabel={relative size $\rho_\ell^{\mathrm{C}}$},
  ylabel={covariance share $C_\ell$},
  clip=true,
]
\addplot[suppdrule, forget plot] coordinates {(0,0) (1.25,1.25)};
\addplot[suppdrule, forget plot] coordinates {(0,0) (1.25,0)};
\addplot[fConv] table[col sep=comma, x=rho_C, y=C]
  {data/suppd_plane_conv.csv};
\addplot[fTok] table[col sep=comma, x=rho_C, y=C]
  {data/suppd_plane_token.csv};
\addplot[fOne] table[col sep=comma, x=rho_C, y=C]
  {data/suppd_plane_T1.csv};
\end{axis}

\node[anchor=south, font=\scriptsize, inner sep=0pt, align=center,
      text width=7.9cm] at
  ($(pk.north west)!0.5!(pc.north east)+(0pt,16pt)$) {%
  \tikz[baseline=-.5ex]{\draw[draw=cInk, line width=.5pt]
    (0,0) circle (1.5pt);}\,$T_\ell=1$\quad
  \tikz[baseline=-.5ex]{\draw[draw=cInkB, line width=.5pt]
    (-1.9pt,-1.1pt) -- (1.9pt,-1.1pt) -- (0,2.2pt) -- cycle;}\,conv.\quad
  \tikz[baseline=-.5ex]{\draw[draw=cInk, line width=.5pt, rotate=45]
    (-1.5pt,-1.5pt) rectangle (1.5pt,1.5pt);}\,token%
};

\node[font=\scriptsize, cNote, anchor=base east] at
  ($(pk.south west)+(-4.26pt,-0.60cm)$) {\textbf{(a)}};
\node[font=\scriptsize, cNote, anchor=base east] at
  ($(pc.south west)+(-4.26pt,-0.60cm)$) {\textbf{(b)}};

\end{tikzpicture}
  \caption{\textbf{The covariance column is large and aligned, where the
  K-FAC term is neither.} \cref{fig:where}b at the appendix measure,
  \textbf{(a)}, with the covariance column $C_\ell=\sFcov+\sFxcov$ beside it,
  \textbf{(b)}; linear axes there, $C_\ell$ being signed. Its relative size is
  exactly the Frobenius error of K-FAC\,$+\,\Fcm$, so (b) reads as what the
  whole left column of \cref{eq:4terms} leaves behind. $\dplOutB$ layers lie
  outside (b)'s window and none outside (a)'s. CIFAR-10, true Fisher, AdamW,
  end of training, three seeds.}
  \label{fig:suppplane}
\end{figure}

\begin{figure}[t]
  \centering
  \ifdefined\dpiKfacLo\else\input{data/suppd_damping_meta}\fi
\input{figures/suppd_style}

\begin{tikzpicture}

\begin{axis}[
  name=terms, xmode=log, suppd, suppdalpha,
  width=3.30cm, height=3.30cm,
  ymin=-0.62, ymax=1.68,
  ytick={-0.5,0,0.5,1,1.5},
  yticklabels={$-.5$,$0$,$.5$,$1$,$1.5$},
  ylabel={contribution $\pi^{(i)}$ along the exact step},
  clip=true,
]
\addplot[suppdrule, forget plot] coordinates {(5e-5,0) (2e1,0)};
\addplot[suppdruledot, forget plot] coordinates {(5e-5,1) (2e1,1)};
\addplot[draw=none, forget plot, name path=pilo]
  table[col sep=comma, x=x, y=kfac_lo] {data/suppd_pi.csv};
\addplot[draw=none, forget plot, name path=pihi]
  table[col sep=comma, x=x, y=kfac_hi] {data/suppd_pi.csv};
\addplot[suppdband, fill=cFkfacMark, forget plot]
  fill between[of=pilo and pihi];
\addplot[sXcov] table[col sep=comma, x=x, y=xcov] {data/suppd_pi.csv};
\addplot[sXm]   table[col sep=comma, x=x, y=xm]   {data/suppd_pi.csv};
\addplot[sCov]  table[col sep=comma, x=x, y=cov]  {data/suppd_pi.csv};
\addplot[sLam]  table[col sep=comma, x=x, y=lam]  {data/suppd_pi.csv};
\addplot[sKfac] table[col sep=comma, x=x, y=kfac] {data/suppd_pi.csv};
\end{axis}

\begin{axis}[
  name=agree, xmode=log, suppd, suppdalpha,
  at={($(terms.south east)+(52pt,0pt)$)}, anchor=south west,
  width=3.30cm, height=3.30cm,
  ymin=-0.22, ymax=1.02,
  ytick={-0.2,0,0.2,0.4,0.6,0.8,1},
  yticklabels={$-.2$,$0$,$.2$,$.4$,$.6$,$.8$,$1$},
  ylabel={rank agreement, and the share above $1$},
  clip=true,
]
\addplot[suppdrule, forget plot] coordinates {(5e-5,0) (2e1,0)};
\addplot[sCount] table[col sep=comma, x=x, y=over] {data/suppd_pi_agree.csv};
\addplot[sKfac]  table[col sep=comma, x=x, y=rho_pi] {data/suppd_pi_agree.csv};
\addplot[sEta]   table[col sep=comma, x=x, y=rho_eta] {data/suppd_pi_agree.csv};
\end{axis}

\node[anchor=south, font=\scriptsize, inner sep=0pt, align=center,
      text width=3.30cm] at
  ($(terms.north west)!0.5!(terms.north east)+(0pt,6pt)$) {%
  \suppdkey{sKfac}{$\piFkfac$}\quad
  \suppdkey{sCov}{$\piFcov$}\quad
  \suppdkey{sXm}{$\piFcm$}\quad
  \suppdkey{sXcov}{$\piFxcov$}\quad
  \suppdkey{sLam}{$\piFlam$}%
};
\node[anchor=south, font=\scriptsize, inner sep=0pt, align=center,
      text width=3.30cm] at
  ($(agree.north west)!0.5!(agree.north east)+(0pt,6pt)$) {%
  \suppdkey{sKfac}{$\varrho(\sFkfac,\piFkfac)$}\quad
  \suppdkey{sEta}{$\varrho(\sFkfac,\eta^\star)$}\quad
  \suppdkey{sCount}{share with $\piFkfac>1$}%
};

\node[font=\scriptsize, cNote, anchor=south east] at
  ($(terms.north west)+(-4.26pt,3.8pt)$) {\textbf{(a)}};
\node[font=\scriptsize, cNote, anchor=south east] at
  ($(agree.north west)+(-4.26pt,3.8pt)$) {\textbf{(b)}};

\end{tikzpicture}
  \caption{\textbf{What the K-FAC term contributes along the exact step is set
  by the damping.} \textbf{(a)} The five contributions of
  \cref{eq:terms_body} at the six dampings of \cref{app:protocol}, median
  over the $\dpiN$ weight-sharing layers; band, $\piFkfac$'s interquartile
  range. $\piFkfac$ falls from $\dpiKfacLo$ to $\dpiKfacHi$ while the damping
  takes $\dpiLamHi$ of the step at $\alpha_\lambda=10$. The $T_\ell=1$ layers
  are excluded, two of the five series being zero there. \textbf{(b)}
  Spearman $\varrho(\sFkfac,\piFkfac)$ and $\varrho(\sFkfac,\eta^\star)$
  over all $\dpiNall$ layers, and the fraction with $\piFkfac>1$.
  $\eta^\star$ held out and floored at $0.10$, $\pi^{(i)}$ in-sample.
  CIFAR-10, AdamW, true Fisher, end of training, three seeds.}
  \label{fig:suppdamping}
\end{figure}

\begin{figure}[t]
  \centering
  \ifdefined\dgramNconv\else\input{data/suppd_gram_meta}\fi
\ifdefined\dgcosSumConv\else\input{data/gram_cos_meta}\fi

\def\gqPitch{0.86}
\def\gqCell{0.82}
\def\gqLabW{0.72}
\def\gqBlock{5.30}       
\begin{tikzpicture}[
  x=1cm, y=1cm,
  gcell/.style={minimum width=\gqCell cm, minimum height=\gqCell cm,
                inner sep=0pt, font=\scriptsize, anchor=center},
  gpos/.style={draw=none},
  gneg/.style={draw=cInk, densely dashed, line width=.4pt},
]
\def\gqRowOff{0}
\newcommand{\gqX}[2]{(#1)*\gqBlock+\gqLabW+((#2)+0.5)*\gqPitch}
\newcommand{\gqY}[1]{-((#1)+0.5)*\gqPitch-\gqRowOff}

%
\newcommand{\gramcell}[5]{%
  \pgfmathsetmacro{\gqV}{min(1,abs(#4))}%
  \pgfmathsetmacro{\gqFill}{100*sqrt(\gqV)}%
  \ifdim #4pt<0pt \def\gqBorder{gneg}\else \def\gqBorder{gpos}\fi
  \ifdim \gqV pt>0.3025pt \def\gqTxt{white}\else \def\gqTxt{cInk}\fi
  \node[gcell, fill=cInk!\gqFill!cWash, \gqBorder, text=\gqTxt]
    at ({\gqX{#1}{#3}},{\gqY{#2}}) {#5};}

\newcommand{\gramdead}[3]{}

\newcommand{\gqTerms}[2]{%
  \node[anchor=east, font=\scriptsize, inner sep=0pt]
    at ({(#1)*\gqBlock+\gqLabW-0.06},{\gqY{0}}) {$\Fkfac$};
  \node[anchor=east, font=\scriptsize, inner sep=0pt]
    at ({(#1)*\gqBlock+\gqLabW-0.06},{\gqY{1}}) {$\Fcov$};
  \ifnum#2>2
    \node[anchor=east, font=\scriptsize, inner sep=0pt]
      at ({(#1)*\gqBlock+\gqLabW-0.06},{\gqY{2}}) {$\Fcm$};
    \node[anchor=east, font=\scriptsize, inner sep=0pt]
      at ({(#1)*\gqBlock+\gqLabW-0.06},{\gqY{3}}) {$\Fxcov$};
  \fi
  \node[anchor=north, font=\scriptsize, inner sep=1pt]
    at ({\gqX{#1}{0}},{\gqY{3}-0.5*\gqPitch}) {$\Fkfac$};
  \node[anchor=north, font=\scriptsize, inner sep=1pt]
    at ({\gqX{#1}{1}},{\gqY{3}-0.5*\gqPitch}) {$\Fcov$};
  \ifnum#2>2
    \node[anchor=north, font=\scriptsize, inner sep=1pt]
      at ({\gqX{#1}{2}},{\gqY{3}-0.5*\gqPitch}) {$\Fcm$};
    \node[anchor=north, font=\scriptsize, inner sep=1pt]
      at ({\gqX{#1}{3}},{\gqY{3}-0.5*\gqPitch}) {$\Fxcov$};
  \fi}
\newcommand{\gqTitle}[2]{%
  \node[anchor=south, font=\scriptsize, inner sep=0pt]
    at ({(#1)*\gqBlock+\gqLabW+2*\gqPitch},{\gqY{0}+0.5*\gqCell+0.10}) {#2};}

\gqTerms{0}{2}\gqTerms{1}{4}\gqTerms{2}{4}
\gqTitle{0}{$T_\ell=1$ \ (\dgramNone\ layers)}
\gqTitle{1}{convolutions \ (\dgramNconv)}
\gqTitle{2}{token layers \ (\dgramNtok)}

\input{data/suppd_gram_cells}

\node[anchor=north, font=\scriptsize, cNote, inner sep=0pt, align=center]
  at ({1*\gqBlock+\gqLabW+2*\gqPitch},{\gqY{3}-0.5*\gqPitch-0.60})
  {in units of $\normF{\Fish_\ell}^2$ --- diagonal: $(\rho_\ell^{(i)})^2$\quad
   off-diagonal:
   $2\ipF{\Fish_\ell^{(i)}}{\Fish_\ell^{(j)}}/\normF{\Fish_\ell}^2$\quad
   dashed border: negative\\[1pt]
   the ten cells sum to $1$ per layer; these are medians, which do not
   (\dgramSumOne, \dgramSumConv, \dgramSumTok)};

\def\gqRowOff{5.40}
\renewcommand{\gramcell}[5]{%
  \pgfmathsetmacro{\gqV}{min(1,abs(#4))}%
  \pgfmathsetmacro{\gqFill}{75*sqrt(\gqV)}%
  \ifdim #4pt<0pt \def\gqBorder{gneg}\else \def\gqBorder{gpos}\fi
  \ifnum#2=#3
    \node[gcell, fill=cWash, gpos, text=cNote]
      at ({\gqX{#1}{#3}},{\gqY{#2}}) {#5};
  \else
    \node[gcell, fill=cInkB!\gqFill!cWash, \gqBorder, text=cInk]
      at ({\gqX{#1}{#3}},{\gqY{#2}}) {#5};
  \fi}
\gqTerms{0}{2}\gqTerms{1}{4}\gqTerms{2}{4}
\gqTitle{0}{$T_\ell=1$ \ (\dgramNone\ layers)}
\gqTitle{1}{convolutions \ (\dgramNconv)}
\gqTitle{2}{token layers \ (\dgramNtok)}
\input{data/gram_cos_cells}
\node[anchor=north, font=\scriptsize, cNote, inner sep=0pt, align=center]
  at ({1*\gqBlock+\gqLabW+2*\gqPitch},{\gqY{3}-0.5*\gqPitch-0.60})
  {Frobenius cosine
   $\cos\theta_{ij}=\ipF{\Fish_\ell^{(i)}}{\Fish_\ell^{(j)}}/(\normF{\Fish_\ell^{(i)}}\normF{\Fish_\ell^{(j)}})$,
   free of either term's size\\[1pt]
   the diagonal is $1$ by construction and is printed in grey, nothing being
   measured there; these cells do not sum to anything
   (\dgcosSumConv, \dgcosSumTok)};
\end{tikzpicture}
  \caption{\textbf{The two cross-position terms reinforce each other in
  convolutions and cancel in token layers.} Two readings of the Gram matrix
  of \cref{def:gram}, by family. \textbf{Top:} the cells in units of
  $\normF{\Fish_\ell}^2$, so they sum to $1$ per layer and row $i$ sums to
  $s_\ell^{(i)}$. \textbf{Bottom:} the same cells as Frobenius cosines,
  which drop the terms' sizes and measure alignment alone; the
  $\Fcm$--$\Fxcov$ pair reads $\dgcosConvXmXcov$ in convolutions against
  $\dgcosTokXmXcov$ in token layers. The upper triangle is not drawn, a
  dashed border marks a negative cell, and a cell that touches a
  cross-position term on $T_\ell=1$ is empty rather than zero. Medians over
  each family, fill on $\sqrt{|{\cdot}|}$. CIFAR-10, AdamW, true Fisher, end
  of training, three seeds.}
  \label{fig:suppgram}
\end{figure}

\begin{figure}[t]
  \centering
  \ifdefined\dbiMedKfac\else\input{data/suppd_bias_meta}\fi
\input{figures/suppd_style}

\begin{tikzpicture}

\begin{axis}[
  name=sc, suppd,
  width=3.20cm, height=3.20cm,
  xmin=-0.3, xmax=1.3, ymin=-0.3, ymax=1.3,
  xtick={0,0.5,1}, xticklabels={$0$,$.5$,$1$},
  ytick={0,0.5,1}, yticklabels={$0$,$.5$,$1$},
  xlabel={plug-in share},
  ylabel={unbiased share},
  clip=true,
]
\addplot[suppdrule, forget plot] coordinates {(-0.3,-0.3) (1.3,1.3)};
\addplot[only marks, mark=*, mark size=1.0pt, draw=none,
         fill=cFcovMark, fill opacity=0.75]
  table[col sep=comma, x=plugin, y=unbiased] {data/suppd_bias_cov.csv};
\addplot[only marks, mark=triangle*, mark size=1.3pt, draw=none,
         fill=cFcmMark, fill opacity=0.75]
  table[col sep=comma, x=plugin, y=unbiased] {data/suppd_bias_xm.csv};
\addplot[only marks, mark=diamond*, mark size=1.3pt, draw=none,
         fill=cFxcovMark, fill opacity=0.75]
  table[col sep=comma, x=plugin, y=unbiased] {data/suppd_bias_xcov.csv};
\addplot[only marks, mark=*, mark size=1.0pt, draw=none,
         fill=cFkfacMark, fill opacity=0.85]
  table[col sep=comma, x=plugin, y=unbiased] {data/suppd_bias_kfac.csv};
\end{axis}

\def\bqW{3.60}      
\def\bqRow{0.36}    
\coordinate (bo) at ($(sc.north east)+(74pt,0pt)$);
\newcommand{\bqX}[1]{($(bo)+({#1*\bqW},0)$)}
\newcommand{\bqY}[1]{($(bo)+(0,{-#1*\bqRow-0.30})$)}
\newcommand{\bqAt}[2]{($(bo)+({#1*\bqW},{-#2*\bqRow-0.30})$)}
\draw[cRule, line width=.6pt] \bqAt{0}{-0.45} -- \bqAt{0}{5.6};
\draw[cRule, line width=.6pt, densely dotted] \bqAt{1}{-0.45} -- \bqAt{1}{5.6};
\node[anchor=north, font=\scriptsize, inner sep=2pt] at \bqAt{0}{5.6} {$0$};
\node[anchor=north, font=\scriptsize, inner sep=2pt] at \bqAt{1}{5.6} {$1$};
\node[anchor=north, font=\scriptsize, inner sep=2pt]
  at \bqAt{0.5}{6.6} {median over a network's layers};
\newcommand{\biasrow}[2]{%
  \node[anchor=east, font=\scriptsize, inner sep=2pt] at \bqAt{0}{#1} {#2};}
\newcommand{\biasdumb}[4]{%
  \pgfmathsetmacro{\bqC}{0}%
  \edef\bqHue{\ifnum\pdfstrcmp{#2}{kfac}=0 cFkfacMark\else cFxMark\fi}%
  \draw[\bqHue, line width=.9pt] \bqAt{#3}{#1} -- \bqAt{#4}{#1};
  \filldraw[\bqHue, fill=white, line width=.7pt]
    \bqAt{#3}{#1} circle (1.3pt);
  \filldraw[\bqHue, fill=\bqHue, line width=.7pt]
    \bqAt{#4}{#1} circle (1.3pt);}
\newcommand{\biasdead}[2]{%
  \node[font=\scriptsize, cNote, inner sep=1pt, anchor=west]
    at \bqAt{1.06}{#1} {---};}
\input{data/suppd_bias_grid_cells}

\node[anchor=south, font=\scriptsize, inner sep=0pt, align=center,
      text width=3.20cm] at
  ($(sc.north west)!0.5!(sc.north east)+(0pt,6pt)$) {%
  \tikz[baseline=-.5ex]{\fill[cFkfacMark] (0,0) circle (1.1pt);}\,$\Fkfac$\;
  \tikz[baseline=-.5ex]{\fill[cFcovMark] (0,0) circle (1.1pt);}\,$\Fcov$\;
  \tikz[baseline=-.5ex]{\fill[cFcmMark] (-1.4pt,-0.8pt) -- (1.4pt,-0.8pt)
    -- (0,1.6pt) -- cycle;}\,$\Fcm$\;
  \tikz[baseline=-.5ex]{\fill[cFxcovMark, rotate=45]
    (-1.1pt,-1.1pt) rectangle (1.1pt,1.1pt);}\,$\Fxcov$%
};
\node[anchor=south, font=\scriptsize, inner sep=0pt, align=center,
      text width=3.60cm] at ($(bo)+({0.5*\bqW},6pt)$) {%
  \tikz[baseline=-.5ex]{\draw[cInk, line width=.7pt, fill=white]
    (0,0) circle (1.3pt);}\,plug-in\quad
  \tikz[baseline=-.5ex]{\draw[cInk, line width=.7pt, fill=cInk]
    (0,0) circle (1.3pt);}\,unbiased%
};

\node[font=\scriptsize, cNote, anchor=south east] at
  ($(sc.north west)+(-4.26pt,3.8pt)$) {\textbf{(a)}};
\node[font=\scriptsize, cNote, anchor=south west] at
  ($(bo)+(-74pt,3.8pt)$) {\textbf{(b)}};

\end{tikzpicture}
  \caption{\textbf{The plug-in shares are biased in one direction, and the
  conclusion survives the correction.} Protocol \texttt{crosshalf} forms
  every Gram entry \emph{across} the two probe halves, which is unbiased
  where the plug-in is not. \textbf{(a)} The $\dbiN$ (layer, term) pairs
  where the term exists: the correction raises $\sFkfac$ on
  $\dbiUpKfac$\% of the weight-sharing layers and lowers $\sFxcov$ on all,
  by a median $\dbiMedKfac$ and $\dbiMedXcov$ against a median half gap
  $\dbiGap$. Three pairs lie outside the window.
  \textbf{(b)} \cref{tab:sharesgrid}'s six columns under both estimators:
  the median $\sFkfac$ goes from $\dbiKfacPlugLo$--$\dbiKfacPlugHi$ to
  $\dbiKfacUnbLo$--$\dbiKfacUnbHi$. The MLP prints a dash: all its layers have $T_\ell=1$. CIFAR-10, AdamW, true Fisher, end of training,
  three seeds.}
  \label{fig:suppbias}
\end{figure}

\begin{figure}[t]
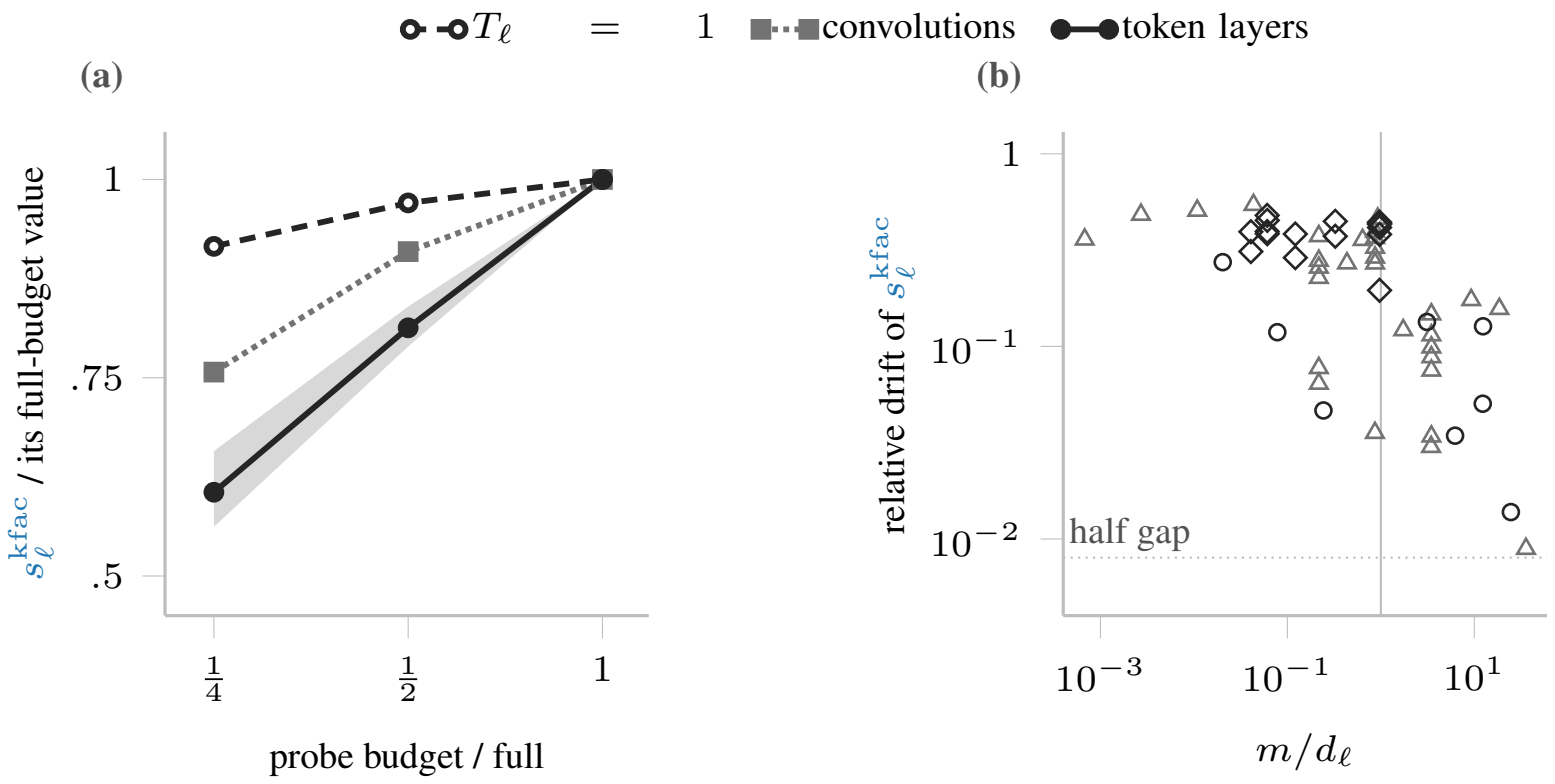

  \centering
  \ifdefined\dbuRhoRel\else\input{data/suppd_budget_meta}\fi
\input{figures/suppd_style}

\begin{tikzpicture}

\begin{axis}[
  name=bu, xmode=log, suppd,
  width=3.20cm, height=3.20cm,
  xmin=0.21, xmax=1.18, xtick={0.25,0.5,1},
  xticklabels={$\tfrac14$,$\tfrac12$,$1$}, xminorticks=false,
  ymin=0.45, ymax=1.06, ytick={0.5,0.75,1},
  yticklabels={$.5$,$.75$,$1$},
  xlabel={probe budget / full},
  ylabel={$\sFkfac$ / its full-budget value},
  clip=true,
]
\addplot[draw=none, forget plot, name path=tklo]
  table[col sep=comma, x=x, y=token_lo] {data/suppd_budget_fam.csv};
\addplot[draw=none, forget plot, name path=tkhi]
  table[col sep=comma, x=x, y=token_hi] {data/suppd_budget_fam.csv};
\addplot[suppdband, fill=cInk, forget plot] fill between[of=tklo and tkhi];
\addplot[tStrucC] table[col sep=comma, x=x, y=conv]
  {data/suppd_budget_fam.csv};
\addplot[tStrucB] table[col sep=comma, x=x, y=T1]
  {data/suppd_budget_fam.csv};
\addplot[tStruc]  table[col sep=comma, x=x, y=token]
  {data/suppd_budget_fam.csv};
\end{axis}

\begin{axis}[
  name=dr, xmode=log, ymode=log, suppd,
  at={($(bu.south east)+(78pt,0pt)$)}, anchor=south west,
  width=3.20cm, height=3.20cm,
  xmin=4e-4, xmax=6e1, ymin=4e-3, ymax=1.3,
  xtick={1e-3,1e-1,1e1}, xticklabels={$10^{-3}$,$10^{-1}$,$10^{1}$},
  ytick={1e-2,1e-1,1}, yticklabels={$10^{-2}$,$10^{-1}$,$1$},
  xminorticks=false, yminorticks=false,
  xlabel={$m/d_\ell$},
  ylabel={relative drift of $\sFkfac$},
  clip=true,
]
\addplot[suppdruledot, forget plot] coordinates {(4e-4,0.008) (6e1,0.008)};
\node[anchor=south west, font=\scriptsize, cNote, inner sep=1pt]
  at (axis cs:4e-4,0.008) {half gap};
\addplot[fConv] table[col sep=comma, x=m_over_d, y=reldelta]
  {data/suppd_budget_rel_conv.csv};
\addplot[fTok] table[col sep=comma, x=m_over_d, y=reldelta]
  {data/suppd_budget_rel_token.csv};
\addplot[fOne] table[col sep=comma, x=m_over_d, y=reldelta]
  {data/suppd_budget_rel_T1.csv};
\addplot[suppdrule, forget plot] coordinates {(1,4e-3) (1,1.3)};
\end{axis}

\node[anchor=south, font=\scriptsize, inner sep=0pt, align=center,
      text width=11.0cm] at
  ($(bu.north west)!0.5!(dr.north east)+(0pt,16pt)$) {%
  \suppdkey{tStrucB}{$T_\ell=1$}\quad
  \suppdkey{tStrucC}{convolutions}\quad
  \suppdkey{tStruc}{token layers}%
};

\node[font=\scriptsize, cNote, anchor=south east] at
  ($(bu.north west)+(-4.26pt,3.8pt)$) {\textbf{(a)}};
\node[font=\scriptsize, cNote, anchor=south east] at
  ($(dr.north west)+(-4.26pt,3.8pt)$) {\textbf{(b)}};

\end{tikzpicture}
  \caption{\textbf{A share read at the campaign's budget is not a converged
  share, and the token layers are the furthest from one.} Every share is also
  measured at a quarter and a half of the full probe budget. \textbf{(a)}
  $\sFkfac$ at the three budgets divided by its own full-budget value, median
  per family with the token layers' interquartile range. At a quarter of the
  budget it has reached $\dbuFamOne$ of its converged value on the
  $T_\ell=1$ layers, $\dbuFamConv$ on the convolutions and $\dbuFamTok$ on
  the token layers; more probes move the shares the way \cref{fig:suppbias}
  does. \textbf{(b)} The quarter-to-full drift relative to the converged
  value, against $m/d_\ell$ (Spearman $\dbuRhoRel$ over the $\dbuN$
  layers). Rule, the median half gap $\dbuGap$; hairline, $m/d_\ell=1$.
  CIFAR-10, AdamW, true Fisher, end of training, three seeds.}
  \label{fig:suppbudget}
\end{figure}

\begin{figure}[t]
  \centering
  \ifdefined\dpyKfacFourteenMcLast\else\input{data/suppd_pythia_meta}\fi
\input{figures/suppd_style}

\begin{tikzpicture}

\pgfplotsset{
  pytraj/.style={
    suppd, width=3.10cm, height=3.10cm,
    log basis x=10, xmin=1, xmax=2e5,
    xtick={1,1e2,1e4}, xticklabels={$0$,$10^{2}$,$10^{4}$},
    xminorticks=false,
    ymin=0, ymax=1.02, ytick={0,0.25,0.5,0.75,1},
    yticklabels={$0$,$.25$,$.5$,$.75$,$1$},
    xlabel={Pythia step},
  },
}

\begin{axis}[name=py14, xmode=log, pytraj,
             ylabel={median share over the 12 projections},
             title={Pythia-14M}, clip=true,
             every axis plot/.append style={mark size=1.0pt}]
\addplot[sKfac] table[col sep=comma, x=x, y=kfac]
  {data/suppd_pythia_fourteen_type2.csv};
\addplot[sKfac, densely dashed, mark=o] table[col sep=comma, x=x, y=kfac]
  {data/suppd_pythia_fourteen_empirical.csv};
\addplot[sXcov, mark=diamond*] table[col sep=comma, x=x, y=cross]
  {data/suppd_pythia_fourteen_type2.csv};
\addplot[sXcov, densely dashed, mark=diamond]
  table[col sep=comma, x=x, y=cross]
  {data/suppd_pythia_fourteen_empirical.csv};
\end{axis}

\begin{axis}[name=py160, xmode=log, pytraj,
             at={($(py14.south east)+(30pt,0pt)$)}, anchor=south west,
             title={Pythia-160M}, clip=true]
\addplot[sKfac] table[col sep=comma, x=x, y=kfac]
  {data/suppd_pythia_onesixty_type2.csv};
\addplot[sKfac, densely dashed, mark=o] table[col sep=comma, x=x, y=kfac]
  {data/suppd_pythia_onesixty_empirical.csv};
\addplot[sXcov, mark=diamond*] table[col sep=comma, x=x, y=cross]
  {data/suppd_pythia_onesixty_type2.csv};
\addplot[sXcov, densely dashed, mark=diamond]
  table[col sep=comma, x=x, y=cross]
  {data/suppd_pythia_onesixty_empirical.csv};
\end{axis}

\begin{axis}[
  name=lad, suppd,
  at={($(py160.south east)+(78pt,0pt)$)}, anchor=south west,
  width=3.50cm, height=3.10cm,
  xmin=0.55, xmax=1.03, xtick={0.6,0.8,1.0},
  xticklabels={$.6$,$.8$,$1$},
  ymin=-0.6, ymax=8.6, y dir=reverse,
  ytick={0,1,2,3,4,5,6,7,8},
  yticklabels={K-FAC \emph{expand},K-FAC \emph{reduce},EK-FAC,
               K-FAC\,+\,$\Fcm$,T-KFAC,EK-FAC \emph{reduce},T-EK-FAC,
               exact diagonal,identity},
  yticklabel style={font=\scriptsize, align=right},
  ytick style={draw=none},
  xlabel={in-sample $e_F^{\star}$, median over the 12 projections},
  clip=true,
]
\addplot[only marks, mark=*, mark size=1.5pt, draw=cInk,
         mark options={fill=cInk}]
  table[col sep=comma, x=fourteen_type2, y=i] {data/suppd_pythia_ladder.csv};
\addplot[only marks, mark=*, mark size=1.5pt, draw=cInk,
         mark options={fill=white}]
  table[col sep=comma, x=fourteen_empirical, y=i]
  {data/suppd_pythia_ladder.csv};
\addplot[only marks, mark=square*, mark size=1.4pt, draw=cInkB,
         mark options={fill=cInkB}]
  table[col sep=comma, x=onesixty_type2, y=i] {data/suppd_pythia_ladder.csv};
\addplot[only marks, mark=square*, mark size=1.4pt, draw=cInkB,
         mark options={fill=white}]
  table[col sep=comma, x=onesixty_empirical, y=i]
  {data/suppd_pythia_ladder.csv};
\end{axis}

\node[anchor=south, font=\scriptsize, inner sep=0pt, align=center,
      text width=7.9cm] at
  ($(py14.north west)!0.5!(py160.north east)+(0pt,16pt)$) {%
  \suppdkey{sKfac}{$\sFkfac$, Monte Carlo}\quad
  \suppdkey{sKfac, densely dashed, mark=o}{empirical}\quad
  \suppdkey{sXcov, mark=diamond*}{$\sFcross$, Monte Carlo}\quad
  \suppdkey{sXcov, densely dashed, mark=diamond}{empirical}%
};
\node[anchor=south, font=\scriptsize, inner sep=0pt, align=center,
      text width=3.9cm] at
  ($(lad.north west)!0.5!(lad.north east)+(0pt,16pt)$) {%
  \tikz[baseline=-.5ex]{\filldraw[cInk, fill=cInk] (0,0) circle (1.5pt);}%
    \,14M\quad
  \tikz[baseline=-.5ex]{\filldraw[cInk, fill=white] (0,0) circle (1.5pt);}%
    \,14M emp.\quad
  \tikz[baseline=-.5ex]{\filldraw[cInkB, fill=cInkB]
    (-1.4pt,-1.4pt) rectangle (1.4pt,1.4pt);}\,160M\quad
  \tikz[baseline=-.5ex]{\filldraw[cInkB, fill=white]
    (-1.4pt,-1.4pt) rectangle (1.4pt,1.4pt);}\,160M emp.%
};

\node[font=\scriptsize, cNote, anchor=south east] at
  ($(py14.north west)+(-4.26pt,3.8pt)$) {\textbf{(a)}};
\node[font=\scriptsize, cNote, anchor=south east] at
  ($(py160.north west)+(-4.26pt,3.8pt)$) {\textbf{(b)}};
\node[font=\scriptsize, cNote, anchor=south west] at
  ($(lad.north west)+(-62pt,3.8pt)$) {\textbf{(c)}};

\end{tikzpicture}
  \caption{\textbf{On the language models the two Fisher sources disagree at
  14M and agree at 160M.} Both sources at the same budget; no figure above
  reads the empirical rows. \textbf{(a)} Pythia-14M at its
  $\dpyNFourteen$ released checkpoints: $\sFkfac$ and the combined
  cross-position share, Monte Carlo \emph{solid} against empirical
  \emph{dashed}. They start $\dpyGapFourteenInit$ apart in $\sFkfac$,
  median gap $\dpyGapFourteenMed$, and the dip
  \cref{fig:fisherstructure}b reports has no counterpart under the empirical
  source. \textbf{(b)} Pythia-160M at its $\dpyNOnesixty$: the two agree to
  a median $\dpyGapOnesixtyMed$. \textbf{(c)} The $\dpyLadN$ structures the
  campaign measures at the last checkpoint under both sources; the order is
  nearly the same under either, and the eigenbasis correction is again the
  only large gain. Abscissa, the step plus one; $2^{21}$ tokens a step.
  In-sample; every value a median over the twelve projections and three probe
  seeds.}
  \label{fig:supppythia}
\end{figure}

\begin{figure}[t]
  \centering
  \ifdefined\bandNConv\else\input{data/antisymband_meta}\fi

\def\bdW{5.60}    
\def\bdH{3.30}
\def\bdTick{0.48} 

\begin{tikzpicture}
\pgfplotsset{
  bdax/.style={
    font=\scriptsize, width=\bdW cm, height=\bdH cm, scale only axis,
    anchor=north west,
    axis line style={draw=cRule, line width=.5pt},
    tick align=outside, xtick style={draw=cRule}, ytick style={draw=cRule},
    every tick label/.append style={font=\scriptsize, color=cNote},
    axis x line*=bottom, axis y line*=left,
    enlarge x limits=false, enlarge y limits=false, clip=true,
    minor tick num=0,
    xlabel style={font=\scriptsize, yshift=1pt,
                  text height=1.5ex, text depth=0.7ex},
  },
}
\tikzset{
  bdConv/.style={mark=triangle, mark size=1.9pt, draw=cInkB, line width=.7pt},
  bdTok/.style={mark=square, mark size=1.5pt, draw=cInk, line width=.7pt,
                mark options={rotate=45}},
  bdLm/.style={mark=*, mark size=1.1pt, draw=cInk, line width=.7pt,
               mark options={fill=cInk, draw=cInk, line width=.3pt}},
}

\begin{axis}[bdax, name=qA, at={(\bdTick cm,0)}, xmode=log, log basis x=10,
  xmin=0.88, xmax=1.45e2,
  xtick={1,2,5,17,65}, xticklabels={$0$,$1$,$4$,$16$,$64$},
  ymin=-0.03, ymax=1.03, ytick={0,0.5,1}, yticklabels={$0$,$.5$,$1$},
  xlabel={band radius $b$},
  ylabel={banded block error $e_F$},
  ylabel style={font=\scriptsize, color=cNote, yshift=-6pt},
]
\addplot[bdLm]
  table[col sep=comma, x expr=\thisrow{b}+1, y=e] {data/band_err_lm.csv};
\addplot[bdConv]
  table[col sep=comma, x expr=\thisrow{b}+1, y=e] {data/band_err_conv.csv};
\addplot[bdTok]
  table[col sep=comma, x expr=\thisrow{b}+1, y=e] {data/band_err_token.csv};
\end{axis}

%
\node[anchor=south west, font=\scriptsize, inner sep=1pt, text=cNote,
      align=left] at ($(qA.south west)+(3pt,3pt)$)
  {\tikz[baseline=-.5ex]{\draw[draw=cInkB, line width=.5pt]
     (-1.9pt,-1.1pt) -- (1.9pt,-1.1pt) -- (0,2.2pt) -- cycle;}\,conv.\,(\bandNConv)\\[-1pt]
   \tikz[baseline=-.5ex]{\draw[draw=cInk, line width=.5pt, rotate=45]
     (-1.5pt,-1.5pt) rectangle (1.5pt,1.5pt);}\,token\,(\bandNToken)\\[-1pt]
   \tikz[baseline=-.5ex]{\fill[cInk] (0,0) circle (1.1pt);}\,Pythia\,(\bandNLm)};

\path ([shift={(-3pt,-3pt)}]current bounding box.south west)
      ([shift={(3pt,3pt)}]current bounding box.north east);
\end{tikzpicture}
  \caption{\textbf{No narrow band of positions carries the cross-position
  block.} Relative Frobenius error of the block truncated to the pairs with
  $|t-t'|\le b$, against the band radius $b$ on a $b+1$ log axis; $b=0$ is
  the same-position block alone, $\Fkfac+\Fcov$. Medians over one grid per
  family, so every point of a curve stands on the same layers: on the
  $8\times8$ grid the $\bandNConv$ convolutions and $\bandNToken$ token
  projections that have a cross-position term at all, on the $1\times128$
  one the $\bandNLm$ Pythia projections. Each curve stops at the widest band
  measured, $b=\bandBmaxConv$ on vision and $b=\bandBmaxLm$ in Pythia.
  In-sample; same checkpoints as \cref{fig:asym}.}
  \label{fig:band}
\end{figure}

\end{document}